\pdfoutput=1
\documentclass[10pt,a4paper]{article}

\usepackage[margin=1in]{geometry}
\usepackage[T1]{fontenc}
\usepackage[utf8]{inputenc}
\usepackage{amsmath,amsthm,mathtools}
\usepackage{libertine}
\usepackage[libertine]{newtxmath}
\usepackage{microtype}
\usepackage{booktabs}
\usepackage{array}
\usepackage{longtable}
\usepackage{graphicx}
\usepackage{xcolor}
\usepackage{algorithm}
\usepackage{algorithmic}
\usepackage[round,sort&compress]{natbib}
\usepackage[colorlinks=true,linkcolor=blue!55!black,citecolor=blue!55!black,urlcolor=blue!55!black]{hyperref}

\theoremstyle{plain}
\newtheorem{theorem}{Theorem}

\newtheorem{proposition}{Proposition}
\newtheorem{corollary}{Corollary}

\theoremstyle{definition}
\newtheorem{definition}{Definition}
\newtheorem{example}{Example}
\newtheorem{remark}{Remark}

\newcommand{\Ostar}{O^{*}}
\newcommand{\OPT}{\operatorname{OPT}}
\newcommand{\sat}{\operatorname{sat}}
\newcommand{\cost}{\operatorname{cost}}
\newcommand{\flip}{\operatorname{flip}}
\newcommand{\solver}[1]{\textsc{#1}}

\title{Accumulating Local Pruning Constraints for Exact Max-SAT}
\author{Konstantin Kutzkov\\
  \small \texttt{kutzkov@gmail.com}} 
\date{December 2026}

\begin{document}
\maketitle

\begin{abstract}
We introduce \emph{pruning constraints} as a general technique for accelerating exact branching algorithms for Maximum Satisfiability (Max-SAT). Comparing the two truth values of a variable on the clauses containing it yields hard constraints over its neighboring variables. We prove that enforcing these constraints for all variables at once preserves an optimal solution, and that on sparse formulas they cut the number of candidate assignments exponentially in the size of an independent set of the interaction graph. Experiments with a simple DPLL algorithm confirm sharp search-tree reductions on sparse formulas. Extending the technique to partial and weighted Max-SAT, we design \solver{MaxACDC}, a new exact solver built on \solver{MaxCDCL}. \solver{MaxACDC} maintains constraints lazily outside the clause database and uses them both to improve feasible solutions and to learn conflict clauses during backtracking. Evaluated on the MaxSAT Evaluation 2026 Exact benchmarks, \solver{MaxACDC} achieves consistent improvements over \solver{MaxCDCL}---for example, solving nine additional unweighted instances with a $4.27\%$ PAR-2 reduction, cutting CPU time by $37.4\%$ across commonly solved weighted instances where the constraints are active, and solving up to $29$ additional weighted instances under $1$--$5$~minute time limits.
\end{abstract}

\section{Introduction}
\label{sec:intro}

Maximum Satisfiability (Max-SAT) is the optimization counterpart of Boolean Satisfiability (SAT): given a propositional formula in conjunctive normal form (CNF), find a truth assignment that satisfies as many clauses as possible. In the more general Weighted Partial Max-SAT formulation, the clauses are divided into \emph{hard} clauses that must all be satisfied and \emph{soft} clauses carrying positive weights, and the goal is to satisfy every hard clause while maximizing the total weight of satisfied soft clauses---or equivalently minimizing the weight of falsified ones \citep{Bacchus2021MaxSAT}. Because propositional logic offers a clean modeling language for discrete constraints and penalties, Max-SAT serves as a general-purpose optimization backend across artificial intelligence and operations research, with applications ranging from statistical physics and Ising spin glasses \citep{barahona1988application,huang2016finding} to biological network reasoning \citep{guerra2012reasoning}, computational protein design \citep{allouche2014computational}, planning, scheduling, and interpretable machine learning.

From a theoretical standpoint, Max-SAT is also a central problem in exact exponential algorithms. Whereas $2$-SAT is solvable in linear time, Max $2$-SAT (which already subsumes graph Max-Cut) is NP-hard, and improving on brute-force $\Ostar(2^n)$ search in polynomial space for general formulas on $n$ variables---where $\Ostar(\cdot)$ suppresses factors polynomial in the input size---remains a longstanding open problem \citep{Williams,WOEGINGER}. The only known algorithm beating $\Ostar(2^n)$ on arbitrary Max $2$-SAT instances uses fast matrix multiplication and exponential space $\Ostar(2^{2n/3})$ \citep{Williams}. Polynomial-space improvements over $\Ostar(2^n)$ have instead been obtained in terms of the number of clauses \citep{SS07,KulikovK07,GaspersS12,xiao2022exact} or for formulas of bounded variable degree \citep{GK14,best_sparse_maxsat,Hastings}; fine-grained complexity results for related partial optimization problems have likewise drawn renewed attention \citep{Bliznets2026}.

\subsection{Accumulating Local Pruning Constraints}
\label{sec:intro_constraints}

Exact branching algorithms for SAT and Max-SAT descend from the Davis--Putnam--Logemann--Loveland (DPLL) procedure \citep{Davis1960,Davis1962}: choose a variable $v$, explore the branch $v = 1$, and then backtrack to $v = 0$. In decision SAT, backtracking from $v = 1$ tells us that no satisfying assignment exists with $v = 1$. In Max-SAT, by contrast, both branches may contain feasible assignments, so standard branch-and-bound algorithms prune the $v = 0$ subtree only through global objective lower bounds.

Yet a simple local comparison carries far more information. Flipping the truth value of a single variable $v$ affects only the clauses containing $v$ or $\neg v$; every other clause keeps the same truth value. For any assignment to the remaining variables, whether $v = 1$ or $v = 0$ satisfies more clause weight therefore depends \emph{only} on the variables that share a clause with $v$. Once the branch $v = 1$ has been considered, the branch $v = 0$ need only explore assignments to $v$'s neighbors under which setting $v = 0$ is strictly better than setting $v = 1$. Writing this comparison as a hard logical requirement yields a \emph{pruning constraint} over $v$ and its neighbors; symmetrically, the branch $v = 1$ cannot contain an optimal assignment whenever flipping $v$ to $0$ would strictly improve the score, giving a matching non-strict companion constraint.

The idea of deriving optimality-preserving constraints from local branching comparisons goes back to our earlier clause-learning analysis for worst-case Max-SAT bounds \citep{KulikovK07}. In this paper, we develop local pruning constraints into a general theoretical and practical framework. Crucially, the constraints for \emph{all} variables can be enforced simultaneously without losing global optimality, independently of the branching order. When both the strict and non-strict constraints are enforced together, every variable becomes a deterministic function of its neighbors in the variable interaction graph. Fixing the variables outside any independent set of the interaction graph immediately fixes every variable inside the independent set without further branching---cutting the number of candidate assignments exponentially in the size of the independent set. On sparse formulas, where the interaction graph has large independent sets and each constraint involves few neighbors, these local rules accumulate and sharply reduce the search tree. (A companion preliminary technical report \citep{Kutzkov2026} analyzes the complementary asymptotic regime of dense Max $2$-SAT and dense stochastic block models; the present paper introduces the general pruning-constraint framework, studies its sparse search-tree behavior, extends it to Weighted Partial Max-SAT, and develops a full practical solver.)

\subsection{Pruning Constraints in Modern Max-SAT Solvers}
\label{sec:intro_solvers}

On the practical side, modern SAT solvers based on conflict-driven clause learning (CDCL) \citep{MarquesSilva1999,Moskewicz2001,EenSorensson2003} have driven rapid progress in exact Max-SAT solving \citep{Ansotegui2013,Bacchus2021MaxSAT}. Today's leading exact Max-SAT systems span three main paradigms, alongside hybrid architectures that combine them. \emph{Core-guided solvers} iteratively extract unsatisfiable soft cores and relax them via cardinality or pseudo-Boolean constraints---from foundational algorithms \citep{FuMalik2006,Morgado2014} to solvers such as \solver{Open-WBO} \citep{Martins2014OpenWBO}, \solver{RC2} \citep{Ignatiev2019RC2}, \solver{UWrMaxSat} \citep{Piotrow2020}, \solver{CGSS} \citep{Ihalainen2021CGSS}, and \solver{CASHWMaxSAT} \citep{Pan2025CASHWMaxSAT}. \emph{Implicit hitting-set (IHS) solvers} decouple SAT-based core extraction from an external hitting-set or integer-programming optimizer, as in \solver{MaxHS} \citep{Davies2011,Berg2020AbstractCores} and \solver{LMHS} \citep{Saikko2016LMHS}. \emph{Branch-and-bound solvers} search directly over variable assignments with lower-bound inference---evolving from inference-based solvers such as \solver{MaxSatz} \citep{Li2007MaxSatz} and \solver{MiniMaxSat} \citep{Heras2008MiniMaxSat} to clause-learning branch-and-bound engines such as \solver{MaxCDCL} \citep{Li2021MaxCDCL,Li2025LowerBound} and \solver{WMaxCDCL} \citep{Coll2025WMaxCDCL}. Finally, \emph{hybrid and unified architectures} blend complementary approaches, combining core-guided search with solution-improving linear search \citep{Paxian2018Pacose,Berg2019Loandra}, unifying core-guided, hitting-set, and objective-bounding search via abstract cores \citep{Ihalainen2024Unifying}, or pairing SAT-based and branch-and-bound engines with mixed-integer programming solvers such as \solver{SCIP} \citep{MSE2026}.

Branch-and-bound CDCL solvers provide a natural home for pruning constraints because, like DPLL, they maintain an explicit partial assignment over the original variables and search directly in that space. Moving from pure Max-SAT theory to an industrial solver, however, raises two concrete challenges. First, real-world benchmarks contain hard clauses, so flipping a variable is valid only when it does not falsify any hard clause; moreover, encoding pruning constraints upfront into permanent CNF clauses inflates memory and slows propagation on large formulas. Second, pruning dominated branches aggressively during forward search removes valid non-canonical feasible solutions, which can delay finding good feasible solutions even while speeding up bound proofs.

To overcome both challenges, we present \solver{MaxACDC} (and its weighted extension \solver{WMaxACDC}), built directly on top of standalone \solver{MaxCDCL} and \solver{WMaxCDCL}. Rather than adding upfront clauses, \solver{MaxACDC} keeps the pruning constraints lazily outside the clause database and uses them in a unified dual role: constructively improving feasible solutions as soon as CDCL finds them, while checking for dominance violations and learning conflict clauses only after real conflicts trigger backtracking.

\subsection{Contributions and Overview}
\label{sec:intro_contributions}

This paper makes four main contributions spanning theory, algorithmic analysis, solver engineering, and empirical evaluation:
\begin{enumerate}
  \item \emph{Theoretical framework (Section~\ref{sec:pure_maxsat}):} We introduce and formally define comparison-driven local pruning constraints for (weighted) Max-SAT, prove that enforcing all of them simultaneously preserves an optimal assignment (Theorem~\ref{thm:simultaneous_soundness}), and establish the underlying mechanism for pruning the search space of a branching algorithm (Theorem~\ref{thm:independent_set}).
  \item \emph{Search-tree pruning analysis (Section~\ref{sec:synthetic}):} Using exact variable assignment enumeration and a simple DPLL algorithm, we measure how pruning constraints shrink candidate sets and search trees across four well-established models for generating random graph and CNF instances with varying parameters. These experiments verify the theoretical results and show how pruning constraints rule out dominated partial assignments early in the branching process, leading to exponential reductions in search-tree size. In particular, we demonstrate how pruning depth drives the gap between sparse and dense formulas.
  \item \emph{New Max-SAT solver (Section~\ref{sec:maxacdc}):} We design \solver{MaxACDC} (Accumulating Comparison-Driven Constraints for Max-SAT), a new Max-SAT solver that builds upon the \solver{MaxCDCL} solver and leverages pruning constraints. In particular, we extend pruning constraints to (Weighted) Partial Max-SAT, which combines hard and soft clauses (Theorem~\ref{thm:wpms_soundness}). We introduce lazy evaluation of constraints together with several practical refinements, and formally prove that \solver{MaxACDC} and its weighted version \solver{WMaxACDC} correctly solve Partial Max-SAT (Theorem~\ref{thm:solver_exactness}).
  \item \emph{Empirical evaluation and limitations (Sections~\ref{sec:mse2026}--\ref{sec:failure_modes}):} We evaluate \solver{MaxACDC} and \solver{WMaxACDC} against standalone \solver{MaxCDCL} and \solver{WMaxCDCL} across all $1{,}216$ unweighted and weighted Exact benchmarks of MaxSAT Evaluation 2026 \citep{MSE2026,jabs2026maxsat}, achieving statistically significant improvements on both tracks. On average, PAR-2 scores improve by several percentage points, and on several benchmark families the running time improves substantially---by an order of magnitude or more. In Section~\ref{sec:failure_modes}, we also analyze the benchmark regimes and classes of instances where pruning constraints do not help, before discussing future work and concluding in Section~\ref{sec:related_conclusions}.
\end{enumerate}

The source code for \solver{MaxACDC} and \solver{WMaxACDC}, together with the synthetic evaluation and benchmark scripts, is available at \url{https://github.com/konstantinkutzkov/MaxACDC}.

\section{Pruning Constraints for Max-SAT}
\label{sec:pure_maxsat}

We first develop pruning constraints in the standard setting of Max-SAT, where every clause is soft and every complete truth assignment is feasible. This isolates the core algorithmic idea---using local single-variable comparisons to prune partial assignments that cannot improve on the opposite branch---before we introduce hard clauses and the \solver{MaxACDC} solver in Section~\ref{sec:maxacdc}.

\subsection{Setup and Notation}
\label{sec:pure_setup}

Let $V$ be a finite set of $n$ Boolean variables. A \emph{literal} is a variable $v \in V$ (positive) or its negation $\neg v$ (negative); for any literal $\ell \in \{v, \neg v\}$, we write $\bar{\ell}$ for its complement, so $\bar{v} = \neg v$ and $\overline{\neg v} = v$. A \emph{clause} $c$ is a disjunction of literals over distinct variables, which we also identify with the set of its literals; we assume no clause is tautological (contains both $v$ and $\neg v$), since tautologies are satisfied by every assignment. A \emph{weighted Max-SAT formula} $F$ over $V$ is a finite set of distinct clauses, each carrying a positive weight $w(c) > 0$ (duplicate copies of a clause are combined by summing their weights). In unweighted Max-SAT, $w(c) = 1$ for every $c \in F$.

We identify a \emph{complete assignment} with a binary vector $x \in \{0,1\}^n$, writing $x(v) \in \{0,1\}$ for the truth value assigned to $v \in V$. A \emph{partial assignment} assigns truth values in $\{0,1\}$ to a subset $U \subseteq V$, and a \emph{completion} of it is a complete assignment $x \in \{0,1\}^n$ whose restriction $x|_U$ to $U$ coincides with it. A literal $\ell$ is \emph{satisfied} by $x$, written $x \models \ell$, if $\ell = v$ and $x(v) = 1$, or $\ell = \neg v$ and $x(v) = 0$; otherwise $\ell$ is \emph{falsified} by $x$, written $x \not\models \ell$. When the assignment is clear from context, we also write $\ell = 1$ for $x \models \ell$ and $\ell = 0$ for $x \not\models \ell$. A clause $c$ is \emph{satisfied} by $x$, written $x \models c$, if $x \models \ell$ for at least one literal $\ell \in c$, and \emph{falsified} otherwise, written $x \not\models c$. By convention, the empty disjunction is falsified by every assignment. The notation $\models$ and $\not\models$ extends verbatim to any partial assignment that assigns all variables occurring in $\ell$ or $c$.

The \emph{score} of a complete assignment $x \in \{0,1\}^n$ is the total weight of clauses it satisfies,
\[
  \sat_F(x) = \sum_{c \in F \,:\, x \models c} w(c),
\]
and the Max-SAT optimum is $\OPT(F) = \max_{x \in \{0,1\}^n} \sat_F(x)$. For a variable $v \in V$, define the map $\flip_v \colon \{0,1\}^n \to \{0,1\}^n$ that inverts the value of $v$ and leaves all other variables unchanged:
\[
  \bigl(\flip_v(x)\bigr)(u) = \begin{cases}
    1 - x(v), & \text{if } u = v, \\
    x(u),     & \text{if } u \in V \setminus \{v\}.
  \end{cases}
\]

For a literal $\ell \in \{v, \neg v\}$, let $F(\ell) = \{c \in F : \ell \in c\}$ be the set of clauses containing $\ell$, and let
\[
  W(\ell) = \sum_{c \in F(\ell)} w(c)
\]
be their total weight. For any clause $c \in F(\ell)$, write $R(c, \ell) = c \setminus \{\ell\}$ for the \emph{rest} of $c$---a disjunction of literals on variables in $V \setminus \{v\}$ (if $c = (\ell)$ is a unit clause, then $R(c, \ell)$ is the empty disjunction). Finally, the \emph{interaction graph} (or primal graph) of $F$ is the undirected graph $G_F = (V, E_F)$ whose vertices are the variables $V$, with an edge $\{u, v\} \in E_F$ between two distinct variables $u, v \in V$ whenever some clause $c \in F$ contains a literal of $u$ and a literal of $v$ (in either polarity). We write $N_F(v) = \{u \in V : \{u, v\} \in E_F\}$ for the neighborhood of $v$ in $G_F$, and $\deg_{G_F}(v) = |N_F(v)|$ for its degree.

\subsection{Single-Flip Comparisons and Pruning Constraints}
\label{sec:pure_constraints}

\paragraph{Intuition: pruning suboptimal partial assignments early.}
Consider a DPLL branching algorithm \citep{Davis1962} that selects an unassigned variable $v$, explores the branch $v = 1$ first, and then backtracks to the branch $v = 0$. Inside the $v = 0$ subtree, the algorithm extends a partial assignment one variable at a time in search of a complete assignment $x$ that beats the best solution found so far. Every completion $x$ inside the $v = 0$ subtree has a twin $\flip_v(x)$ in the already-explored $v = 1$ subtree. Regardless of how the still-unassigned variables are later set, every clause outside $F(v) \cup F(\neg v)$ takes the same truth value under $x$ and under $\flip_v(x)$. The two twins can differ in score only on clauses in $F(v) \cup F(\neg v)$, whose remaining literals all lie on the neighboring variables $N_F(v)$: a clause $c \in F(v)$ favors $v = 1$ if its rest $R(c, v)$ ends up falsified, whereas a clause $c \in F(\neg v)$ favors $v = 0$ only if its rest $R(c, \neg v)$ ends up falsified.

This local comparison lets the algorithm prune a \emph{partial} assignment long before reaching a leaf of the search tree. As variables in $N_F(v)$ are assigned along a branch with $v = 0$, some clauses $c \in F(v)$ have all literals of $R(c, v)$ falsified (locking in a gain of $w(c)$ for $v = 1$), while some clauses $c \in F(\neg v)$ have a literal of $R(c, \neg v)$ satisfied (so setting $v = 0$ is no longer needed to satisfy them). As soon as the partial assignment commits enough clause weight in favor of $v = 1$ that \emph{no} completion of the remaining unassigned variables can make $v = 0$ strictly beat $v = 1$, every completion of this partial assignment is guaranteed to be no better than its twin already examined under $v = 1$. The algorithm can therefore abandon the entire subtree immediately. Symmetrically, even inside the $v = 1$ branch (and regardless of branching order), whenever a partial assignment over $N_F(v)$ already guarantees that flipping $v$ from $1$ to $0$ would strictly improve every completion, no optimal assignment can extend that partial assignment, and the subtree can again be pruned immediately.

\paragraph{Formal definition.}
Fix a variable $v \in V$ and choose a \emph{preferred literal} $\ell_v \in \{v, \neg v\}$ (for instance, the literal with larger incident weight, or any fixed polarity). Given an assignment $y \in \{0,1\}^{n-1}$ to the variables in $V \setminus \{v\}$, let $x_1, x_0 \in \{0,1\}^n$ be its two extensions with $x_1 \models \ell_v$ and $x_0 \models \bar{\ell}_v$. The \emph{local gain} of the preferred value over the non-preferred value is
\begin{equation}
  \mathrm{gain}(\ell_v; y)
  \;=\; \sat_F(x_1) - \sat_F(x_0)
  \;=\; \sum_{c \in F(\ell_v)} w(c)\,\mathbf{1}\bigl[y \not\models R(c, \ell_v)\bigr]
      - \sum_{c \in F(\bar{\ell}_v)} w(c)\,\mathbf{1}\bigl[y \not\models R(c, \bar{\ell}_v)\bigr],
  \label{eq:local_gain}
\end{equation}
where $\mathbf{1}[\cdot] \in \{0,1\}$ is the indicator function. Because every literal in $R(c, \ell_v)$ and $R(c, \bar{\ell}_v)$ belongs to a variable in $N_F(v)$, $\mathrm{gain}(\ell_v; y)$ depends only on $y|_{N_F(v)}$.

To rewrite~\eqref{eq:local_gain} without subtraction so that every clause contributes with a positive weight, we substitute $\mathbf{1}[y \not\models R(c, \bar{\ell})] = 1 - \mathbf{1}[y \models R(c, \bar{\ell})]$. For any variable $v \in V$, any literal $\ell \in \{v, \neg v\}$, and any assignment $y$ to $V \setminus \{v\}$ (or, equivalently, to $N_F(v)$, since no other variables appear), define
\begin{equation}
  \Phi_{\ell}(y)
  \;=\; \sum_{c \in F(\ell)} w(c)\,\mathbf{1}\bigl[y \not\models R(c, \ell)\bigr]
       + \sum_{c \in F(\bar{\ell})} w(c)\,\mathbf{1}\bigl[y \models R(c, \bar{\ell})\bigr].
  \label{eq:phi_def}
\end{equation}
Intuitively, $\Phi_{\ell}(y)$ is the total weight of clauses favoring $\ell = 1$ under $y$: clauses in $F(\ell)$ that need $\ell = 1$ because $y \not\models R(c, \ell)$, together with clauses in $F(\bar{\ell})$ already satisfied without setting $\bar{\ell} = 1$ because $y \models R(c, \bar{\ell})$. Evaluating~\eqref{eq:phi_def} at $\ell = \ell_v$ and $\ell = \bar{\ell}_v$ yields the identities
\begin{equation}
  \Phi_{\ell_v}(y) = W(\bar{\ell}_v) + \mathrm{gain}(\ell_v; y),
  \qquad
  \Phi_{\bar{\ell}_v}(y) = W(\ell_v) - \mathrm{gain}(\ell_v; y),
  \label{eq:phi_identities}
\end{equation}
and in particular $\Phi_{\ell_v}(y) + \Phi_{\bar{\ell}_v}(y) = W(\ell_v) + W(\bar{\ell}_v)$.

\begin{definition}[Strict and Non-Strict Pruning Constraints]
\label{def:pure_pruning}
Fix a variable $v \in V$ and a preferred literal $\ell_v \in \{v, \neg v\}$. For any complete assignment $x \in \{0,1\}^n$, let $y = x|_{V \setminus \{v\}}$. We associate two hard constraints over $v$ and $N_F(v)$:
\begin{enumerate}
  \item $x$ satisfies the \emph{strict pruning constraint} $C(\ell_v)$ if
  \begin{equation}
    C(\ell_v):\qquad x \not\models \ell_v \implies \Phi_{\ell_v}(y) < W(\bar{\ell}_v).
    \label{eq:strict_pure}
  \end{equation}
  When clause weights are integers, the strict inequality is $\Phi_{\ell_v}(y) \le W(\bar{\ell}_v) - 1$.
  \item $x$ satisfies the \emph{non-strict companion constraint} $C'(\ell_v)$ if
  \begin{equation}
    C'(\ell_v):\qquad x \models \ell_v \implies \Phi_{\bar{\ell}_v}(y) \le W(\ell_v)
    \qquad \bigl(\text{equivalently, } \Phi_{\ell_v}(y) \ge W(\bar{\ell}_v)\bigr).
    \label{eq:nonstrict_pure}
  \end{equation}
\end{enumerate}
\end{definition}

By~\eqref{eq:phi_identities}, a complete assignment $x \in \{0,1\}^n$ violates $C(\ell_v)$ if and only if $x \models \bar{\ell}_v$ and $\sat_F(\flip_v(x)) \ge \sat_F(x)$; it violates $C'(\ell_v)$ if and only if $x \models \ell_v$ and $\sat_F(\flip_v(x)) > \sat_F(x)$. Writing $\Phi_{\ell_v}(y)$ and $\Phi_{\bar{\ell}_v}(y)$ with positive weights is what enables early pruning on partial assignments: as a branching algorithm assigns neighbors of $v$, an indicator in~\eqref{eq:phi_def} for $\Phi_{\ell_v}(y)$ becomes permanently equal to $1$ (contributing $w(c)$) as soon as all literals of $R(c, \ell_v)$ are falsified (for $c \in F(\ell_v)$) or at least one literal of $R(c, \bar{\ell}_v)$ is satisfied (for $c \in F(\bar{\ell}_v)$). Thus the lower bound given by the sum of already-determined terms can only grow as the search descends. As soon as this partial sum reaches $W(\bar{\ell}_v)$ while $\ell_v = 0$, no completion can satisfy $C(\ell_v)$ and the subtree can be pruned immediately (and symmetrically for $\Phi_{\bar{\ell}_v}(y)$ and $C'(\ell_v)$ when $\ell_v = 1$). Classic reduction rules can be seen as special cases: if $\bar{\ell}_v$ does not occur ($W(\bar{\ell}_v) = 0$, a pure literal), or if the total weight of unit clauses $(\ell_v)$ is at least $W(\bar{\ell}_v)$ (unit-clause domination), then $\Phi_{\ell_v}(y) \ge W(\bar{\ell}_v)$ for every $y$, so $C(\ell_v)$ forbids $\ell_v = 0$ unconditionally and forces $\ell_v = 1$.

\begin{example}[A Five-Clause Illustration]
\label{ex:five_clause}
Suppose $F$ is unweighted and a variable $v$ appears only in the five clauses $(v \vee a)$, $(v \vee b)$, $(v \vee c \vee f)$, $(\neg v \vee d)$, and $(\neg v \vee e)$ over distinct variables $a,b,c,d,e,f$, with preferred literal $\ell_v = v$. Here $W(v) = 3$ and $W(\neg v) = 2$. Identifying each literal with its truth value in $\{0,1\}$ under $y$, the four binary clauses contribute single literals to~\eqref{eq:phi_def}, whereas the ternary clause $(v \vee c \vee f)$ has rest $c \vee f$ and contributes the conjunction indicator $\mathbf{1}[y \not\models (c \vee f)]$ (equal to $1$ only when $c = f = 0$) to $\Phi_v(y)$ and the disjunction indicator $\mathbf{1}[y \models (c \vee f)]$ to $\Phi_{\neg v}(y)$. The two constraints therefore read
\begin{align*}
  C(v):&\quad v = 0 \implies \bar{a} + \bar{b} + \mathbf{1}\bigl[y \not\models (c \vee f)\bigr] + d + e \le 1, \\
  C'(v):&\quad v = 1 \implies a + b + \mathbf{1}\bigl[y \models (c \vee f)\bigr] + \bar{d} + \bar{e} \le 3.
\end{align*}
Out of the $64$ assignments to $(a,b,c,d,e,f)$, $16$ satisfy $C(v)$ when $v = 0$, and the complementary $48$ satisfy $C'(v)$ when $v = 1$. Together, the two constraints eliminate half of the $128$ assignments to $\{v,a,b,c,d,e,f\}$ and determine $v$ uniquely from its six neighbors.
\end{example}

\paragraph{Special case: Max 2-SAT.}
When every clause of $F$ has length at most $2$ and unit weight, let $d_1(\ell)$ denote the number of unit clauses $(\ell)$ in $F$. Identifying each literal with its truth value in $\{0,1\}$ under $y$, every indicator in~\eqref{eq:phi_def} collapses to a constant or a single literal: $\mathbf{1}[y \not\models R(c, \ell_v)]$ is $1$ for every unit clause $(\ell_v)$ and equals $\bar{u}$ for every binary clause $(\ell_v \vee u)$, while $\mathbf{1}[y \models R(c, \bar{\ell}_v)]$ is $0$ for every unit clause $(\bar{\ell}_v)$ and equals $w$ for every binary clause $(\bar{\ell}_v \vee w)$. Subtracting the $d_1(\ell_v)$ unit clauses from both sides turns $C(\ell_v)$ into the linear cardinality inequality
\[
  C(\ell_v):\qquad \ell_v = 0 \implies \sum_{(\ell_v \vee u) \in F} \bar{u} + \sum_{(\bar{\ell}_v \vee w) \in F} w \;\le\; |F(\bar{\ell}_v)| - d_1(\ell_v) - 1,
\]
and $C'(\ell_v)$ takes the symmetric form
\[
  C'(\ell_v):\qquad \ell_v = 1 \implies \sum_{(\bar{\ell}_v \vee w) \in F} \bar{w} + \sum_{(\ell_v \vee u) \in F} u \;\le\; |F(\ell_v)| - d_1(\bar{\ell}_v).
\]
This linear form also arises dynamically during branching whenever a partial assignment shortens higher-arity clauses. Returning to Example~\ref{ex:five_clause}, once a partial assignment sets $f = 0$, the ternary clause $(v \vee c \vee f)$ reduces to the binary clause $(v \vee c)$, placing the neighborhood of $v$ in the Max 2-SAT case: $\mathbf{1}[y \not\models (c \vee f)]$ simplifies to $\bar{c}$ and $\mathbf{1}[y \models (c \vee f)]$ simplifies to $c$, so the two constraints collapse to the linear cardinality inequalities
\[
  C(v):\; v = 0 \implies \bar{a} + \bar{b} + \bar{c} + d + e \le 1,
  \qquad
  C'(v):\; v = 1 \implies a + b + c + \bar{d} + \bar{e} \le 3,
\]
satisfied by $6$ and $26$ of the $32$ assignments to $(a,b,c,d,e)$, respectively. Conversely, setting $f = 1$ satisfies $(v \vee c \vee f)$ outright ($\mathbf{1}[y \not\models (c \vee f)] = 0$ and $\mathbf{1}[y \models (c \vee f)] = 1$), simplifying the constraints to $\bar{a} + \bar{b} + d + e \le 1$ and $a + b + \bar{d} + \bar{e} \le 2$.

\subsection{Simultaneous Soundness}
\label{sec:pure_soundness}

For any collection $\mathcal{C}$ of hard constraints over $V$, let $\mathcal{V}(\mathcal{C}) \subseteq \{0,1\}^n$ denote the set of complete assignments satisfying every constraint in $\mathcal{C}$ (the \emph{valid assignments} for $\mathcal{C}$), and define
\[
  \OPT(F, \mathcal{C}) = \max_{x \in \mathcal{V}(\mathcal{C})} \sat_F(x).
\]
A single constraint $C(\ell_v)$ is obviously sound because any assignment with $\ell_v = 0$ that violates $C(\ell_v)$ is matched by a no-worse assignment with $\ell_v = 1$. A subtler question is whether constraints for \emph{many} variables can be enforced simultaneously: flipping $v$ might lead to an assignment already excluded by another variable's constraint, creating a cycle of eliminations among tied optima. A short maximality argument rules this out for any choice of preferred literals.

\begin{theorem}[Simultaneous Soundness]
\label{thm:simultaneous_soundness}
Let $F$ be a weighted Max-SAT formula on $V$, let $(\ell_v)_{v \in V}$ be any choice of preferred literals, and let $\mathcal{C}^+ = \{C(\ell_v), C'(\ell_v) : v \in V\}$. Then there exists an optimal assignment $x^* \in \{0,1\}^n$ of $F$ such that $x^* \in \mathcal{V}(\mathcal{C}^+)$. Consequently, for every subset $\mathcal{C} \subseteq \mathcal{C}^+$,
\[
  \OPT(F, \mathcal{C}) = \OPT(F).
\]
\end{theorem}
\begin{proof}
Among all optimal assignments $x \in \{0,1\}^n$ achieving $\sat_F(x) = \OPT(F)$, choose an assignment $x^*$ that maximizes the number of variables set to their preferred literal, $\bigl|\{v \in V : x^* \models \ell_v\}\bigr|$. Fix any variable $v \in V$.
\begin{itemize}
  \item If $x^* \models \ell_v$, then $\sat_F(\flip_v(x^*)) \le \OPT(F) = \sat_F(x^*)$, so $x^*$ satisfies $C'(\ell_v)$.
  \item If $x^* \models \bar{\ell}_v$, suppose for contradiction that $x^*$ violates $C(\ell_v)$. Then $\sat_F(\flip_v(x^*)) \ge \sat_F(x^*) = \OPT(F)$, so $\flip_v(x^*)$ is also optimal for $F$ yet satisfies strictly one more preferred literal than $x^*$, contradicting the choice of $x^*$.
\end{itemize}
Hence $x^*$ satisfies both $C(\ell_v)$ and $C'(\ell_v)$ for every $v \in V$, so $x^* \in \mathcal{V}(\mathcal{C}^+) \subseteq \mathcal{V}(\mathcal{C})$. Because $\mathcal{V}(\mathcal{C}) \subseteq \{0,1\}^n$, we have $\OPT(F, \mathcal{C}) \le \OPT(F)$, while $x^*$ witnesses $\OPT(F, \mathcal{C}) \ge \sat_F(x^*) = \OPT(F)$.
\end{proof}

Theorem~\ref{thm:simultaneous_soundness} has two algorithmic consequences. First, pruning constraints do not depend on a fixed DPLL branching order: once a global preference $(\ell_v)_{v \in V}$ is chosen, any subset $\mathcal{C} \subseteq \mathcal{C}^+$ may be enforced under arbitrary variable orderings. Second, the single assignment $x^*$ satisfies \emph{all} constraints in $\mathcal{C}^+$ simultaneously, so the constraints interact globally and shrink the set of surviving assignments far beyond what any individual constraint removes on its own.

\subsection{Functional Determination and Independent-Set Bounds}
\label{sec:pure_theorem}

The joint effect of adding both $C(\ell_v)$ and $C'(\ell_v)$ for every variable is that every variable becomes a deterministic function of its neighbors in $G_F$: once the variables in $N_F(v)$ are assigned, exactly one truth value of $v$ satisfies both constraints. In general, we cannot exploit this functional relation for all $n$ variables simultaneously because adjacent variables depend mutually on one another.

Independent sets of $G_F$ break this circularity cleanly. Recall that an \emph{independent set} of $G_F = (V, E_F)$ is a subset $I \subseteq V$ containing no edge of $E_F$ (no clause of $F$ contains two variables from $I$), and the \emph{independence number} $\alpha(G_F)$ is the size of a largest independent set. For any independent set $I$, every neighbor of every variable $v \in I$ lies in $V \setminus I$. Once $V \setminus I$ is fixed, the variables in $I$ become completely decoupled: each $v \in I$ has its entire neighborhood assigned, so $C(\ell_v)$ and $C'(\ell_v)$ immediately fix its unique valid value without further branching. Every assignment to $V \setminus I$ therefore extends to at most one valid assignment in $\mathcal{V}(\mathcal{C}^+)$, bounding $|\mathcal{V}(\mathcal{C}^+)|$ by $2^{n - |I|}$ and hence by $2^{n - \alpha(G_F)}$.

\begin{theorem}[Functional Determination and Independent-Set Bound]
\label{thm:independent_set}
Let $F$ be a weighted Max-SAT formula on $n$ variables with interaction graph $G_F = (V, E_F)$, let $(\ell_v)_{v \in V}$ be any choice of preferred literals, and let $\mathcal{C}^+ = \{C(\ell_v), C'(\ell_v) : v \in V\}$. Then:
\begin{enumerate}
  \item[(a)] For every variable $v \in V$ and every assignment $y$ to its neighborhood $N_F(v)$, there is a unique truth value of $v$ satisfying both $C(\ell_v)$ and $C'(\ell_v)$ together with $y$, namely $\ell_v = 1$ if $\Phi_{\ell_v}(y) \ge W(\bar{\ell}_v)$ and $\ell_v = 0$ otherwise.
  \item[(b)] Let $I \subseteq V$ be any independent set of $G_F$. Two valid assignments in $\mathcal{V}(\mathcal{C}^+)$ that agree on $V \setminus I$ are identical. In particular, $|\mathcal{V}(\mathcal{C}^+)| \le 2^{n - \alpha(G_F)}$.
  \item[(c)] Consider any branching algorithm that branches on all variables in $V \setminus I$ before those in $I$ and evaluates (or propagates) $\mathcal{C}^+$ once $V \setminus I$ is assigned. Once every variable in $V \setminus I$ is assigned, the unique valid value of each variable $v \in I$ is determined directly from $C(\ell_v)$ and $C'(\ell_v)$ in time linear in the total size of the clauses in $F(v) \cup F(\neg v)$, without further branching. Hence the search tree has at most $2^{n - |I|}$ leaves (and at most $2^{n - \alpha(G_F)}$ when $|I| = \alpha(G_F)$).
\end{enumerate}
\end{theorem}
\begin{proof}
For part~(a), fix $v \in V$ and an assignment $y$ to $N_F(v)$. Because $\Phi_{\ell_v}(y)$ depends only on $N_F(v)$, either $\Phi_{\ell_v}(y) \ge W(\bar{\ell}_v)$---in which case $C(\ell_v)$ forbids $\ell_v = 0$ while $C'(\ell_v)$ permits $\ell_v = 1$---or $\Phi_{\ell_v}(y) < W(\bar{\ell}_v)$---in which case $C'(\ell_v)$ forbids $\ell_v = 1$ while $C(\ell_v)$ permits $\ell_v = 0$. In either case, exactly one truth value of $v$ survives.

For part~(b), let $x, x' \in \mathcal{V}(\mathcal{C}^+)$ satisfy $x|_{V \setminus I} = x'|_{V \setminus I}$. Because $I$ is an independent set of $G_F$, every neighbor of any vertex $v \in I$ lies in $V \setminus I$. Thus $x|_{N_F(v)} = x'|_{N_F(v)}$, so part~(a) forces $x(v) = x'(v)$ for every $v \in I$, hence $x = x'$. Since there are $2^{n - |I|}$ assignments to $V \setminus I$, choosing $I$ of size $\alpha(G_F)$ yields $|\mathcal{V}(\mathcal{C}^+)| \le 2^{n - \alpha(G_F)}$.

For part~(c), once every variable in $V \setminus I$ is assigned, every variable in $N_F(v)$ is assigned for each $v \in I$. Consequently, for every clause $c \in F(\ell_v) \cup F(\bar{\ell}_v)$, all literals in $R(c, \ell_v)$ or $R(c, \bar{\ell}_v)$ are assigned, so $\Phi_{\ell_v}(y)$ is evaluated in a single pass over $F(v) \cup F(\neg v)$. Comparing $\Phi_{\ell_v}(y)$ against $W(\bar{\ell}_v)$ immediately fixes $v$ to its unique valid value from part~(a), so no variable in $I$ is ever branched on and the search tree has at most $2^{n - |I|}$ leaves.
\end{proof}

Notice why the non-strict companion $C'(\ell_v)$ is essential for Theorem~\ref{thm:independent_set}. The strict constraint $C(\ell_v)$ alone restricts only the non-preferred value $\ell_v = 0$; whenever $\Phi_{\ell_v}(y) < W(\bar{\ell}_v)$, $C(\ell_v)$ leaves both values of $v$ open, so parts~(a)--(c) fail without $C'(\ell_v)$. Moreover, $2^{n - \alpha(G_F)}$ is a worst-case upper bound: its proof uses only the constraints on variables inside $I$, whereas the constraints on variables in $V \setminus I$ further restrict which assignments to $V \setminus I$ are consistent with the induced values on $I$.

\begin{remark}
\label{rem:cnf_unit_prop}
Theorem~\ref{thm:independent_set}(c) also holds when the constraints in $\mathcal{C}^+$ are translated into CNF clauses rather than evaluated directly: under any CNF encoding that propagates the forced value once all neighbor variables are assigned (such as the direct covering-clause encoding or standard cardinality and pseudo-Boolean counters), unit propagation immediately fixes every variable in $I$ once $V \setminus I$ is assigned.
\end{remark}

\paragraph{Degree-based bounds via the Caro--Wei inequality.}
Computing $\alpha(G_F)$ exactly is itself NP-hard, so a natural question is how large an independent set $G_F$ is guaranteed to contain---and how large an independent set an algorithm can find efficiently---purely from the vertex degrees of $G_F$. The classical Caro--Wei bound \citep{Caro1979,Wei1981} gives an explicit, constructive answer for every weighted Max-SAT formula.

\begin{corollary}[Constructive Degree-Based Bound]
\label{cor:caro_wei}
Let $F$ be a weighted Max-SAT formula on $n$ variables with interaction graph $G_F = (V, E_F)$ and average interaction degree $\bar{d} = \frac{1}{n}\sum_{v \in V} \deg_{G_F}(v)$. Then:
\begin{enumerate}
  \item[(a)] Repeatedly selecting a vertex of minimum degree in the remaining induced subgraph of $G_F$, adding it to $I$, and deleting it together with its neighbors constructs an independent set $I \subseteq V$ of size
  \begin{equation}
    |I| \;\ge\; \sum_{v \in V} \frac{1}{\deg_{G_F}(v) + 1} \;\ge\; \frac{n}{\bar{d} + 1}
    \label{eq:caro_wei}
  \end{equation}
  in time $O(|V| + |E_F|)$.
  \item[(b)] Consequently, the set of valid assignments satisfies
  \begin{equation}
    |\mathcal{V}(\mathcal{C}^+)|
    \;\le\; 2^{\,n - \sum_{v \in V} \frac{1}{\deg_{G_F}(v) + 1}}
    \;\le\; 2^{\,n \cdot \frac{\bar{d}}{\bar{d} + 1}},
    \label{eq:caro_wei_valid}
  \end{equation}
  and branching on $V \setminus I$ before $I$ yields a search tree with at most $2^{\,n \cdot \bar{d}/(\bar{d} + 1)}$ leaves.
\end{enumerate}
\end{corollary}
\begin{proof}
We prove the first inequality in~\eqref{eq:caro_wei} by induction on $|V|$, following \citet{Wei1981}. The empty graph is trivial. Otherwise, let $u \in V$ have minimum degree $\delta = \deg_{G_F}(u)$, let $N_{G_F}[u] = \{u\} \cup N_F(u)$, and let $G'$ be the subgraph induced by $V' = V \setminus N_{G_F}[u]$. Every vertex $w \in N_{G_F}[u]$ satisfies $\deg_{G_F}(w) \ge \delta$, so deleting these $\delta + 1$ vertices removes at most $(\delta + 1)/(\delta + 1) = 1$ from the sum $\sum_{v \in V} (\deg_{G_F}(v) + 1)^{-1}$, while every remaining vertex $z \in V'$ has $\deg_{G'}(z) \le \deg_{G_F}(z)$ and hence $(\deg_{G'}(z) + 1)^{-1} \ge (\deg_{G_F}(z) + 1)^{-1}$. Thus $\sum_{z \in V'} (\deg_{G'}(z) + 1)^{-1} \ge \sum_{v \in V} (\deg_{G_F}(v) + 1)^{-1} - 1$, and adding $u$ to the inductively constructed independent set of $G'$ yields $|I| \ge \sum_{v \in V} (\deg_{G_F}(v) + 1)^{-1}$. Because $t \mapsto (t + 1)^{-1}$ is convex on $[0, \infty)$, Jensen's inequality gives $\frac{1}{n}\sum_{v \in V} (\deg_{G_F}(v) + 1)^{-1} \ge (\bar{d} + 1)^{-1}$, proving~\eqref{eq:caro_wei}. Maintaining the active vertices in a bucket queue indexed by current degree $0, \dots, |V| - 1$ (with doubly linked lists per bucket and a pointer to the current minimum non-empty bucket) allows selecting a minimum-degree vertex in amortized $O(1)$ time and updating each remaining neighbor's degree in $O(1)$ time per deleted incident edge, giving total time $O(|V| + |E_F|)$. Part~(b) follows directly from Theorem~\ref{thm:independent_set}(b)--(c).
\end{proof}

Corollary~\ref{cor:caro_wei} reveals cleanly how interaction-graph sparsity governs the exponent of the candidate space. Whenever a formula family has bounded average degree $\bar{d} = O(1)$, pruning constraints automatically reduce the search exponent by at least a constant fraction $1/(\bar{d} + 1)$ (for instance, to at most $2^{3n/4}$ when $\bar{d} = 3$ and at most $2^{4n/5}$ when $\bar{d} = 4$), and a simple linear-time greedy ordering achieves this bound without solving the maximum independent set problem. Conversely, when $\bar{d} = \Theta(n)$, the degree-based Caro--Wei guarantee itself collapses to $O(1)$ (even though structured dense graphs such as the complete bipartite graph $K_{n/2, n/2}$ still admit $\alpha(G_F) = n/2$); on dense random graphs such as $G(n, 1/2)$, the exact independence number is also only $O(\log n)$, so local functional determination over an independent set can no longer trim a linear number of variables on its own.

\paragraph{Application to Max-Cut.}
Unweighted Max-Cut on an undirected graph $G = (V, E)$ is the Max 2-SAT formula with the two clauses $(u \vee v)$ and $(\neg u \vee \neg v)$ for each edge $\{u, v\} \in E$, where $x(v) \in \{0,1\}$ indicates the side of vertex $v$. Its interaction graph $G_F$ coincides with $G$. Fix the preferred literal $\ell_v = v$ (side $1$) for every $v \in V$. For a vertex $v$ of degree $d = \deg_G(v)$ and an assignment $y$ to $N_G(v)$ with $k = \sum_{u \in N_G(v)} y(u)$ neighbors on side $1$, each edge $\{u, v\}$ contributes $1 - y(u)$ to both sums in~\eqref{eq:phi_def} for $\ell = v$, giving $\Phi_v(y) = 2(d - k)$, $\Phi_{\neg v}(y) = 2k$, and $W(v) = W(\neg v) = d$. Dividing by $2$ yields the two symmetric neighborhood rules
\[
  C(v):\; v = 0 \implies \sum_{u \in N_G(v)} \bigl(1 - y(u)\bigr) \le \left\lfloor \frac{d - 1}{2} \right\rfloor,
  \qquad
  C'(v):\; v = 1 \implies \sum_{u \in N_G(v)} y(u) \le \left\lfloor \frac{d}{2} \right\rfloor.
\]
Equivalently, $v$ takes value $1$ if and only if at most $d/2$ of its neighbors take value $1$. Several clean consequences follow immediately from Theorem~\ref{thm:independent_set} and Corollary~\ref{cor:caro_wei}:
\begin{itemize}
  \item \emph{Low-degree identities:} For $d = 1$ with neighbor $u$, $v$ must take the opposite value $1 - y(u)$ (the classic leaf reduction). For $d = 2$ with neighbors $a, b$, $v = 1$ if and only if $y(a) + y(b) \le 1$, i.e., $v = \neg(a \wedge b)$. For any odd degree $d$, ties never occur ($2k \ne d$), so every vertex takes its unique strict majority-opposite side and the preferred polarity plays no role.
  \item \emph{Regular graphs:} Any $d$-regular graph has average degree $\bar{d} = d$, so Corollary~\ref{cor:caro_wei} guarantees $|\mathcal{V}(\mathcal{C}^+)| \le 2^{n \cdot d/(d+1)}$ (at most $2^{3n/4}$ for $3$-regular graphs and $2^{4n/5}$ for $4$-regular graphs).
  \item \emph{Bipartite graphs:} Any bipartite graph has an independent set of size at least $n/2$ (the larger bipartition class), giving $|\mathcal{V}(\mathcal{C}^+)| \le 2^{n/2}$ directly from Theorem~\ref{thm:independent_set}(b).
\end{itemize}

\begin{example}[Independent-Set Determination on the $4$-Cycle]
\label{ex:c4_maxcut}
Consider unweighted Max-Cut on the $4$-cycle $C_4$ with vertices $v_1, v_2, v_3, v_4$ and edges $\{v_1, v_2\}, \{v_2, v_3\}, \{v_3, v_4\}, \{v_4, v_1\}$ ($n = 4$, $2^4 = 16$ complete assignments). Every vertex has degree $d = 2$, so by the low-degree identity above, $C(v)$ and $C'(v)$ force each vertex to equal the negated conjunction of its two neighbors:
\[
  v_1 = \neg(v_2 \wedge v_4), \qquad
  v_2 = \neg(v_1 \wedge v_3), \qquad
  v_3 = \neg(v_2 \wedge v_4), \qquad
  v_4 = \neg(v_1 \wedge v_3).
\]
The Caro--Wei bound gives $\alpha(C_4) \ge \lceil 4/(2+1) \rceil = 2$, which is attained by the maximum independent set $I = \{v_2, v_4\}$ with complement $V \setminus I = \{v_1, v_3\}$. Because no edge joins $v_2$ and $v_4$, fixing $(v_1, v_3)$ immediately determines $(v_2, v_4)$, leaving at most $2^{4 - 2} = 4$ candidates out of $16$:
\begin{itemize}
  \item $(v_1, v_3) = (0, 0)$ forces $(v_2, v_4) = (1, 1)$; checking $V \setminus I$ confirms $v_1 = \neg(1 \wedge 1) = 0$ and $v_3 = 0$, so $(0,1,0,1)$ \emph{survives} (cut value $4$).
  \item $(v_1, v_3) = (0, 1)$ forces $(v_2, v_4) = (1, 1)$; this \emph{violates} $C'(v_3)$ because $v_3 = 1$ has both neighbors equal to $1$, so it is eliminated.
  \item $(v_1, v_3) = (1, 0)$ forces $(v_2, v_4) = (1, 1)$; this \emph{violates} $C'(v_1)$ and is eliminated.
  \item $(v_1, v_3) = (1, 1)$ forces $(v_2, v_4) = (0, 0)$; checking $V \setminus I$ confirms $v_1 = \neg(0 \wedge 0) = 1$ and $v_3 = 1$, so $(1,0,1,0)$ \emph{survives} (cut value $4$).
\end{itemize}
Thus independent-set determination trims the space from $16$ assignments to $4$, and the constraints on $V \setminus I$ eliminate $2$ of those $4$ candidates, leaving only the $2$ optimal cuts. By contrast, under the strict constraints $\mathcal{C}_{\mathrm{strict}} = \{C(v_i)\}_{i=1}^4$ alone (which forbid only adjacent zeros), $7$ of the $16$ assignments survive---including the worst-possible assignment $(1,1,1,1)$ of cut value $0$.
\end{example}

\subsection{Why Sparsity Matters}
\label{sec:pure_sparsity}

Theorem~\ref{thm:independent_set}, Corollary~\ref{cor:caro_wei}, and the Max-Cut calculations explain why pruning constraints are much stronger on \emph{sparse} formulas than on dense ones. Three structural effects reinforce each other as variable degree $d$ decreases:

\begin{enumerate}
  \item \emph{Larger independent sets.} By Corollary~\ref{cor:caro_wei}, bounded-degree (and more generally sparse) interaction graphs have linear-sized independent sets $\alpha(G_F) \ge n/(\bar{d} + 1) = \Omega(n)$, yielding a constant-factor reduction in the exponent directly from local determination. In contrast, dense random graphs have $\alpha(G_F) = O(\log n)$, so local determination over an independent set removes only logarithmically many variables.
  \item \emph{Earlier pruning along a branch.} On a $d$-regular Max-Cut graph, $C(v)$ prunes a partial assignment as soon as $v = 0$ and $\lceil d/2 \rceil$ neighbors are assigned $0$, while $C'(v)$ prunes as soon as $v = 1$ and $\lfloor d/2 \rfloor + 1$ neighbors are assigned $1$. Both require roughly $d/2$ aligned neighbor assignments. When $d \in \{3, 4\}$, just two assigned neighbors already force $v$ or prune the branch high in the search tree. When $d = 40$, roughly twenty neighbors must align before a single constraint can act---by which depth objective bounds in branch-and-bound algorithms have often already closed the branch.
  \item \emph{Lower representation and checking cost.} Expressing a cardinality constraint $\sum_{i=1}^d t_i \le \lfloor d/2 \rfloor$ directly as a set of clauses requires $\binom{d}{\lfloor d/2 \rfloor + 1} = \Theta(2^d / \sqrt{d})$ clauses: only $6 + 4 = 10$ clauses per vertex at $d = 4$, compared to thousands at $d = 14$. Even compact polynomial-size encodings introduce auxiliary variables and clauses that grow with $d$, and checking a constraint directly at a node still requires inspecting the clauses incident to $v$.
\end{enumerate}

The same observation applies to clause length: a clause $c \in F(\ell_v)$ of length $k \ge 3$ contributes $w(c)$ to the first sum of~\eqref{eq:phi_def} only once all $k - 1$ literals of $R(c, \ell_v)$ are falsified, so short clauses trigger pruning much higher in the search tree than long ones. Theorem~\ref{thm:independent_set} and Corollary~\ref{cor:caro_wei} establish worst-case upper bounds on the number of valid assignments $|\mathcal{V}(\mathcal{C}^+)|$ that any exact algorithm enforcing $\mathcal{C}^+$ must consider, while Example~\ref{ex:c4_maxcut} and the sparsity analysis above suggest that actual pruning should be much stronger still---both in the size of $\mathcal{V}(\mathcal{C}^+)$ and in how early invalid branches are cut in a DPLL search tree. In Section~\ref{sec:synthetic}, we test both predictions directly on controlled structured formula families before turning to Weighted Partial Max-SAT and the design of \solver{MaxACDC} in Section~\ref{sec:maxacdc}.

\section{Search-Tree Pruning Behavior on Structured Formulas}
\label{sec:synthetic}

Section~\ref{sec:pure_maxsat} establishes two complementary claims about pruning constraints: first, Theorem~\ref{thm:independent_set} and Corollary~\ref{cor:caro_wei} show that the set of valid assignments $\mathcal{V}(\mathcal{C}^+)$ that an exact algorithm needs to consider is strictly bounded by $2^{n - \alpha(G_F)}$ (and hence by $2^{n \cdot \bar{d}/(\bar{d}+1)}$), while Example~\ref{ex:c4_maxcut} suggests that simultaneous interaction across all constraints shrinks $\mathcal{V}(\mathcal{C}^+)$ much further; second, Section~\ref{sec:pure_sparsity} predicts that lower variable degree and shorter clause length trigger pruning much higher in a branching tree. In this section, we test both claims directly in a controlled, implementation-independent setting. Rather than measuring wall-clock running times of an engineered Max-SAT system, we first determine the exact size of $\mathcal{V}(\mathcal{C}^+)$ relative to the theoretical bounds (Experiment~A), and then measure search-tree sizes and pruning depths of a minimal DPLL branching algorithm \citep{Davis1962} equipped \emph{only} with pruning-constraint propagation---with no objective bounds and no clause learning (Experiment~B). This isolates the combinatorial power of pruning constraints from every other algorithmic ingredient.

\subsection{Formula Families and Experimental Protocol}
\label{sec:sec3_setup}

We evaluate four textbook Max-SAT families chosen to vary degree, bipartiteness, edge density, clause length, and weight dispersion independently:
\begin{enumerate}
  \item \emph{Random $d$-regular Max-Cut:} Unweighted Max-Cut formulas (Section~\ref{sec:pure_theorem}) on simple $d$-regular graphs sampled via the configuration model: each vertex is assigned $d$ unmatched half-edges, pairs of unmatched half-edges are repeatedly drawn uniformly at random and joined into edges while rejecting self-loops and parallel edges, and the draw is restarted if no valid pairing remains. Preferred literals are set to $\ell_v = v$ for all $v \in V$.
  \item \emph{Two-dimensional toroidal $\pm 1$ Ising spin glasses:} For even integers $r, c \ge 4$, the \emph{$r \times c$ two-dimensional torus} is the graph on vertex set $V = \{0, \dots, r-1\} \times \{0, \dots, c-1\}$ ($n = rc$ vertices) in which each vertex $(i, j)$ is adjacent to its four wrap-around grid neighbors $((i \pm 1) \bmod r, j)$ and $(i, (j \pm 1) \bmod c)$. Because both $r$ and $c$ are even, every cycle has even length, so the graph is $4$-regular and bipartite: the two parity classes $I = \{(i, j) \in V : i + j \text{ is odd}\}$ and $V \setminus I = \{(i, j) \in V : i + j \text{ is even}\}$ are disjoint independent sets of size $n/2$, giving $\alpha(G_F) = n/2$. We construct signed Max-Cut formulas on this torus by assigning each edge $\{u, v\}$ an independent uniform random sign $s_{uv} \in \{+1, -1\}$: $s_{uv} = +1$ (antiferromagnetic) adds $(u \vee v)$ and $(\neg u \vee \neg v)$, favoring $x(u) \neq x(v)$, whereas $s_{uv} = -1$ (ferromagnetic) adds $(u \vee \neg v)$ and $(\neg u \vee v)$, favoring $x(u) = x(v)$. Preferred literals are fixed to $\ell_v = v$. Regardless of the edge signs $s_{uv}$ (frustration), the interaction graph $G_F$ remains the same bipartite $r \times c$ torus with $\alpha(G_F) = n/2$, so Theorem~\ref{thm:independent_set}(b) still guarantees $|\mathcal{V}(\mathcal{C}^+)| \le 2^{n/2}$. On the $4{\times}4$ torus, we also include the unfrustrated all-$+1$ unweighted Max-Cut instance as a baseline.
  \item \emph{Erd\H{o}s--R\'enyi $G(n, p)$ Max-Cut density sweep:} Unweighted Max-Cut on $G(n, p)$, where each unordered pair of vertices is connected independently with probability $p$, sweeping expected degree $(n-1)p$ from sparse to dense as a direct test of Section~\ref{sec:pure_sparsity}. Preferred literals are $\ell_v = v$.
  \item \emph{Random Max $k$-SAT ($k \in \{2, 3\}$):} Formulas of $m$ independently drawn clauses, each selecting $k$ distinct variables uniformly at random and negating each literal independently with probability $1/2$ (duplicate clauses merge by summing weights). We vary the clause-to-variable ratio $m/n \in \{2, 4, 6\}$ under two weight regimes: \emph{unit weights} ($w(c) = 1$) and \emph{geometric weights} (each drawn clause independently receives a weight uniformly from $\{1, 2, 4, 8, 16\}$). Preferred literals follow majority incident weight: $\ell_v = v$ if $W(v) \ge W(\neg v)$ and $\ell_v = \neg v$ otherwise.
\end{enumerate}
Dense graphs with planted community structure, such as the stochastic block model, fall outside the sparse bounded-degree regime studied here; an asymptotic worst-case analysis of accumulated pruning constraints on dense stochastic block models and dense Max $2$-SAT formulas is developed separately in a preliminary technical report \citep{Kutzkov2026}.

We perform two complementary experiments, both implemented in Python with fixed random seeds for reproducibility.

\paragraph{Experiment A: Exact valid-assignment enumeration.}
The goal of Experiment~A is to measure directly how many complete assignments actually survive the pruning constraints---that is, the exact size of the candidate space $\mathcal{V}(\mathcal{C}^+)$ that any exact algorithm enforcing $\mathcal{C}^+$ must consider---and to compare it against three benchmarks: the full space $2^n$, the theoretical independent-set bound $2^{n - \alpha(G_F)}$ of Theorem~\ref{thm:independent_set}(b) (together with the Caro--Wei bound of Corollary~\ref{cor:caro_wei}), and the strict-only valid set $|\mathcal{V}(\mathcal{C}_{\mathrm{strict}})|$ for $\mathcal{C}_{\mathrm{strict}} = \{C(\ell_v) : v \in V\}$. This verifies both exactness (Theorem~\ref{thm:simultaneous_soundness}) and the independent-set bound while quantifying how much \emph{additional} elimination comes from (i) the global interaction of constraints on $V \setminus I$ (as seen on $C_4$ in Example~\ref{ex:c4_maxcut}) and (ii) the non-strict companion $C'(\ell_v)$. For $n \le 18$ ($20$ random seeds per configuration, $501$ instances in total), we evaluate all $2^n$ complete assignments exhaustively, compute the exact independence number $\alpha(G_F)$ by branch-and-bound on $G_F$, record $|\mathcal{V}(\mathcal{C}_{\mathrm{strict}})|$, $|\mathcal{V}(\mathcal{C}^+)|$, and the normalized exponent $\frac{1}{n}\log_2 |\mathcal{V}(\mathcal{C}^+)|$, and verify both $\OPT(F, \mathcal{C}^+) = \OPT(F)$ and $|\mathcal{V}(\mathcal{C}^+)| \le 2^{n - \alpha(G_F)}$ on every instance.

\paragraph{Experiment B: Reference DPLL branching with constraint propagation.}
To observe search-tree behavior directly at larger sizes ($n \in \{16, 22, 24, 36\}$, $10$ random seeds per configuration), we run the minimal recursive DPLL procedure shown in Algorithm~\ref{alg:ref_dpll}, whose only pruning mechanism is propagation of $\mathcal{C}^+$. Given a partial assignment $\rho$ on $U \subseteq V$ and a disjunction $D$, say that $\rho$ \emph{falsifies} $D$ if every literal of $D$ has its variable in $U$ and is falsified by $\rho$, and that $\rho$ \emph{satisfies} $D$ if at least one literal of $D$ has its variable in $U$ and is satisfied by $\rho$. For each variable $v \in V$ and literal $\ell \in \{v, \neg v\}$, the already-determined sum
\begin{equation}
  \underline{\Phi}_{\ell}(\rho)
  \;=\; \sum_{\substack{c \in F(\ell) \\ \rho \text{ falsifies } R(c, \ell)}} w(c)
       + \sum_{\substack{c \in F(\bar{\ell}) \\ \rho \text{ satisfies } R(c, \bar{\ell})}} w(c)
  \label{eq:phi_lower_bound}
\end{equation}
lower-bounds $\Phi_{\ell}(x|_{V \setminus \{v\}})$ for every completion $x$ of $\rho$. By Definition~\ref{def:pure_pruning}, whenever $\underline{\Phi}_{\ell_v}(\rho) \ge W(\bar{\ell}_v)$, constraint $C(\ell_v)$ forbids $\ell_v = 0$, and symmetrically whenever $\underline{\Phi}_{\bar{\ell}_v}(\rho) > W(\ell_v)$, constraint $C'(\ell_v)$ forbids $\ell_v = 1$. Algorithm~\ref{alg:ref_dpll} propagates forced values to a fixed point at the root and after every branching decision, pruning whenever a forced value conflicts with $\rho$. Once all variables in $N_F(v)$ are assigned, \eqref{eq:phi_lower_bound} is exact and Theorem~\ref{thm:independent_set}(a) guarantees that $v$ is either fixed immediately or detected as inconsistent.

\begin{algorithm}[t]
\caption{Reference DPLL with pruning-constraint propagation (Experiment~B)}
\label{alg:ref_dpll}
\begin{algorithmic}[1]
\REQUIRE Weighted Max-SAT formula $F$, preferred literals $(\ell_v)_{v \in V}$, static variable order $\pi$
\ENSURE Exhaustively visits every valid assignment in $\mathcal{V}(\mathcal{C}^+)$ (no objective bounds or clause learning)
\STATE \textbf{function} \textsc{Propagate}($\rho$)
\REPEAT
  \FORALL[in practice, only $v$ incident to newly assigned variables]{$v \in V$}
    \IF{$\underline{\Phi}_{\ell_v}(\rho) \ge W(\bar{\ell}_v)$}
      \IF{$\rho$ assigns $\ell_v = 0$} \RETURN \textbf{conflict}
      \ELSIF{$v$ is unassigned} \STATE $\rho \leftarrow \rho \cup \{\ell_v = 1\}$ \ENDIF
    \ENDIF
    \IF{$\underline{\Phi}_{\bar{\ell}_v}(\rho) > W(\ell_v)$}
      \IF{$\rho$ assigns $\ell_v = 1$} \RETURN \textbf{conflict}
      \ELSIF{$v$ is unassigned} \STATE $\rho \leftarrow \rho \cup \{\ell_v = 0\}$ \ENDIF
    \ENDIF
  \ENDFOR
\UNTIL{no variable is newly assigned in this pass}
\RETURN $\rho$
\STATE \textbf{procedure} \textsc{Search}($\rho$) \COMMENT{invoked from root as \textsc{Search}($\emptyset$)}
\STATE $\rho \leftarrow \textsc{Propagate}(\rho)$
\IF{$\rho = \textbf{conflict}$} \RETURN \ENDIF
\IF{all variables in $V$ are assigned in $\rho$}
  \STATE record valid leaf $\rho$
  \RETURN
\ENDIF
\STATE $v \leftarrow$ first unassigned variable in $\pi$
\STATE \textsc{Search}($\rho \cup \{\ell_v = 1\}$)
\STATE \textsc{Search}($\rho \cup \{\ell_v = 0\}$)
\end{algorithmic}
\end{algorithm}

Unless stated otherwise, the algorithm branches on unassigned variables in static order of non-increasing degree in $G_F$ (ties broken by variable index), exploring $\ell_v = 1$ before $\ell_v = 0$. On the bipartite $r \times c$ tori, we compare standard row-major order against the two-stage order of Theorem~\ref{thm:independent_set}(c), which branches on all vertices of one bipartition class $V \setminus I$ before those in the independent set $I$. For every run we record four metrics:
\begin{itemize}
  \item \emph{Tree nodes:} total consistent search-tree states entered (the root plus every branching decision whose constraint propagation succeeds without contradiction).
  \item \emph{Valid leaves:} number of complete assignments reached; because no objective bound is applied and constraint propagation is exact once all neighbors are assigned, this equals $|\mathcal{V}(\mathcal{C}^+)|$.
  \item \emph{Mean pruning depth:} average \emph{decision depth}---number of branching decisions along the path from the root, excluding forced propagations---at which a branch is pruned by contradiction.
  \item \emph{Effective branching base:} $\text{nodes}^{1/n}$ (averaged across seeds), directly comparable to the asymptotic base $2$ of an unpruned binary search tree.
\end{itemize}

\subsection{Shrinkage of the Valid Assignment Space}
\label{sec:sec3_enum}

Table~\ref{tab:sec3_enum} summarizes the key exact-enumeration results from Experiment~A across all four formula families; complete sweeps over all edge probabilities, clause-to-variable ratios, and sample standard deviations appear in Appendix~\ref{app:synthetic_details} (Table~\ref{tab:app_sec3_enum_full}). Every one of the $501$ enumerated instances satisfied $\OPT(F, \mathcal{C}^+) = \OPT(F)$ and $|\mathcal{V}(\mathcal{C}^+)| \le 2^{n - \alpha(G_F)}$. Four main findings emerge.

\begin{table}[t]
  \caption{Exact valid-assignment enumeration (Experiment~A, representative settings). Columns report the mean exact independence number $\alpha(G_F)$, the mean upper bound $2^{n - \alpha(G_F)}$ from Theorem~\ref{thm:independent_set}(b), mean strict-only valid count $|\mathcal{V}(\mathcal{C}_{\mathrm{strict}})|$, mean full valid count $|\mathcal{V}(\mathcal{C}^+)|$, and mean normalized exponent $\frac{1}{n}\log_2 |\mathcal{V}(\mathcal{C}^+)|$. Full sweeps with standard deviations appear in Appendix~\ref{app:synthetic_details} (Table~\ref{tab:app_sec3_enum_full}).}
  \label{tab:sec3_enum}
  \centering
  \small
  \setlength{\tabcolsep}{5pt}
  \begin{tabular}{@{}lrrrrrr@{}}
    \toprule
    Family and Setting & $n$ & $\alpha(G_F)$ & $2^{n-\alpha(G_F)}$ & $|\mathcal{V}(\mathcal{C}_{\mathrm{strict}})|$ & $|\mathcal{V}(\mathcal{C}^+)|$ & $\frac{1}{n}\log_2|\mathcal{V}(\mathcal{C}^+)|$ \\
    \midrule
    \multicolumn{7}{@{}l}{\emph{Random $d$-regular Max-Cut ($2^{18} = 262{,}144$, 20 seeds)}} \\
    $d = 3$ & 18 & 7.65 & 1,382 & 20,692 & 71.4 & 0.337 \\
    $d = 4$ & 18 & 6.90 & 2,355 & 9,594 & 60.1 & 0.322 \\
    $d = 5$ & 18 & 6.10 & 3,891 & 30,046 & 60.8 & 0.324 \\
    $d = 6$ & 18 & 5.60 & 5,734 & 17,230 & 61.8 & 0.325 \\
    $d = 8$ & 18 & 4.75 & 10,445 & 27,017 & 67.8 & 0.332 \\
    \addlinespace
    \multicolumn{7}{@{}l}{\emph{$4{\times}4$ Toroidal Graphs ($2^{16} = 65{,}536$, bipartite $\alpha = 8$)}} \\
    Unweighted Max-Cut & 16 & 8.00 & 256 & 3,055 & 10.0 & 0.208 \\
    $\pm 1$ Ising spin glass (20 seeds) & 16 & 8.00 & 256 & 145 & 19.1 & 0.260 \\
    \addlinespace
    \multicolumn{7}{@{}l}{\emph{Erd\H{o}s--R\'enyi $G(18, p)$ Max-Cut (20 seeds)}} \\
    $p = 0.12$ ($\bar{d} = 2.0$) & 18 & 10.45 & 234 & 5,630 & 44.5 & 0.301 \\
    $p = 0.24$ ($\bar{d} = 4.0$) & 18 & 8.00 & 1,126 & 14,095 & 53.5 & 0.317 \\
    $p = 0.50$ ($\bar{d} = 8.4$) & 18 & 5.00 & 8,806 & 35,453 & 83.5 & 0.349 \\
    $p = 0.82$ ($\bar{d} = 13.9$) & 18 & 3.05 & 32,768 & 79,196 & 328.1 & 0.454 \\
    \addlinespace
    \multicolumn{7}{@{}l}{\emph{Random Max $k$-SAT ($m/n = 4$, 20 seeds)}} \\
    $k = 2$, unit weights & 18 & 6.15 & 3,891 & 20 & 5.2 & 0.122 \\
    $k = 2$, geometric weights & 18 & 6.00 & 4,301 & 155 & 10.4 & 0.174 \\
    $k = 3$, unit weights & 18 & 3.30 & 27,853 & 81 & 23.1 & 0.236 \\
    $k = 3$, geometric weights & 18 & 3.60 & 22,938 & 296 & 41.0 & 0.293 \\
    \bottomrule
  \end{tabular}
\end{table}

\paragraph{1. Global constraint interaction shrinks $\mathcal{V}(\mathcal{C}^+)$ far below $2^{n - \alpha(G_F)}$.}
Across all four families, $|\mathcal{V}(\mathcal{C}^+)|$ stays well below both the constructive Caro--Wei bound of Corollary~\ref{cor:caro_wei} and the exact independent-set bound $2^{n - \alpha(G_F)}$ of Theorem~\ref{thm:independent_set}(b), typically by one to three orders of magnitude. On random $3$-regular Max-Cut at $n = 18$, for example, the full space has $2^{18} = 262{,}144$ assignments; Corollary~\ref{cor:caro_wei} guarantees $\alpha(G_F) \ge \lceil 18/4 \rceil = 5$ (at most $2^{13} = 8{,}192$ valid assignments), exact $\alpha(G_F)$ averages $7.65$ (mean bound $1{,}382$), and actual $|\mathcal{V}(\mathcal{C}^+)|$ averages only $71.4$. Across all degrees $d \in \{3, \dots, 8\}$ at $n = 18$, $|\mathcal{V}(\mathcal{C}^+)|$ averages $60.1\text{--}71.4$ ($2^{0.322n}\text{--}2^{0.337n}$)---roughly $3{,}700\times\text{--}4{,}400\times$ below $2^{18}$ and $19\times\text{--}154\times$ below the mean bound $2^{n - \alpha(G_F)}$. On the $4{\times}4$ torus ($\alpha = 8$, bound $256$), unweighted Max-Cut leaves only $10$ valid assignments ($2^{0.208n}$) and $\pm 1$ Ising spin glasses average $19.1$ ($13.4\times$ below $256$). On random Max $2$-SAT at $m/n = 4$, unit weights leave just $5.2$ valid assignments on average out of $262{,}144$. As illustrated on $C_4$ in Example~\ref{ex:c4_maxcut}, Theorem~\ref{thm:independent_set}(b) uses only the constraints on variables inside $I$, whereas enforcing $\mathcal{C}^+$ on $V \setminus I$ simultaneously eliminates almost all assignments to $V \setminus I$ as well.

\paragraph{2. The non-strict companion $C'(\ell_v)$ is essential and eliminates parity effects.}
Comparing $|\mathcal{V}(\mathcal{C}_{\mathrm{strict}})|$ against $|\mathcal{V}(\mathcal{C}^+)|$ reveals how strongly the two constraints reinforce each other. On $d$-regular Max-Cut, adding $C'(\ell_v)$ cuts surviving assignments by $160\times\text{--}494\times$; on the $4{\times}4$ torus, it yields a $306\times$ reduction on unweighted Max-Cut and a $7.6\times$ reduction on $\pm 1$ Ising spin glasses. In addition, strict-only constraints display a pronounced even--odd degree oscillation on $d$-regular Max-Cut ($d = 3$: $20{,}692$; $d = 4$: $9{,}594$; $d = 5$: $30{,}046$; $d = 6$: $17{,}230$). The reason follows directly from the Max-Cut formula in Section~\ref{sec:pure_theorem}: when $d$ is even, exact neighborhood ties ($k = d/2$) occur and $C(v)$ forbids $v = 0$ on those ties as well as on strict majorities; when $d$ is odd, no ties exist and $C(v)$ forbids $v = 0$ on exactly half of all neighbor configurations. Adding $C'(v)$ determines every vertex uniquely from its neighborhood regardless of parity, removing the oscillation completely.

\paragraph{3. Edge density steadily weakens valid-set reduction.}
On Erd\H{o}s--R\'enyi $G(18, p)$, raising the average degree from $\bar{d} = 2.0$ ($p = 0.12$) to $\bar{d} = 13.9$ ($p = 0.82$) causes $\alpha(G_F)$ to drop from $10.45$ to $3.05$ and $|\mathcal{V}(\mathcal{C}^+)|$ to increase $7.4\times$, from $44.5$ ($2^{0.301n}$) to $328.1$ ($2^{0.454n}$).

\paragraph{4. Longer clauses and dispersed weights increase the number of valid assignments.}
On random Max $k$-SAT at $m/n = 4$ with unit weights, increasing clause length from $k = 2$ to $k = 3$ multiplies $|\mathcal{V}(\mathcal{C}^+)|$ by $4.4\times$ ($5.2 \to 23.1$), reflecting both the denser interaction graph ($\alpha$ drops from $6.15$ to $3.30$) and the weaker ternary-clause indicators noted at the end of Section~\ref{sec:pure_sparsity}. A less obvious pattern appears across all tested ratios $m/n \in \{2, 4, 6\}$ (Table~\ref{tab:app_sec3_enum_full}): geometric weights $\{1, 2, 4, 8, 16\}$ consistently leave roughly $1.3\times\text{--}2.0\times$ \emph{more} valid assignments than unit weights (e.g., $5.2 \to 10.4$ at $k = 2, m/n = 4$ and $23.1 \to 41.0$ at $k = 3, m/n = 4$), and an even steeper jump under strict-only constraints ($20 \to 155$ at $k = 2, m/n = 4$). Recall that valid assignments in $\mathcal{V}(\mathcal{C}^+)$ are precisely single-variable local optima (breaking ties toward $\ell_v$). Two mechanisms account for the larger count under geometric weights. First, the heaviest clauses form a sparser subformula with many distinct satisfying assignments; once a variable is the sole literal satisfying a weight-$16$ clause, lighter clauses are rarely heavy enough to overturn it via a single-variable flip, locking in multiple locally stable assignments. Second, heterogeneous weights almost eliminate exact ties ($\mathrm{gain}(\ell_v; y) = 0$), removing the tie-breaking pruning that $C(\ell_v)$ provides under uniform weights.

\subsection{Search-Tree Shrinkage Under Reference DPLL}
\label{sec:sec3_dpll}

Valid-assignment counts measure only the leaves that survive; they do not by themselves determine how high in a search tree invalid branches are cut. Experiment~B measures this directly using the reference DPLL algorithm with constraint propagation alone. Table~\ref{tab:sec3_dpll} summarizes the main findings across all four families; full parameter sweeps with sample standard deviations are reported in Appendix~\ref{app:synthetic_details} (Table~\ref{tab:app_sec3_dpll_full}). Every run completed the search tree exhaustively.

\begin{table}[t]
  \caption{Reference DPLL search-tree shrinkage under pruning-constraint propagation alone (Experiment~B, zero objective bounds, zero clause learning, 10 seeds per row). Columns report mean visited tree nodes, mean valid leaves ($= |\mathcal{V}(\mathcal{C}^+)|$), mean decision depth at pruning, and mean effective branching base $\text{nodes}^{1/n}$. Full sweeps with standard deviations appear in Appendix~\ref{app:synthetic_details} (Table~\ref{tab:app_sec3_dpll_full}).}
  \label{tab:sec3_dpll}
  \centering
  \small
  \setlength{\tabcolsep}{5.5pt}
  \begin{tabular}{@{}lrrrrr@{}}
    \toprule
    Family and Setting & $n$ & Tree Nodes & Valid Leaves & Prune Depth & Eff.\ Base \\
    \midrule
    \multicolumn{6}{@{}l}{\emph{Random $d$-regular Max-Cut ($2^{24} \approx 1.68 \times 10^7$ leaves)}} \\
    $d = 3$ & 24 & 2,630 & 316.4 & 12.18 & $1.388^n$ \\
    $d = 4$ & 24 & 3,660 & 221.6 & 13.00 & $1.407^n$ \\
    $d = 6$ & 24 & 9,980 & 214.2 & 14.54 & $1.466^n$ \\
    $d = 8$ & 24 & 22,271 & 251.7 & 15.55 & $1.517^n$ \\
    $d = 10$ & 24 & 46,475 & 251.3 & 16.53 & $1.564^n$ \\
    \addlinespace
    \multicolumn{6}{@{}l}{\emph{2D Toroidal $\pm 1$ Ising Spin Glasses ($2^{n/2}$ bound: $256$, $4{,}096$, $262{,}144$)}} \\
    $4{\times}4$ torus (row-major) & 16 & 205 & 19.3 & 8.96 & $1.393^n$ \\
    $4{\times}4$ torus ($V \setminus I$ first) & 16 & 123 & 19.3 & 7.00 & $1.349^n$ \\
    $4{\times}6$ torus (row-major) & 24 & 1,706 & 108.5 & 13.55 & $1.361^n$ \\
    $4{\times}6$ torus ($V \setminus I$ first) & 24 & 931 & 108.5 & 10.16 & $1.328^n$ \\
    $6{\times}6$ torus (row-major) & 36 & 16,577 & 922.7 & 21.05 & $1.308^n$ \\
    $6{\times}6$ torus ($V \setminus I$ first) & 36 & 11,310 & 922.7 & 15.27 & $1.295^n$ \\
    \addlinespace
    \multicolumn{6}{@{}l}{\emph{Erd\H{o}s--R\'enyi $G(22, p)$ Max-Cut ($2^{22} \approx 4.19 \times 10^6$ leaves)}} \\
    $p = 0.14$ ($\bar{d} = 3.3$) & 22 & 432 & 110.8 & 8.74 & $1.316^n$ \\
    $p = 0.29$ ($\bar{d} = 6.2$) & 22 & 1,611 & 114.6 & 11.07 & $1.391^n$ \\
    $p = 0.50$ ($\bar{d} = 10.7$) & 22 & 10,987 & 223.5 & 14.05 & $1.524^n$ \\
    $p = 0.67$ ($\bar{d} = 14.0$) & 22 & 35,760 & 373.7 & 15.65 & $1.607^n$ \\
    \addlinespace
    \multicolumn{6}{@{}l}{\emph{Random Max $k$-SAT ($m/n = 4$)}} \\
    $k = 2$, unit weights & 22 & 100 & 9.2 & 7.14 & $1.228^n$ \\
    $k = 2$, geometric weights & 22 & 117 & 18.1 & 7.35 & $1.238^n$ \\
    $k = 3$, unit weights & 22 & 1,232 & 40.4 & 10.87 & $1.375^n$ \\
    $k = 3$, geometric weights & 22 & 1,630 & 91.6 & 11.55 & $1.396^n$ \\
    \bottomrule
  \end{tabular}
\end{table}

\paragraph{1. Earlier pruning---not leaf count---drives the sparse-vs.-dense separation.}
The $d$-regular Max-Cut sweep at $n = 24$ cleanly separates leaf count from search-tree size. From $d = 3$ to $d = 10$, the mean number of valid leaves stays nearly flat between $214.2$ and $316.4$ (out of $2^{24} \approx 1.68 \times 10^7$), yet total DPLL tree nodes expand by $17.7\times$, from $2{,}630$ at $d = 3$ (effective base $1.388^n$) to $46{,}475$ at $d = 10$ ($1.564^n$). The mechanism is captured directly by the mean pruning depth, which moves steadily deeper from $12.18$ decisions at $d = 3$ to $16.53$ at $d = 10$. The Erd\H{o}s--R\'enyi $G(22, p)$ sweep makes the contrast even sharper: raising the average degree from $\bar{d} = 3.3$ to $\bar{d} = 14.0$ increases valid leaves by only $3.4\times$ ($110.8 \to 373.7$), whereas total DPLL tree nodes grow $82.7\times$ ($432 \to 35{,}760$, effective base $1.316^n \to 1.607^n$) as mean pruning depth shifts from $8.74$ to $15.65$ out of $22$. This confirms the second structural mechanism identified in Section~\ref{sec:pure_sparsity}: in sparse interaction graphs, only a handful of neighbor assignments suffice to trigger a constraint and cut an entire subtree near the root; in dense graphs, even when few valid complete assignments exist, the algorithm must branch much deeper before enough neighbors align to cause a contradiction.

\paragraph{2. Independent-set branching validates Theorem~\ref{thm:independent_set}(c) on frustrated spin glasses.}
On two-dimensional toroidal $\pm 1$ Ising spin glasses, pruning-constraint propagation alone sharply shrinks a very large search space without any objective lower bound. On the $6{\times}6$ torus ($n = 36$, where an unpruned tree has $2^{36} \approx 6.87 \times 10^{10}$ leaves and Theorem~\ref{thm:independent_set}(b) gives the upper bound $2^{18} = 262{,}144$), standard row-major branching explores just $16{,}577$ tree nodes ($1.308^n$, mean pruning depth $21.05$). Switching to the $V \setminus I$-first order of Theorem~\ref{thm:independent_set}(c) preserves the exact valid-leaf count ($922.7$ on average, $284\times$ below $2^{18}$) while reducing tree nodes by a further $31.8\%$ to $11{,}310$ ($1.295^n$---over $6 \times 10^6$ times smaller than $2^{36}$) and pulling mean pruning depth down from $21.05$ to $15.27$. The same $V \setminus I$-first ordering cuts tree nodes by $40.3\%$ on $4{\times}4$ ($205 \to 123$) and by $45.4\%$ on $4{\times}6$ ($1{,}706 \to 931$). Notably, on $6{\times}6$ the mean pruning depth of $15.27$ is strictly below $|V \setminus I| = 18$: propagation does not even wait until all $18$ variables in $V \setminus I$ are decided, because partial assignments within $V \setminus I$ already fix variables in $I$ whose four neighbors are decided, and those forced values in turn trigger contradictions on neighboring constraints in $V \setminus I$. Moreover, as the torus grows from $4{\times}4$ to $4{\times}6$ to $6{\times}6$, the effective branching base decreases monotonically ($1.349 \to 1.328 \to 1.295$).

\paragraph{3. Clause arity strongly amplifies tree size.}
On random Max $k$-SAT ($n = 22, m/n = 4$, unit weights), moving from $k = 2$ to $k = 3$ multiplies DPLL tree nodes by $12.3\times$ ($100 \to 1{,}232$, effective base $1.228^n \to 1.375^n$) and shifts mean pruning depth $3.73$ decisions deeper ($7.14 \to 10.87$). Under geometric weights, the jump from $k = 2$ to $k = 3$ is $14.0\times$ ($117 \to 1{,}630$), while geometric weights add only a modest overhead over unit weights at fixed $k$ ($100 \to 117$ for $k = 2$; $1{,}232 \to 1{,}630$ for $k = 3$).

\subsection{Takeaways for Practical Exact Max-SAT}
\label{sec:sec3_implications}

Experiments~A and~B establish two clear principles that guide our transition from pure Max-SAT theory to practical solving. First, pruning constraints are most effective when variable neighborhoods are sparse and clauses are short: low degree and binary clauses keep both valid leaf counts and pruning depth small, reducing exponential search trees by many orders of magnitude even without objective bounds. Second, while the minimal reference DPLL algorithm demonstrates this effect cleanly on soft-only formulas of tens of variables, practical Max-SAT instances are Weighted Partial Max-SAT formulas combining hard and soft clauses over tens or hundreds of thousands of variables. In modern CDCL-based Max-SAT solvers, encoding all pruning constraints upfront as clauses incurs heavy overhead and can interfere with feasibility search. Extending pruning constraints to hard clauses and integrating them cleanly into a modern CDCL Max-SAT solver is the focus of Section~\ref{sec:maxacdc}.

\section{\solver{MaxACDC}: Architecture and Engineering of a Pruning-Constraint Max-SAT Solver}
\label{sec:maxacdc}

We now turn from pure soft-clause Max-SAT and solver-independent search trees to industrial-scale Weighted Partial Max-SAT. We present \solver{MaxACDC} (unweighted) and \solver{WMaxACDC} (weighted)---\emph{Max-SAT with Accumulating Comparison-Driven Constraints}---a new exact solver family built on top of \solver{MaxCDCL} and \solver{WMaxCDCL} \citep{Li2021MaxCDCL,Coll2025WMaxCDCL}. Both \solver{MaxACDC} variants share the same fundamental architecture: a generalization of pruning constraints to formulas containing both hard and soft clauses, a zero-clause representation that stores and evaluates constraints lazily outside the CNF database, and a separation of their role into two parts---improving feasible solutions directly with respect to the objective, and generating conflict clauses on demand during backtracking so that pruning does not restrict the forward search for feasible solutions.

\subsection{\solver{MaxCDCL} as a Foundation for \solver{MaxACDC}}
\label{sec:maxacdc_base}

As outlined in Section~\ref{sec:intro_solvers}, modern exact Max-SAT solving spans three main paradigms alongside hybrid architectures: core-guided solvers such as \solver{RC2} \citep{Ignatiev2019RC2}, \solver{UWrMaxSat} \citep{Piotrow2020}, \solver{CGSS} \citep{Ihalainen2021CGSS}, and \solver{CASHWMaxSAT} \citep{Pan2025CASHWMaxSAT}; implicit hitting-set solvers such as \solver{MaxHS} \citep{Davies2011,Berg2020AbstractCores} and \solver{LMHS} \citep{Saikko2016LMHS}; and branch-and-bound CDCL solvers such as \solver{MaxCDCL} \citep{Li2021MaxCDCL,Li2025LowerBound} and \solver{WMaxCDCL} \citep{Coll2025WMaxCDCL}. Recent systems often combine these paradigms---unifying core-guided, hitting-set, and solution-improving search \citep{Paxian2018Pacose,Berg2019Loandra,Ihalainen2024Unifying}, or pairing SAT-based and branch-and-bound engines with mixed-integer programming solvers such as \solver{SCIP} in MaxSAT Evaluation hybrids \citep{MSE2026}. \solver{MaxCDCL} and \solver{WMaxCDCL} are leading exact solvers used both standalone and inside such hybrids. We build \solver{MaxACDC} and \solver{WMaxACDC} directly on the standalone MaxSAT Evaluation 2026 releases of \solver{MaxCDCL} and \solver{WMaxCDCL}---without external MIP solvers or portfolio wrappers---so that every other solver component stays fixed and the effect of pruning constraints can be studied cleanly, while any hybrid built around \solver{MaxCDCL} can inherit our improvements directly.

Branch-and-bound CDCL is a particularly natural starting point for pruning constraints because, unlike core-guided or hitting-set solvers (which repeatedly reformulate soft clauses via relaxation variables or delegate optimization to an external MIP solver), it maintains a single explicit partial assignment over the original variables and searches directly in that space. At the same time, pruning constraints are a general semantic property of the Max-SAT formula (Sections~\ref{sec:pure_maxsat}--\ref{sec:synthetic}) rather than a CDCL-specific heuristic: the technique itself is not limited to branch-and-bound CDCL solvers and can in principle be incorporated into other exact Max-SAT paradigms as well.

To make the rest of this section self-contained, we briefly recall how \solver{MaxCDCL} and \solver{WMaxCDCL} operate. Both engines represent a Weighted Partial Max-SAT instance as hard clauses $H$ and weighted soft clauses $S$ (attaching an auxiliary soft literal to each non-unit soft clause) and minimize the total weight of falsified soft clauses while maintaining a best known upper bound $\mathrm{UB}$. At each search node, unit propagation extends the current trail; if no hard conflict occurs and the falsified soft weight remains below $\mathrm{UB}$, a \emph{lookahead} procedure probes unassigned soft literals to extract mutually disjoint unsatisfiable soft cores and derive a lower bound $\mathrm{LB}$. Whenever the current falsified soft weight plus $\mathrm{LB}$ reaches $\mathrm{UB}$, lookahead derives a conflict clause that forces CDCL backtracking and clause learning; when the remaining slack is small, soft literals are hardened at decision level~$0$. Before search, both solvers perform unit propagation, variable elimination, failed-literal probing, and equivalent-literal substitution; \solver{WMaxCDCL} additionally runs an incomplete local-search pass (\solver{Satttime}) to seed initial feasible upper bounds.

\subsection{Weighted Partial Max-SAT and Generalized Pruning Constraints}
\label{sec:maxacdc_wpms}

A \emph{Weighted Partial Max-SAT} formula is a pair $F = (H, S)$ over variables $V$ ($|V| = n$), where $H$ is a finite set of \emph{hard clauses} and $S$ is a finite set of \emph{soft clauses} carrying positive integer weights $w(c) > 0$. An assignment $x \in \{0,1\}^n$ is \emph{feasible} if $x \models h$ for every $h \in H$; let $\mathcal{F}(H) \subseteq \{0,1\}^n$ denote the set of feasible assignments. Assuming $\mathcal{F}(H) \neq \emptyset$, the objective is to find $x \in \mathcal{F}(H)$ maximizing the satisfied soft weight $\sat_S(x) = \sum_{c \in S \,:\, x \models c} w(c)$, or equivalently minimizing the falsified soft cost $\cost_S(x) = \sum_{c \in S \,:\, x \not\models c} w(c) = W(S) - \sat_S(x)$, where $W(S) = \sum_{c \in S} w(c)$. Let $\OPT(H, S) = \max_{x \in \mathcal{F}(H)} \sat_S(x)$ and, for any collection $\mathcal{C}$ of hard constraints over $V$, let $\OPT(H, S, \mathcal{C}) = \max_{x \in \mathcal{F}(H) \cap \mathcal{V}(\mathcal{C})} \sat_S(x)$.

For any literal $\ell \in \{v, \neg v\}$, write $H(\ell) = \{h \in H : \ell \in h\}$ and $S(\ell) = \{c \in S : \ell \in c\}$, let $W_S(\ell) = \sum_{c \in S(\ell)} w(c)$, let $W_1(\ell)$ be the total weight of unit soft clauses $(\ell) \in S$, and let $\Phi_{\ell}^S(y)$ denote the soft-clause preference sum~\eqref{eq:phi_def} computed over $S$ for any assignment $y$ to $V \setminus \{v\}$.

\paragraph{Hard-clause escapes.}
In pure Max-SAT (Section~\ref{sec:pure_maxsat}), flipping a variable $v$ always produces another feasible assignment $\flip_v(x)$. In the presence of hard clauses $H$, however, flipping $v$ from a literal $\ell \in \{v, \neg v\}$ to $\bar{\ell}$ may falsify a hard clause $h \in H(\ell)$: given a feasible assignment $x \in \mathcal{F}(H)$ with $x \models \ell$ and $y = x|_{V \setminus \{v\}}$, the twin $\flip_v(x)$ violates $H$ if and only if at least one hard clause $h \in H(\ell)$ has its rest $R(h, \ell)$ falsified by $y$---that is, $\ell$ is \emph{critical} for $h$ under $y$, being the only literal keeping $h$ satisfied. Whenever that happens, $\flip_v(x)$ is infeasible and cannot dominate $x$. We therefore define the \emph{escape predicate}
\begin{equation}
  \mathrm{esc}_H(\ell; y)
  \;\iff\; \exists\, h \in H(\ell) \text{ such that } y \not\models R(h, \ell),
  \label{eq:escape_pred}
\end{equation}
which holds if and only if $\ell$ is critical for at least one hard clause in $H$ under $y$, and guard both pruning constraints by their respective escape conditions.

\begin{definition}[Weighted Partial Single-Variable Pruning Constraints]
\label{def:wpms_pruning}
Let $F = (H, S)$ be a Weighted Partial Max-SAT formula on $V$. Fix a variable $v \in V$ and a preferred literal $\ell_v \in \{v, \neg v\}$. For any complete assignment $x \in \{0,1\}^n$, let $y = x|_{V \setminus \{v\}}$. We associate two \emph{single-variable} hard pruning constraints with $v$:
\begin{enumerate}
  \item $x$ satisfies the \emph{strict pruning constraint} $C_H(\ell_v)$ if
  \begin{equation}
    C_H(\ell_v):\qquad x \not\models \ell_v \implies \mathrm{esc}_H(\bar{\ell}_v; y) \;\vee\; \Phi_{\ell_v}^S(y) < W_S(\bar{\ell}_v).
    \label{eq:strict_wpms}
  \end{equation}
  \item $x$ satisfies the \emph{non-strict companion constraint} $C'_H(\ell_v)$ if
  \begin{equation}
    C'_H(\ell_v):\qquad x \models \ell_v \implies \mathrm{esc}_H(\ell_v; y) \;\vee\; \Phi_{\bar{\ell}_v}^S(y) \le W_S(\ell_v).
    \label{eq:nonstrict_wpms}
  \end{equation}
\end{enumerate}
\end{definition}

When $H = \emptyset$, $\mathrm{esc}_H$ is identically false and Definition~\ref{def:wpms_pruning} reduces verbatim to Definition~\ref{def:pure_pruning}. Note also that if $\ell_v$ does not appear in $S$ at all ($W_S(\ell_v) = W_S(\bar{\ell}_v) = 0$) and $H(\bar{\ell}_v) = \emptyset$, then $\mathrm{esc}_H(\bar{\ell}_v; y)$ is false and $\Phi_{\ell_v}^S(y) = 0 = W_S(\bar{\ell}_v)$, so $C_H(\ell_v)$ immediately fixes the pure hard literal $\ell_v = 1$.

To prove soundness not only for single-variable constraints but also for the lifted and pair-swap extensions defined below, we refine the tie-breaking witness of Theorem~\ref{thm:simultaneous_soundness} from cardinality maximization to a total lexicographic order.

\begin{theorem}[Simultaneous Soundness for Weighted Partial Max-SAT]
\label{thm:wpms_soundness}
Let $F = (H, S)$ be a Weighted Partial Max-SAT formula on $V$ with $\mathcal{F}(H) \neq \emptyset$. Fix any total ordering $v_1 \prec v_2 \prec \dots \prec v_n$ of $V$ and any choice of preferred literals $(\ell_v)_{v \in V}$, and let $\mathcal{C}_H^+ = \{C_H(\ell_v), C'_H(\ell_v) : v \in V\}$. Let $x^* \in \mathcal{F}(H)$ be the feasible optimal assignment ($\sat_S(x^*) = \OPT(H, S)$) that maximizes the preferred-literal vector
\[
  \bigl(\mathbf{1}[x \models \ell_{v_1}],\, \mathbf{1}[x \models \ell_{v_2}],\, \dots,\, \mathbf{1}[x \models \ell_{v_n}]\bigr) \in \{0,1\}^n
\]
in lexicographic order. Then $x^* \in \mathcal{F}(H) \cap \mathcal{V}(\mathcal{C}_H^+)$, and consequently $\OPT(H, S, \mathcal{C}) = \OPT(H, S)$ for every subset $\mathcal{C} \subseteq \mathcal{C}_H^+$.
\end{theorem}
\begin{proof}
Because $\mathcal{F}(H)$ is finite and nonempty, the lexicographically maximal feasible optimum $x^*$ exists and is unique. Fix any $v \in V$ and set $y^* = x^*|_{V \setminus \{v\}}$.
\begin{itemize}
  \item Suppose $x^* \models \ell_v$. If $\mathrm{esc}_H(\ell_v; y^*)$ holds, then $x^*$ satisfies $C'_H(\ell_v)$. Otherwise, every hard clause in $H(\ell_v)$ has its rest satisfied by $y^*$, so $\flip_v(x^*) \in \mathcal{F}(H)$; by optimality of $x^*$, $\sat_S(\flip_v(x^*)) \le \sat_S(x^*)$, which by~\eqref{eq:phi_identities} is equivalent to $\Phi_{\bar{\ell}_v}^S(y^*) \le W_S(\ell_v)$, so $x^*$ satisfies $C'_H(\ell_v)$.
  \item Suppose $x^* \models \bar{\ell}_v$. If $\mathrm{esc}_H(\bar{\ell}_v; y^*)$ holds, then $x^*$ satisfies $C_H(\ell_v)$. Otherwise, $\flip_v(x^*) \in \mathcal{F}(H)$. Because $\flip_v(x^*)$ agrees with $x^*$ on every variable other than $v$ and flips coordinate $v$ from $0$ to $1$ in the preferred-literal vector, $\flip_v(x^*)$ is strictly lexicographically larger than $x^*$. By the choice of $x^*$, $\flip_v(x^*)$ cannot be optimal, so $\sat_S(\flip_v(x^*)) < \sat_S(x^*)$, i.e., $\Phi_{\ell_v}^S(y^*) < W_S(\bar{\ell}_v)$, so $x^*$ satisfies $C_H(\ell_v)$.
\end{itemize}
Hence $x^* \in \mathcal{F}(H) \cap \mathcal{V}(\mathcal{C}_H^+) \subseteq \mathcal{F}(H) \cap \mathcal{V}(\mathcal{C})$, yielding $\OPT(H, S, \mathcal{C}) = \OPT(H, S)$.
\end{proof}

Notice that Theorem~\ref{thm:independent_set} also carries over verbatim to every variable $v \in V$ whose hard escapes are blocked---that is, both $\mathrm{esc}_H(\ell_v; y)$ and $\mathrm{esc}_H(\bar{\ell}_v; y)$ are false (in particular, any variable with $H(v) = H(\neg v) = \emptyset$, or dynamically once every hard clause incident to $v$ is satisfied by another assigned literal).

\paragraph{Preferred-literal orientation and trigger-delay filtering.}
When constructing $\mathcal{C}_H^+$ in \solver{MaxACDC} and \solver{WMaxACDC}, we make two practical choices that preserve Theorem~\ref{thm:wpms_soundness}:
\begin{itemize}
  \item \emph{Preferred-literal orientation:} Subtracting the constant contribution $W_1(\ell)$ of unit soft clauses $(\ell) \in S$ from both sides of~\eqref{eq:strict_wpms}, the strict constraint $C_H(\ell)$ has threshold $B(\ell) = W_S(\bar{\ell}) - W_1(\ell) - 1$. Writing $W_{\ge 2}(\ell) = W_S(\ell) - W_1(\ell)$ for the weight of non-unit soft clauses containing $\ell$, we have $B(v) \le B(\neg v)$ if and only if $W_{\ge 2}(v) - W_{\ge 2}(\neg v) + 2\bigl(W_1(v) - W_1(\neg v)\bigr) \ge 0$. We select $\ell_v \in \{v, \neg v\}$ to minimize $B(\ell_v)$, breaking exact ties in favor of fewer hard escapes $|H(\bar{\ell}_v)|$.
  \item \emph{Trigger-delay filtering on mixed formulas:} Write any single-variable constraint in unified form with role literal $\ell$ and threshold $B$ (namely $\ell = \ell_v$, $B = B(\ell_v)$ for $C_H(\ell_v)$, and $\ell = \bar{\ell}_v$, $B = W_S(\ell_v) - W_1(\bar{\ell}_v)$ for $C'_H(\ell_v)$). Define its syntactic \emph{trigger-delay score} as the number of hard escapes $|H(\bar{\ell})|$ plus the smallest number of non-unit soft terms whose weights strictly exceed $B$ (or $0$ if $B < 0$). This score counts one step per hard escape and per soft term---matching the exact minimum number of neighbor assignments needed to violate the constraint when all escapes and soft terms are disjoint single literals, and serving as a lightweight proxy in general. Following Section~\ref{sec:synthetic}'s finding that high-degree and high-arity constraints trigger too deep in the search tree to repay their checking cost, whenever $H \neq \emptyset$ we retain only constraints with trigger-delay score at most $5$ (on all-soft formulas with $H = \emptyset$, all constraints are kept). Because Theorem~\ref{thm:wpms_soundness} holds for every subset $\mathcal{C} \subseteq \mathcal{C}_H^+$, dropping high-delay constraints remains sound.
\end{itemize}

\paragraph{Lifting auxiliary objective variables.}
In practical Weighted Partial Max-SAT benchmarks, soft clauses are often not written directly over the decision variables. Instead, an encoding introduces an auxiliary variable $g$, places the weight on a unit soft clause $(g)$, and links $g$ to the original variables using hard clauses---for example, defining $g \leftrightarrow (a \vee b)$ with hard clauses $(\neg g \vee a \vee b)$, $(g \vee \neg a)$, and $(g \vee \neg b)$, or using a relaxation clause $(\neg g \vee a \vee b)$. In that encoded formula, $a$ and $b$ no longer appear directly in the soft clause, and flipping $a$ alone while $g = 0$ falsifies $(g \vee \neg a)$, so the single-variable constraints of Definition~\ref{def:wpms_pruning} miss the weight carried by $g$.

To handle this case, we simply simulate locally that those auxiliary variables had not been introduced, compute the resulting single-variable constraints of Definition~\ref{def:wpms_pruning} over the remaining variables, and keep them alongside the original formula (without modifying the CNF clauses). Specifically, let $A \subseteq V$ be a set of auxiliary variables that appear in $S$ only in unit soft clauses, do not appear in one another's hard clauses, and occur in $H$ solely in one of two standard forms over the remaining primary variables $X = V \setminus A$:
\begin{enumerate}
  \item \emph{Tseitin gate:} $H$ contains $(\bar{g} \vee \ell_1 \vee \dots \vee \ell_k)$ and $(g \vee \bar{\ell}_1), \dots, (g \vee \bar{\ell}_k)$ for a literal $g \in \{a, \neg a\}$ and literals $\ell_1, \dots, \ell_k$ over $X$ (encoding $g \leftrightarrow \ell_1 \vee \dots \vee \ell_k$), and $a$ occurs in no other hard clauses.
  \item \emph{Relaxation variable:} $a$ appears in a unit soft clause $(r)$ of weight $w > 0$ (for $r \in \{a, \neg a\}$) and not in the opposing unit soft clause $(\bar{r})$ (so its net unit soft weight on $r$ is strictly positive), never appears with polarity $r$ in $H$, and appears with polarity $\bar{r}$ in $H$ either in one clause $(\bar{r} \vee \ell_1 \vee \dots \vee \ell_k)$ or in binary clauses $(\bar{r} \vee \ell_1), \dots, (\bar{r} \vee \ell_k)$ over $X$.
\end{enumerate}
To build the \emph{lifted constraints} for each primary variable $v \in X$, we form the simulated formula $(H', S')$ on $X$: $H' \subseteq H$ drops all defining and relaxing hard clauses of $A$, and $S'$ replaces each $a \in A$'s net unit soft weight by its equivalent condition over $X$---the soft clause $(\ell_1 \vee \dots \vee \ell_k)$ when the net weight is on $(g)$ or on $(r)$ with the single clause $(\bar{r} \vee \ell_1 \vee \dots \vee \ell_k)$, or the soft conjunction $(\bar{\ell}_1 \wedge \dots \wedge \bar{\ell}_k)$ (respectively $(\ell_1 \wedge \dots \wedge \ell_k)$) when it is on $(\bar{g})$ (respectively on $(r)$ with binary clauses $(\bar{r} \vee \ell_j)$). When lifting is enabled, each variable $v \in V$ still receives a single preferred literal $\ell_v$---oriented using $(H', S')$ for primary variables $v \in X$ and $(H, S)$ for auxiliary variables $a \in A$---shared across all single-variable, lifted, and pair-swap constraints. We then apply Definition~\ref{def:wpms_pruning} directly to $(H', S')$ to obtain the strict and non-strict lifted constraints $C_{H'}(\ell_v)$ and $C'_{H'}(\ell_v)$ for $v \in X$, replacing the unlifted constraints on $X$ (noting that for a soft conjunction $u_1 \wedge \dots \wedge u_k$, flipping $u_j$ changes its truth value if and only if all other $u_i$ are true, giving the same change on $u_j$ as a soft clause $(u_j \vee \bar{u}_1 \vee \dots \vee \bar{u}_k)$). On the auxiliary variables $a \in A$ themselves, we keep the standard constraints of Definition~\ref{def:wpms_pruning} on $(H, S)$.

\begin{example}[Lifted Constraints for a Single Variable]
\label{ex:lifting_toy}
Suppose a soft clause $(a \vee b)$ of weight~$3$ is encoded using an auxiliary variable $g$ with a unit soft clause $(g)$ of weight~$3$ and three hard clauses defining $g \leftrightarrow (a \vee b)$ (case~1 above):
\[
  H = \bigl\{\, h_1 = (\neg g \vee a \vee b),\;\; h_2 = (g \vee \neg a),\;\; h_3 = (g \vee \neg b) \,\bigr\},
\]
together with unit soft clauses $(\neg a)$ of weight~$1$ and $(\neg b)$ of weight~$1$ in $S$. Here $X = \{a, b\}$ and $A = \{g\}$. The four feasible assignments $(a, b, g)$ are $(0,0,0)$ of score~$2$, $(1,0,1)$ and $(0,1,1)$ of optimal score~$4$, and $(1,1,1)$ of score~$3$.

Focus on variable $a$ and compare the constraints generated for $a$ when lifting is disabled versus enabled:
\begin{itemize}
  \item \emph{Without lifting (on $(H, S)$):} Variable $a$ appears in only one soft clause, $(\neg a)$ of weight~$1$, so $W_S(a) = 0$, $W_S(\neg a) = 1$, and $\ell_a = \neg a$. In $H$, $H(a) = \{h_1\}$ and $H(\neg a) = \{h_2\}$, so $\mathrm{esc}_H(a; b, g) \iff (g = 1 \wedge b = 0)$ and $\mathrm{esc}_H(\neg a; b, g) \iff (g = 0)$. The two single-variable constraints for $a$ are therefore:
  \begin{align*}
    C_H(\neg a):\quad & a = 1 \implies (g = 1 \wedge b = 0) \;\vee\; 1 < 0
      &&\Longleftrightarrow\quad a = 1 \implies (g = 1 \wedge b = 0), \\
    C'_H(\neg a):\quad & a = 0 \implies (g = 0) \;\vee\; 0 \le 1
      &&\Longleftrightarrow\quad \text{always true}.
  \end{align*}
  Thus $C_H(\neg a)$ prunes $(1,1,1)$, whereas $C'_H(\neg a)$ is trivial and cannot prune $(0,0,0)$---both because $a$ does not see the soft weight on $(g)$, and because whenever $g = 0$, literal $\neg a$ is critical for $h_2 = (g \vee \neg a)$.
  \item \emph{With lifting (on the simulated formula $(H', S')$):} Removing $h_1, h_2, h_3$ leaves $H' = \emptyset$ (so $\mathrm{esc}_{H'}$ is always false), and replacing $(g)$ by $(a \vee b)$ yields $S'$ containing $(a \vee b)$ of weight~$3$, $(\neg a)$ of weight~$1$, and $(\neg b)$ of weight~$1$. Now $W_{S'}(a) = 3 > 1 = W_{S'}(\neg a)$, so $\ell_a = a$, with $\Phi_a^{S'}(b) = 3(1 - b)$ and $\Phi_{\neg a}^{S'}(b) = 1 + 3b$. Applying Definition~\ref{def:wpms_pruning} to $(H', S')$ yields:
  \begin{align*}
    C_{H'}(a):\quad & a = 0 \implies 3(1 - b) < 1
      &&\Longleftrightarrow\quad a = 0 \implies b = 1 \quad\text{(the clause $a \vee b$)}, \\
    C'_{H'}(a):\quad & a = 1 \implies 1 + 3b \le 3
      &&\Longleftrightarrow\quad a = 1 \implies b = 0 \quad\text{(the clause $\neg a \vee \neg b$)}.
  \end{align*}
  Here $C_{H'}(a)$ immediately prunes $(0,0,0)$ and $C'_{H'}(a)$ prunes $(1,1,1)$, leaving only the two optimal assignments $(1,0,1)$ and $(0,1,1)$.
\end{itemize}
If $h_2$ and $h_3$ are omitted so $H = \{(\neg g \vee a \vee b)\}$, then $g$ is a relaxation variable (case~2 above) with $r = g$, producing the exact same simulated formula $(H', S')$ and the exact same constraints $C_{H'}(a)$ and $C'_{H'}(a)$.
\end{example}

\paragraph{Pair-swap constraints under mutual exclusion.}
A second common hard-clause pattern is a binary mutual-exclusion clause $(\bar{a} \vee \bar{b}) \in H$ on literals $a \in \{u, \neg u\}$ and $b \in \{w, \neg w\}$ of two distinct variables $u, w \in V$, forbidding $a = b = 1$ (for instance, preventing a task from using two resources at once). If currently $a = 0$ and $b = 1$, flipping $a$ alone to $1$ violates $(\bar{a} \vee \bar{b})$, so Definition~\ref{def:wpms_pruning} is blocked by that hard clause. Yet \emph{swapping} $(a, b)$ from $(0, 1)$ to $(1, 0)$ keeps $(\bar{a} \vee \bar{b})$ satisfied.

We capture this two-variable comparison using the same escape idea as~\eqref{eq:escape_pred}. Fix $u \prec w$ in the total ordering of Theorem~\ref{thm:wpms_soundness}, and consider either swap direction $p \to q \in \{b \to a,\; a \to b\}$. For a feasible assignment $x$ with $x \models (p \wedge \bar{q})$ and $y = x|_{V \setminus \{u, w\}}$, let $x_{p \to q}$ be the assignment obtained from $x$ by setting $p = 0$ and $q = 1$ while keeping $y$ fixed. Every hard clause containing $q$ or $\bar{p}$ (including $(\bar{a} \vee \bar{b})$ itself) is satisfied automatically by $x_{p \to q}$; only hard clauses in
\[
  H_{p \to q} \;=\; \bigl(H(p) \cup H(\bar{q})\bigr) \setminus \bigl(H(q) \cup H(\bar{p})\bigr)
\]
can be falsified. Extending~\eqref{eq:escape_pred}, let $\mathrm{esc}_H(p \to q; y)$ hold if and only if some clause $h \in H_{p \to q}$ has all literals outside $\{u, w\}$ falsified by $y$, so $x_{p \to q} \in \mathcal{F}(H)$ if and only if $\mathrm{esc}_H(p \to q; y)$ is false. The \emph{pair-swap constraint} $C_H(p \to q)$ compares $\sat_S(x_{p \to q})$ against $\sat_S(x)$ just as in Definition~\ref{def:wpms_pruning}:
\[
  C_H(p \to q):\qquad
  x \models (p \wedge \bar{q}) \implies \mathrm{esc}_H(p \to q; y) \;\vee\;
  \begin{cases}
    \sat_S(x_{p \to q}) < \sat_S(x),   & \text{if } p \to q \text{ sets } u \text{ to } \ell_u \text{ (strict)}, \\
    \sat_S(x_{p \to q}) \le \sat_S(x), & \text{otherwise (non-strict).}
  \end{cases}
\]
Because $(\bar{a} \vee \bar{b}) \in H$ already rules out $p = q = 1$, the premise $x \models (p \wedge \bar{q})$ reduces on feasible assignments to $x \models p$, and $\sat_S(x_{p \to q}) - \sat_S(x)$ depends only on soft clauses incident to $u$ or $w$ and rewrites into the same positive-weight sum as~\eqref{eq:phi_def}. Thus single-variable, lifted, and pair-swap constraints all share the same uniform representation (a role literal $\ell$, a list of hard escapes, positive-weight soft terms, and a threshold $B$).

\begin{example}[Pair-Swap Constraints Under Mutual Exclusion]
\label{ex:pair_swap_toy}
Take variables $u = a$, $w = b$ (with $a \prec b$) and a third variable $c$, with hard clauses
\[
  H = \bigl\{\, (\neg a \vee \neg b),\;\; (a \vee b \vee c) \,\bigr\}
\]
(at least one of $a, b, c$ must be selected, while $a$ and $b$ cannot both be selected), and unit soft clauses $(\neg a)$ of weight $w_a$ and $(\neg b)$ of weight $w_b$. Orientation sets preferred literals $\ell_a = \neg a$ and $\ell_b = \neg b$.

First set $w_a = 1$ and $w_b = 3$, and focus on literal $\neg b$ (forbidding $b = 1$). Under Definition~\ref{def:wpms_pruning}, $H(b) = \{(a \vee b \vee c)\}$ so $\mathrm{esc}_H(b; a, c) \iff (a = 0 \wedge c = 0)$, giving the single-variable constraint
\[
  C_H(\neg b):\qquad b = 1 \implies (a = 0 \wedge c = 0) \;\vee\; 3 < 0
  \quad\Longleftrightarrow\quad b = 1 \implies (a = 0 \wedge c = 0),
\]
which does \emph{not} prune the suboptimal assignment $x = (a=0, b=1, c=0)$ (score~$1$), because $b$ is critical for $(a \vee b \vee c)$ when $a = c = 0$. Now form the pair-swap constraint on $(\neg a \vee \neg b)$ in direction $p \to q = b \to a$ (for $x$ with $b = 1, a = 0$ and $y = (c)$):
\begin{itemize}
  \item The swapped assignment is $x_{b \to a} = (a=1, b=0, c)$, with $\sat_S(x) = 1$ and $\sat_S(x_{b \to a}) = 3$ (independent of $c$).
  \item Because $H(b) = H(a) = \{(a \vee b \vee c)\}$ and $H(\neg a) = H(\neg b) = \{(\neg a \vee \neg b)\}$, the external hard set is
  \[
    H_{b \to a} = \bigl(H(b) \cup H(\neg a)\bigr) \setminus \bigl(H(a) \cup H(\neg b)\bigr) = \emptyset,
  \]
  so $\mathrm{esc}_H(b \to a; c)$ is always false.
  \item Because $a \prec b$ and $\ell_a = \neg a$, the swap $b \to a$ sets $a = 1$ (away from $\ell_a$), so $C_H(b \to a)$ is \emph{non-strict}:
  \[
    C_H(b \to a):\qquad (b = 1 \wedge a = 0) \implies 3 \le 1
    \quad\Longleftrightarrow\quad (\neg b \vee a).
  \]
  Combined with $(\neg a \vee \neg b) \in H$, this immediately forces $b = 0$ and prunes $(0,1,0)$.
\end{itemize}

Now set instead $w_a = w_b = 1$, so $\sat_S(x) = \sat_S(x_{a \to b}) = 1$ for any $c$. In direction $p \to q = a \to b$, again $H_{a \to b} = \emptyset$, and now the swap sets the earlier variable $a$ \emph{to} its preferred literal $\ell_a = \neg a$. Therefore $C_H(a \to b)$ is \emph{strict}:
\[
  C_H(a \to b):\qquad (a = 1 \wedge b = 0) \implies 1 < 1
  \quad\Longleftrightarrow\quad (\neg a \vee b),
\]
which (together with $(\neg a \vee \neg b) \in H$) forces $a = 0$ and breaks the tie by pruning $(1,0,0)$, whereas the non-strict reverse constraint $C_H(b \to a):\; (b = 1 \wedge a = 0) \implies 1 \le 1$ is always true and keeps $(0,1,0)$.
\end{example}

\begin{proposition}[Simultaneous Soundness of Lifted and Pair-Swap Constraints]
\label{prop:extensions_soundness}
Let $F = (H, S)$ be a Weighted Partial Max-SAT formula with $\mathcal{F}(H) \neq \emptyset$. Fix a single vector of preferred literals $(\ell_v)_{v \in V}$ (shared across all constraints) and a total variable ordering $\prec$ placing all primary variables before all auxiliary variables ($X \prec A$), and let $x^* \in \mathcal{F}(H)$ be the unique lexicographically maximal feasible optimal assignment of Theorem~\ref{thm:wpms_soundness}. Then $x^*$ simultaneously satisfies every single-variable constraint of Definition~\ref{def:wpms_pruning}, every lifted constraint on $X$, and every pair-swap constraint on binary hard clauses of $H$.
\end{proposition}
\begin{proof}
By Theorem~\ref{thm:wpms_soundness}, $x^*$ satisfies every single-variable constraint in $\mathcal{C}_H^+$.

For lifted constraints, observe first that in $x^*$, every auxiliary variable $a \in A$ takes the value determined by its defining or relaxing condition on $x^*|_X$: for a Tseitin gate, $H$ enforces $g \leftrightarrow (\ell_1 \vee \dots \vee \ell_k)$ on every feasible assignment; for a relaxation variable, $H(\bar{r})$ forces $r = 0$ whenever the condition fails, whereas if the condition holds then every clause in $H(\bar{r})$ is already satisfied by $x^*|_X$ and $H(r) = \emptyset$, so because $a$ appears in $(r)$ of weight $w > 0$ and not in $(\bar{r})$, setting $r = 0$ would strictly lose soft weight $w > 0$ and contradict optimality of $x^*$. Fix any $v \in X$ and let $x'$ be obtained from $x^*$ by flipping $v$ and updating every $a \in A$ to its forced or optimal value under $\flip_v(x^*)|_X$. All defining and relaxing hard clauses of $A$ are satisfied by $x'$ by construction, and no variable of $A$ occurs in $H'$; hence whenever $\mathrm{esc}_{H'}$ is false, $x' \in \mathcal{F}(H)$. Moreover, $\sat_S(x') - \sat_S(x^*) = \sat_{S'}(\flip_v(x^*)) - \sat_{S'}(x^*)$. By optimality of $x^*$, $\sat_S(x') \le \sat_S(x^*)$, establishing $C'_{H'}(\ell_v)$. When $x^* \models \bar{\ell}_v$, $x'$ flips $v$ to $\ell_v$ and changes only variables in $\{v\} \cup A$; since $X \prec A$, $v$ is the earliest changed variable under $\prec$, so $x'$ is strictly lexicographically larger than $x^*$. By choice of $x^*$, $x'$ cannot be optimal, so $\sat_S(x') < \sat_S(x^*)$, establishing $C_{H'}(\ell_v)$.

For pair-swap constraints, consider $(\bar{a} \vee \bar{b}) \in H$ on variables $u \prec w$ and a direction $p \to q \in \{b \to a,\; a \to b\}$. Suppose $x^* \models (p \wedge \bar{q})$ and $\mathrm{esc}_H(p \to q; y^*)$ is false, so $x^*_{p \to q} \in \mathcal{F}(H)$. By optimality of $x^*$, $\sat_S(x^*_{p \to q}) \le \sat_S(x^*)$, establishing every non-strict pair-swap constraint. If $p \to q$ sets the earlier variable $u$ to $\ell_u$, then because $u \prec w$ and $x^*_{p \to q}$ agrees with $x^*$ on all variables outside $\{u, w\}$, $x^*_{p \to q}$ is strictly lexicographically larger than $x^*$, so $\sat_S(x^*_{p \to q}) < \sat_S(x^*)$, establishing the strict pair-swap constraint.
\end{proof}

We emphasize that lifting and pair-swap are syntactic rules motivated by two encoding patterns that recur in practical benchmarks, not a general procedure for recognizing arbitrary encodings; other encodings (such as deeper multi-level auxiliary circuits or cardinality networks) would require their own rules, as we discuss further in Sections~\ref{sec:failure_modes} and~\ref{sec:related_conclusions}.

\subsection{Challenges in Encoding and Leveraging Pruning Constraints}
\label{sec:maxacdc_challenges}

Moving from the reference DPLL algorithm of Section~\ref{sec:synthetic} to an industrial CDCL Max-SAT solver is far from straightforward. In the small DPLL algorithm, pruning constraints can be evaluated directly on the current partial assignment at every search node without translating them into clauses or feeding conflicts into a clause-learning engine. In a large Weighted Partial Max-SAT solver, by contrast, trying to encode and enforce the constraints of Section~\ref{sec:maxacdc_wpms} exposes two distinct challenges: the first concerns how to represent the constraints without overwhelming the SAT engine, and the second concerns when enforcing them actually helps rather than hinders the search.

\paragraph{Challenge 1: Representing and encoding constraints efficiently.}
Because a CDCL solver propagates literals and learns conflict clauses directly over CNF clauses, the most natural approach is to translate the constraints in $\mathcal{C}_H^+$ into permanent hard CNF clauses before search begins (as discussed in Remark~\ref{rem:cnf_unit_prop}), allowing the solver's existing unit-propagation and conflict-analysis machinery to use them automatically. In practice, however, upfront CNF encodings quickly run into severe scaling problems.

Without auxiliary variables, a single constraint can explode combinatorially. Consider an unweighted Max-Cut vertex $v$ of degree $d$ with preferred literal $\ell_v = v$ (Section~\ref{sec:pure_theorem}). Its strict constraint $C(v)$ states that if $v = 0$, at most $\lfloor (d - 1) / 2 \rfloor$ neighbors may take value $0$. Expressing this directly in CNF requires one covering clause $v \vee \bigvee_{u \in S} u$ for every subset $S \subseteq N_G(v)$ of size $\lfloor (d - 1) / 2 \rfloor + 1$: even at $d = 12$, $C(v)$ alone requires $\binom{12}{6} = 924$ clauses of length~$7$ (and $C'(v)$ adds another $\binom{12}{7} = 792$ clauses of length~$8$); by $d = 20$, $C(v)$ alone expands to $\binom{20}{10} = 184{,}756$ clauses of length~$11$.

More compact polynomial-size CNF translations---such as sequential counters, sorting networks, or generalized totalizers, combined with auxiliary variables representing multi-literal clause rests and hard-clause escapes---avoid this exponential blowup on a single variable, but still fall short at industrial scale. Applied across tens of thousands of variables, they add hundreds of thousands of auxiliary variables and permanent clauses to the SAT solver, inflating memory consumption, slowing down unit propagation, and interfering with clause-database management and preprocessing. When soft clauses carry wide, heterogeneous integer weights, exact pseudo-Boolean CNF encodings grow even larger, forcing lossy weight truncation or term dropping whenever memory limits are reached.

\paragraph{Challenge 2: Restricting the search space can slow down finding good solutions.}
A second, deeper algorithmic difficulty persists even if upfront CNF clauses are eliminated completely and pruning constraints are evaluated lazily on the fly. A branch-and-bound CDCL solver does not only prove that no better solution exists; it also repeatedly searches for feasible solutions $x \in \mathcal{F}(H)$ that improve the best known upper bound $\mathrm{UB}$. Enforcing pruning constraints eagerly during forward branching shrinks the set of allowed feasible solutions from $\mathcal{F}(H)$ down to the locally optimal subset $\mathcal{F}(H) \cap \mathcal{V}(\mathcal{C})$. When the solver is trying to refute the current bound (proving that no feasible solution has cost strictly below $\mathrm{UB}$), excluding dominated branches shrinks the refutation space and directly saves work. When the solver is trying to \emph{find} a good feasible solution, however, removing abundant valid assignments can make feasible solutions much harder to reach.

A simple Partial Max-SAT example illustrates the effect. Consider a minimum hitting-set instance whose hard clauses $H$ are positive clauses $h_j = (v_{j_1} \vee \dots \vee v_{j_k})$ requiring at least one element from each set to be selected, and whose soft clauses $S$ are unit clauses $(\neg v_i)$ of weight~$1$ penalizing each selected element $v_i = 1$. For every variable $v_i$, the preferred literal is $\ell_{v_i} = \neg v_i$ with $\Phi_{\neg v_i}^S(y) = 1 > 0 = W_S(v_i)$, so Definition~\ref{def:wpms_pruning} simplifies $C_H(\neg v_i)$ to
\[
  v_i = 1 \implies \mathrm{esc}_H(v_i; y).
\]
In words, $v_i$ may be set to $1$ only if it is the \emph{sole} selected variable covering at least one hard clause $h \in H(v_i)$. Enforcing all strict constraints therefore forbids every feasible hitting set containing even a single redundant element, leaving only inclusion-minimal hitting sets. Without eager pruning during forward search, CDCL can quickly set variables to $1$ to satisfy $H$, find a feasible (though redundant) hitting set, and tighten $\mathrm{UB}$---and any redundant elements can then be removed in a single linear pass. With eager pruning active during forward search, by contrast, as soon as subsequent branching decisions happen to cover every hard clause containing an already-selected $v_i$, the constraint $C_H(\neg v_i)$ immediately fires a conflict and forces backtracking. The solver rejects a valid partial assignment solely because $v_i$ became redundant, and must keep backtracking until it guesses an exact inclusion-minimal hitting set directly. On hard industrial encodings, this restriction can sharply increase the number of conflicts spent finding feasible solutions and degrade local-search heuristics such as \solver{Satttime}.

\subsection{Zero-Clause Lazy Constraint Evaluation}
\label{sec:maxacdc_lazy}

\solver{MaxACDC} and \solver{WMaxACDC} address the first challenge by keeping all pruning constraints outside the CNF clause database. After \solver{MaxCDCL}'s initial simplification and before soft literals are created, the solver builds the active constraints (running up to $16$ rounds of unit propagation at decision level~$0$ for constraints with $B < 0$ and no hard escapes) and stores them in a compact table outside the SAT engine (Section~\ref{sec:maxacdc_impl}). This adds \emph{zero auxiliary variables} and \emph{zero permanent clauses} to the CNF database and handles wide integer weights without truncation.

\paragraph{Three-tier watched conflict detection.}
To detect violations of stored constraints incrementally without scanning every constraint on each assignment---and without undo work on backtracking---each constraint maintains a three-tier watched state machine generalizing CDCL's two-watched-literals scheme:
\begin{enumerate}
  \item \emph{Tier~0 (role literal):} Watch only $\bar{\ell}$. As long as $\ell$ is not assigned false, the constraint is never inspected.
  \item \emph{Tier~1 (open hard escape):} Once $\ell = 0$, watch a single hard escape $h \in H(\bar{\ell})$ whose rest $R(h, \bar{\ell})$ has no literal currently assigned true. While this escape remains unblocked, flipping the variable may violate $H$ and the constraint cannot conflict. When a literal in $R(h, \bar{\ell})$ becomes true, the detector searches for another unblocked escape; only when every hard escape is blocked does the constraint advance to Tier~2.
  \item \emph{Tier~2 (weighted soft-term slack):} When $B < 0$, blocking all hard escapes immediately triggers a conflict without inspecting soft terms. Otherwise ($B \ge 0$), let $W_{\max}$ be the total weight of all non-unit soft terms of the constraint (after merging identical single-literal terms and cancelling complementary pairs $(u, \neg u)$ by subtracting $\min(w_u, w_{\neg u})$ from $B$). The constraint is violated if and only if the total weight of already-true terms exceeds $B$, or equivalently if the total weight of non-true terms falls strictly below $W_{\max} - B$. The detector therefore watches a heaviest-first subset of currently non-true terms whose weights sum to at least $W_{\max} - B$. As long as every watched term remains non-true, no violation is possible. When a watched term becomes true, the detector replaces it with unwatched non-true terms; if the total remaining non-true weight drops strictly below $W_{\max} - B$, a conflict is detected.
\end{enumerate}
On conflict, the evaluator constructs an explanation clause on demand---containing $\ell$, the negation of one currently true literal from each hard escape $R(h, \bar{\ell})$, and the falsifying literals of a minimal subset of currently true soft terms whose combined weight exceeds $B$---and passes this conflict clause directly into \solver{MaxCDCL}'s standard CDCL conflict analyzer (rewinding the trail first if all literals of the explanation were assigned at an earlier decision level).

\begin{example}[Three-Tier Watched Evaluation]
\label{ex:three_tier_toy}
Consider a variable $v$ with preferred literal $\ell_v = v$, one hard clause $h = (\neg v \vee a \vee b) \in H(\neg v)$, and four soft clauses: $(v \vee \neg c)$ of weight~$3$, $(v \vee \neg d)$ of weight~$2$, $(\neg v \vee e)$ of weight~$2$, and $(\neg v \vee f)$ of weight~$1$. For $C_H(v)$, we have $W_S(\neg v) = 3$, threshold $B = 3 - 1 = 2$, hard escape $R(h, \neg v) = (a \vee b)$, and positive-weight soft terms $(c, 3), (d, 2), (e, 2), (f, 1)$ with total weight $W_{\max} = 8$ and required safe slack $W_{\max} - B = 6$.
\begin{itemize}
  \item \emph{Tier~0:} The constraint watches only $\neg v$. Assignments to $a, \dots, f$ do not touch it while $v$ is unassigned or $v = 1$.
  \item \emph{Tier~1:} Once $v = 0$, the constraint watches the hard escape $(a \vee b)$. When $a = 1$, that escape is blocked (with witness $a = 1$); with no other escape left, the constraint moves to Tier~2.
  \item \emph{Tier~2:} The detector watches the heaviest non-true terms totaling at least $6$: $(c, 3)$, $(d, 2)$, and $(e, 2)$ (sum $7 \ge 6$), leaving $(f, 1)$ unwatched. If $d = 1$, the watched sum drops to $5 < 6$, so the detector adds $(f, 1)$ to restore $3 + 2 + 1 = 6 \ge 6$ (no conflict). If next $c = 1$, the remaining non-true weight drops to $2 + 1 = 3 < 6$, triggering a conflict. Selecting true terms heaviest-first picks $\{c\}$ alone (weight $3 > B = 2$), producing the minimal explanation clause $(v \vee \neg a \vee \neg c)$.
\end{itemize}
\end{example}

\subsection{Dual-Role Lazy Dominance and Exactness}
\label{sec:maxacdc_dual_role}

Keeping the pruning constraints outside the CNF clause database also gives a simple solution to the second challenge that works identically for unweighted \solver{MaxACDC} and weighted \solver{WMaxACDC}, without adaptive switching schedules or solver resets (beyond the static trigger-delay and soft-density filters of Sections~\ref{sec:maxacdc_wpms} and~\ref{sec:maxacdc_impl}). Instead of using the stored constraints only to block branches during forward search, \emph{Dual-Role Lazy Dominance} uses the same constraint table in two roles:

\begin{enumerate}
  \item \emph{Primal role --- greedy local improvement of feasible solutions:} Whenever CDCL finds a feasible complete assignment $x \in \mathcal{F}(H)$ that improves the current upper bound $\mathrm{UB}$, the solver runs up to $8$ greedy linear passes over the stored single-variable constraints of Definition~\ref{def:wpms_pruning} (checking both strict constraints with role $\ell = \ell_v$ and non-strict companions with role $\ell = \bar{\ell}_v$). Whenever $x \not\models \ell$, every hard escape $h \in H(\bar{\ell})$ is satisfied by another literal in $x$, and flipping $v$ to $\ell$ strictly improves the soft objective by $\Delta = \Phi_{\ell}^S(y) - W_S(\bar{\ell}) > 0$, the solver flips $v$ in $x$ and immediately lowers $\mathrm{UB} \leftarrow \mathrm{UB} - \Delta$ (stopping early if a pass makes no flips or $\mathrm{UB}$ reaches $0$). Each pass scans the constraint table linearly (typically taking a few milliseconds) and repeatedly removes suboptimal single-variable choices (reaching a single-flip local optimum whenever a pass terminates with no flips on an unfiltered constraint set), so \solver{MaxCDCL}'s core-based lower bounds can prove optimality without stepping through many intermediate solutions one cost unit at a time.
  \item \emph{Dual role --- learning pruning clauses on backtrack:} During forward branching and inside lookahead core probes, lazy constraint conflict checks are \emph{not} called, so forward search is never blocked directly by lazy constraint checks (only by level-$0$ units and any pruning clauses already learned on earlier backtracks). Only when CDCL hits a \emph{real} conflict---from a falsified hard clause, a soft-bound violation, or a lookahead lower bound---and backtracks does the solver check the remaining partial trail against the lazy constraint table. If that prefix already violates a stored pruning constraint, the explanation clause is learned immediately and drives further backtracking until the remaining trail violates no stored constraint, after which normal forward search resumes. When the solver finds a feasible solution with few conflicts, pruning constraints rarely intervene; when proving a bound produces many conflicts, pruning clauses are learned repeatedly where they help most.
\end{enumerate}

Overall, \solver{MaxACDC} and \solver{WMaxACDC} hook into the underlying \solver{MaxCDCL}/\solver{WMaxCDCL} solver at four points: (i)~once after initial simplification, building the master and live constraint tables and running level-$0$ propagation before the pre-search snapshot is saved; (ii)~whenever CDCL finds a feasible solution that improves $\mathrm{UB}$, running greedy local improvement to tighten $\mathrm{UB}$; (iii)~whenever a real conflict triggers backtracking, checking the surviving trail prefix against the live table and learning any violated explanation clause; and (iv)~whenever inprocessing modifies variables or an infeasible speculative trial bound triggers state restoration, rebuilding the live table from the master table (Section~\ref{sec:maxacdc_impl}).

The overall exactness of both solvers follows from Theorem~\ref{thm:wpms_soundness}, Proposition~\ref{prop:extensions_soundness}, and this epoch-restoration discipline across temporary upper bounds.

\begin{theorem}[Exactness of \solver{MaxACDC} and \solver{WMaxACDC}]
\label{thm:solver_exactness}
For every Weighted Partial Max-SAT formula $F = (H, S)$, upon termination \solver{MaxACDC} (when all weights equal $1$) and \solver{WMaxACDC} report that $H$ is unsatisfiable if and only if $\mathcal{F}(H) = \emptyset$, and otherwise return a feasible assignment $x' \in \mathcal{F}(H)$ achieving $\sat_S(x') = \OPT(H, S)$.
\end{theorem}
\begin{proof}
First suppose $\mathcal{F}(H) = \emptyset$. Neither CDCL search nor greedy local improvement ever accepts an assignment violating any clause in $H$, so no feasible model can be reported and termination can only return unsatisfiability.

Now suppose $\mathcal{F}(H) \neq \emptyset$, and let $x^* \in \mathcal{F}(H)$ be the unique lexicographically maximal optimal assignment of Theorem~\ref{thm:wpms_soundness} under the solver's shared preferred-literal vector and variable ordering $X \prec A$, with optimal falsified soft cost $\mathrm{OPT}_{\mathrm{cost}} = W(S) - \OPT(H, S)$. By Theorem~\ref{thm:wpms_soundness} and Proposition~\ref{prop:extensions_soundness}, $x^*$ satisfies every constraint in the master table $\mathcal{C}$ (single-variable, lifted, and pair-swap), and dropping constraints via trigger-delay filtering or variable elimination only weakens $\mathcal{C}$.

Next, verify that every on-demand explanation clause is implied directly by $\mathcal{C}$ independently of any cost bound. When a constraint $(\ell, B, E, T) \in \mathcal{C}$ conflicts under a partial assignment, the evaluator selects one satisfied witness literal $u_h \in R(h, \bar{\ell})$ from each hard escape $h \in E$ (so flipping the constraint's variable or pair cannot falsify any clause in $E$) and a subset $T' \subseteq T$ of currently true soft terms whose weights satisfy $\sum_{t \in T'} w(t) > B$. For each $t \in T'$, let $\rho(t)$ denote the disjunction of literals falsified by $t$'s truth witness: $\bar{u}$ when $t$ is a single literal $u = 1$, $\bar{u}_t$ when $t$ is a disjunction with satisfied literal $u_t = 1$, and $\bigvee_{u \in R} u$ when $t$ is a conjunction over a clause rest $R$ whose literals are all $0$. Any complete assignment falsifying the resulting explanation clause $\ell \vee \bigvee_{h \in E} \bar{u}_h \vee \bigvee_{t \in T'} \rho(t)$ sets $\ell = 0$, blocks every hard escape in $E$, and makes every term in $T'$ true, thereby violating the constraint in $\mathcal{C}$. Hence $x^*$ satisfies every explanation clause ever constructed. During initialization, before any upper bound $\mathrm{UB}$ is imposed, all level-$0$ propagation and pre-search probing derive consequences solely from $H$ and $\mathcal{C}$; therefore $x^*$ satisfies every clause, unit assignment, and literal equivalence stored in the pre-search snapshot, and $H \wedge \mathcal{C}$ remains satisfiable (so the solver can never falsely report unsatisfiability).

During search, \solver{MaxCDCL} and \solver{WMaxCDCL} execute successive search epochs under a current upper bound $\mathrm{UB}$, seeking an assignment in $\mathcal{F}(H)$ with $\cost_S(x) < \mathrm{UB}$. Within any single epoch, every hardened soft literal, lookahead lower-bound conflict, soft-bound conflict, and CDCL learned clause is a logical consequence of $H \wedge \mathcal{C} \wedge (\cost_S(x) < \mathrm{UB})$:
\begin{itemize}
  \item \emph{Speculative trial bounds ($\mathrm{UB} \le \mathrm{OPT}_{\mathrm{cost}}$ before the first feasible model):} No feasible assignment satisfies $\cost_S(x) < \mathrm{UB}$, so the epoch terminates with a refutation. Because no feasible model has been found yet, the solver raises $\mathrm{UB}$ and executes full state restoration (Section~\ref{sec:maxacdc_impl}), discarding all learned clauses, hardened soft literals, trail assignments beyond the pre-search snapshot, and post-initialization eliminations or literal equivalences, and rebuilding the live constraint table from the master table. Consequently, no deduction that depended on the infeasible trial bound survives into subsequent epochs.
  \item \emph{Valid upper bounds ($\mathrm{UB} > \mathrm{OPT}_{\mathrm{cost}}$) and monotonic tightening:} Whenever an epoch begins with $\mathrm{UB} > \mathrm{OPT}_{\mathrm{cost}}$, the witness $x^*$ satisfies $H$, $\mathcal{C}$, and $\cost_S(x^*) = \mathrm{OPT}_{\mathrm{cost}} < \mathrm{UB}$, so $x^*$ satisfies every clause, hardened literal, and unit derived in that epoch. Whenever a feasible model $x \in \mathcal{F}(H)$ is found, each greedy local-improvement flip to a role literal $\ell$ executes only when every hard clause in $H(\bar{\ell})$ is already satisfied by another literal and $\Delta > 0$; thus the resulting assignment $x'$ stays in $\mathcal{F}(H)$ with $\cost_S(x') = \cost_S(x) - \Delta < \cost_S(x)$, yielding a valid upper bound $\mathrm{UB} = \cost_S(x') \ge \mathrm{OPT}_{\mathrm{cost}}$. Once a feasible model is found, $\mathrm{UB}$ decreases monotonically without further restoration: as long as $\mathrm{UB} > \mathrm{OPT}_{\mathrm{cost}}$, $x^*$ satisfies $\cost_S(x^*) < \mathrm{UB} \le \mathrm{UB}_{\mathrm{prev}}$ for every earlier bound $\mathrm{UB}_{\mathrm{prev}}$ in the epoch, so $x^*$ continues to satisfy all previously learned clauses, hardened literals, and level-$0$ units, and the search cannot refute $\cost_S(x) < \mathrm{UB}$.
\end{itemize}
Termination with a refutation of $\cost_S(x) < \mathrm{UB}$ after finding a feasible model $x'$ can therefore occur only once $\mathrm{UB} = \mathrm{OPT}_{\mathrm{cost}}$---even if $x'$ itself is a different optimal assignment outside $\mathcal{V}(\mathcal{C})$---which gives $\sat_S(x') = \OPT(H, S)$.
\end{proof}

\subsection{Implementation Details}
\label{sec:maxacdc_impl}

We conclude Section~\ref{sec:maxacdc} by summarizing the data structures used to store and evaluate constraints in \solver{MaxACDC} and \solver{WMaxACDC}, together with the details needed to keep the constraint table consistent with \solver{MaxCDCL} and \solver{WMaxCDCL}.

\paragraph{Constraint representation and data structures.}
Every single-variable, lifted, and pair-swap constraint is stored in the same uniform format $(\ell, B, E, T, \text{flags})$: a role literal $\ell$, a signed $64$-bit integer threshold $B$, a list of hard escapes $E$, a list of positive-weight soft terms $T = \{(t_i, w_i)\}$ sorted by decreasing $64$-bit weight $w_i$, and a $1$-byte flag field (strict vs.\ non-strict, level-$0$ unit, or eligible for single-variable greedy local improvement). Each soft term carries a $1$-byte kind tag distinguishing three cases: a single literal $u$ (true when $u = 1$), a disjunction over a clause rest $R$ (true when at least one literal in $R$ is $1$), or a conjunction over a clause rest $R$ (true when every literal in $R$ is $0$).

To avoid pointer chasing and per-constraint dynamic allocations, all escapes, terms, and clause rests are packed into flat contiguous arrays indexed by \texttt{[begin, end)} integer offsets (compressed-sparse-row, CSR, format), with hard and soft clause rests stored once in shared pools and referenced by integer clause IDs. The table is split into two layers:
\begin{itemize}
  \item \emph{Master table:} Built once after initial simplification, storing the original constraints and shared hard/soft clause pools unchanged across restarts and inprocessing.
  \item \emph{Live table:} Compiled from the master table (and rebuilt only when inprocessing eliminates a variable referenced by an active constraint or restores the clause database). Compilation maps literals to their live equivalence representatives, drops level-$0$ fixed entries, merges duplicate single-literal terms and cancels complementary pairs $(u, \neg u)$ using exact $128$-bit integer accumulators to prevent overflow on wide weights, and stores each constraint's dynamic watch state: current tier ($0$, $1$, $2$, or retired), required safe slack $W_{\max} - B$ and watched weight sum (both $128$-bit integers), a byte array marking which terms are watched, and a $32$-bit generation counter \texttt{gen}.
\end{itemize}

The three watch tiers use dedicated flat watch lists: Tier~0 indexes by literal $\bar{\ell}$; Tier~1 indexes by shared hard-escape ID (reached from an assigned literal via a static CSR literal-to-escape occurrence table); and Tier~2 uses separate watch lists for single literals, shared soft-clause disjunctions, and conjunctions (each watched conjunction tracks a single non-false literal, moving to another non-false literal when falsified and firing only when every literal in its rest is false). Each watch entry stores the constraint's \texttt{gen} value at attachment time; whenever a constraint changes tier or replaces a watched term, incrementing \texttt{gen} invalidates older watch entries in $O(1)$ without removing them from watch lists (periodic compaction clears stale entries once they accumulate), avoiding any undo work on backtracking. Finally, a $1$-byte-per-literal bitmask records which watch lists are non-empty, and \texttt{maxWatchedVar} stores the highest variable index appearing in any live constraint, so assignments to auxiliary or unwatched variables skip the lazy evaluator in $O(1)$ time.

\paragraph{Solver integration.}
Four additional details keep the lazy constraint table consistent with \solver{MaxCDCL} and \solver{WMaxCDCL}:
\begin{itemize}
  \item \emph{Inprocessing and restart synchronization:} Whenever the base solver merges equivalent literals, eliminates variables, or restores its pre-search state after an infeasible speculative upper-bound try (clearing all learned clauses, hardened soft literals, and post-initialization trail assignments, eliminations, and literal equivalences), the live table is rebuilt from the master table, remapping literals to their live representatives and removing any constraint referencing an eliminated variable. By Theorem~\ref{thm:wpms_soundness} and Proposition~\ref{prop:extensions_soundness}, removing constraints only weakens $\mathcal{C}$ and preserves exactness.
  \item \emph{Pre-search propagation and separation from feasibility routines:} During pre-search failed-literal and incompatibility probing, lazy unit propagation derives valid level-$0$ units from the stored constraints. To keep pruning assumptions from distorting feasibility-only procedures, separate marks ensure that only implications derived purely from $H$ are permanently substituted as literal equivalences or passed to \solver{WMaxCDCL}'s \solver{Satttime} local-search routine; clauses learned from pruning conflicts are marked and excluded from \solver{Satttime}.
  \item \emph{Soft-density activation gate:} On formulas where soft clauses form a tiny fraction of the instance ($|S| / |V| < 1\%$, common in bit-vector encodings where soft clauses represent a narrow objective register while over $99\%$ of variables appear only in hard constraints), pruning constraints have almost no soft structure to use. When $100 \cdot |S| / |V| < 1$, all ACDC components deactivate before preprocessing so the solver runs identically to plain \solver{MaxCDCL} or \solver{WMaxCDCL}.
  \item \emph{Deterministic lookahead prefix caching:} In both \solver{MaxACDC} and \solver{WMaxACDC}, we enforce a strict total order on the lookahead soft-variable priority queue (breaking ties deterministically by variable index) and cache the sorted prefix popped within a lookahead call, avoiding repeated heap reinsertions while keeping the search order identical.
\end{itemize}

\section{Empirical Evaluation on MaxSAT Evaluation 2026}
\label{sec:mse2026}

We now evaluate \solver{MaxACDC} and \solver{WMaxACDC} on the complete Exact benchmark suite of MaxSAT Evaluation 2026 \citep{MSE2026,jabs2026maxsat}. Detailed per-family breakdowns and mechanism ablations appear in Appendix~\ref{app:mse2026_details}.

\subsection{Experimental Setup}
\label{sec:mse2026_setup}

\paragraph{Benchmarks and baselines.}
We evaluate on all $607$ instances ($65$ families) of the Exact Unweighted track and all $609$ instances ($45$ families) of the Exact Weighted track---$1{,}216$ instances in total. On the unweighted track we compare standalone \solver{MaxCDCL 2026} against \solver{MaxACDC}; on the weighted track we compare standalone \solver{WMaxCDCL 2026} against \solver{WMaxACDC}. As discussed in Section~\ref{sec:maxacdc_base}, comparing against the standalone base solvers (without \solver{SCIP} or multi-solver portfolios) isolates the causal effect of pruning constraints. Both arms of each comparison run from the exact same release binary (compiled with Apple clang~21.0.0 at \texttt{-O3 -DNDEBUG}, disabling low-degree input projection in both arms so every difference comes solely from Section~\ref{sec:maxacdc}); without ACDC options, the binary executes the verbatim \solver{MaxCDCL 2026} / \solver{WMaxCDCL 2026} code path. The solver source code, synthetic experiment scripts (Section~\ref{sec:synthetic}), and MaxSAT Evaluation 2026 experiment harness are publicly available at \url{https://github.com/konstantinkutzkov/MaxACDC}.

\paragraph{Hardware, timing, and verification.}
All experiments were run on an Apple MacBook Pro with an M4~Max processor ($10$ performance cores, $4$ efficiency cores) and $36$\,GB of unified memory under macOS~27.2.1. For all $801$ qualified instances ($S/V \ge 1\%$), paired baseline and ACDC runs were executed back-to-back under identical load, with six concurrent single-core worker processes so every run had a dedicated performance core; on the remaining $415$ sparse-soft instances ($S/V < 1\%$), where the soft-density gate deactivates all ACDC code paths before preprocessing so the binary executes verbatim \solver{MaxCDCL}/\solver{WMaxCDCL}, the baseline run is reused identically ($2{,}017$ distinct solver executions across the $2{,}432$ evaluated instance--solver pairs). Each run had a $3{,}600$\,s CPU time limit enforced by the solver (\texttt{-cpu-lim=3600}); CPU time (user plus system time) and peak resident memory (RSS) were recorded via \texttt{/usr/bin/time -l}, with decompression performed outside the solver timer. Every reported model was independently verified against the raw input clauses, cross-checked between the paired arms, and checked against the official MaxSAT Evaluation 2026 metadata optima. Across all runs, there were \emph{zero} exactness mismatches.

\paragraph{Metrics and qualified scope.}
We report the number of solved instances (optimal or unsatisfiable), the penalized average runtime PAR-2 (assigning $7{,}200$\,s to unsolved instances), the common-solved CPU time ratio over instances solved by both arms ($N_c$), and two-sided Wilcoxon signed-rank tests on paired instance runtimes. Because the soft-density activation gate of Section~\ref{sec:maxacdc_impl} deactivates ACDC when $S/V < 1\%$,  i.e., we generate pruning constraints only for formulas where the number of soft clauses is not too low, we report metrics both over the full track ($607$ unweighted, $609$ weighted) and over the \emph{qualified} subset where $S/V \ge 1\%$ and ACDC is active ($450$ unweighted instances, $74.1\%$; $351$ weighted instances, $57.6\%$). On the remaining instances ($157$ unweighted, $258$ weighted), \solver{MaxCDCL}/\solver{WMaxCDCL} and \solver{MaxACDC}/\solver{WMaxACDC} execute identically.

\subsection{Overall Results and Time-Horizon Behavior}
\label{sec:mse2026_overall}

Table~\ref{tab:mse2026_overview} summarizes the $3{,}600$\,s results across both tracks, and Tables~\ref{tab:mse2026_horizons_unw} and~\ref{tab:mse2026_horizons_wt} report solved counts, PAR-2 scores, and common-solved CPU times at eight time horizons from $1$ to $60$~minutes. Per-instance scatter and paired-runtime plots for both qualified tracks appear in Appendix~\ref{app:runtime_plots} (Figures~\ref{fig:app_scatter} and~\ref{fig:app_paired}).

\begin{table}[t]
  \caption{Summary of MaxSAT Evaluation 2026 Exact track results (3,600\,s CPU limit, 0 exactness mismatches across all 1,216 instances). Base denotes \solver{MaxCDCL} / \solver{WMaxCDCL}; ACDC denotes \solver{MaxACDC} / \solver{WMaxACDC}.}
  \label{tab:mse2026_overview}
  \centering
  \small
  \setlength{\tabcolsep}{4pt}
  \begin{tabular}{@{}lrrrrrrrr@{}}
    \toprule
    & & \multicolumn{3}{c}{Solved} & \multicolumn{3}{c}{PAR-2 (s)} & Comm.\ CPU \\
    \cmidrule(lr){3-5} \cmidrule(lr){6-8}
    Track and Scope & $N$ & Base & ACDC & $+ / -$ & Base & ACDC & $\Delta$ & Ratio ($N_c$) \\
    \midrule
    Unweighted (All) & 607 & 405 & 414 & $+10 / -1$ & 2522.02 & 2414.40 & $-4.27\%$ & 1.07$\times$ (404) \\
    Unweighted (Qualified, $S/V \ge 1\%$) & 450 & 301 & 310 & $+10 / -1$ & 2467.34 & 2322.17 & $-5.88\%$ & 1.16$\times$ (300) \\
    \addlinespace
    Weighted (All) & 609 & 421 & 422 & $+1 / -0$ & 2408.13 & 2374.93 & $-1.38\%$ & 1.16$\times$ (421) \\
    Weighted (Qualified, $S/V \ge 1\%$) & 351 & 221 & 222 & $+1 / -0$ & 2784.34 & 2726.75 & $-2.07\%$ & 1.60$\times$ (221) \\
    \bottomrule
  \end{tabular}
\end{table}

\paragraph{Exact Unweighted track.}
Across all $607$ instances, \solver{MaxACDC} solves $414$ instances versus $405$ for \solver{MaxCDCL} ($+10$ unique solves and only $1$ unique loss), reducing overall PAR-2 by $4.27\%$ ($2{,}522.02 \to 2{,}414.40$\,s; Wilcoxon signed-rank $z = +5.07$, $p = 4.0 \times 10^{-7}$). On the $450$ qualified instances, PAR-2 drops by $5.88\%$ ($2{,}467.34 \to 2{,}322.17$\,s) and total CPU time across the $300$ commonly solved instances decreases by $13.4\%$ ($1.16\times$ speedup; common-CPU Wilcoxon $z = +4.39$, $p = 1.1 \times 10^{-5}$). As Table~\ref{tab:mse2026_horizons_unw} shows, \solver{MaxACDC} maintains a steady advantage at every horizon from $1$~minute ($+15$ solved, $-5.89\%$ qualified PAR-2) through $20$~minutes ($+12$ solved, $-6.86\%$) to $60$~minutes ($+9$ solved, $-5.88\%$). Importantly, the gain is not driven solely by one standout family: even when the entire \texttt{planning-hplus} family, on which \solver{MaxACDC} achieves its most impressive wins, is excluded ($N = 582$), improvements remain highly statistically significant (PAR-2 Wilcoxon $z = +4.09$, $p = 4.3 \times 10^{-5}$; common CPU $z = +4.06$, $p = 5.0 \times 10^{-5}$), with $74$ wins against $33$ losses by at least a $10\%$ margin on instances taking at least $1$\,s.

\paragraph{Exact Weighted track.}
Across all $609$ instances, \solver{WMaxACDC} solves $422$ instances versus $421$ for \solver{WMaxCDCL} with \emph{zero} one-hour losses ($+1 / -0$), lowering overall PAR-2 by $1.38\%$ ($2{,}408.13 \to 2{,}374.93$\,s; Wilcoxon $z = +4.74$, $p = 2.2 \times 10^{-6}$). On the $351$ qualified instances, PAR-2 drops by $2.07\%$ and total CPU time across the $221$ commonly solved instances drops by $37.4\%$---a $1.60\times$ speedup ($186.9 \to 117.0$\,s average CPU; common-CPU Wilcoxon $z = +4.65$, $p = 3.3 \times 10^{-6}$). The time-horizon profile in Table~\ref{tab:mse2026_horizons_wt} highlights especially strong gains at practical budgets of $1$--$20$~minutes: \solver{WMaxACDC} solves $+29$ additional instances at $1$~minute ($-11.71\%$ qualified PAR-2), $+23$ additional instances at $5$~minutes ($-13.56\%$ qualified PAR-2, $1.62\times$ common CPU), and $+12$ additional instances at $10$~minutes ($2.04\times$ common CPU, peaking at $2.56\times$ at $20$~minutes). Excluding the single largest weighted winner (\texttt{maximum-colorful-subtree}, $N = 584$), gains remain statistically significant (PAR-2 Wilcoxon $z = +2.40$, $p = 0.017$; common CPU $z = +2.29$, $p = 0.022$), with $57$ wins against $28$ losses (more than $2{:}1$) by a $10\%$ margin on instances taking at least $1$\,s.

\paragraph{Memory overhead.}
Consistent with the zero-clause lazy design of Sections~\ref{sec:maxacdc_lazy} and~\ref{sec:maxacdc_impl}, typical peak memory overhead is low on both tracks: over all instances whose baseline peak RSS exceeds $10$\,MB, the median ratio of ACDC to baseline peak RSS is $1.026\times$ on unweighted ($n = 542$; $90$th percentile $1.40\times$, $95$th percentile $1.52\times$, maximum $2.37\times$, with identical overall peak $13.5$\,GB) and $1.000\times$ on weighted ($n = 591$; $90$th percentile $1.35\times$, $95$th percentile $1.58\times$). In the upper tail, very large formulas with millions of clauses can incur roughly $1.5\times$--$2.4\times$ peak RSS from storing the master/live tables or temporary extraction occurrence lists (reaching $17.4$\,GB versus $14.0$\,GB baseline on the largest $24$-million-variable \emph{minimum-weight-dominating-set} instance), and one small weighted instance (\emph{maximum-probability-minimum-cut-set}, \texttt{idx=512}) rose from $17.3$\,MB to $319.3$\,MB ($18.5\times$) along a longer search path.

\begin{table}[t]
  \caption{Time-horizon results on the MaxSAT Evaluation 2026 Exact Unweighted track (\solver{MaxCDCL} vs.\ \solver{MaxACDC}, 3,600\,s limit).}
  \label{tab:mse2026_horizons_unw}
  \centering
  \small
  \setlength{\tabcolsep}{4.5pt}
  \begin{tabular}{@{}lrrrrrrrrr@{}}
    \toprule
    & \multicolumn{3}{c}{Solved} & \multicolumn{3}{c}{PAR-2 (s)} & \multicolumn{3}{c}{Common Solved} \\
    \cmidrule(lr){2-4} \cmidrule(lr){5-7} \cmidrule(lr){8-10}
    Horizon & \solver{MaxCDCL} & \solver{MaxACDC} & $\Delta$ & \solver{MaxCDCL} & \solver{MaxACDC} & $\Delta$ & $N_c$ & Avg CPU (s) & Ratio \\
    \midrule
    \multicolumn{10}{@{}l}{\emph{All instances ($N = 607$)}} \\
    1\,m & 261 & 276 & $+15$ & 71.65 & 68.83 & $-3.94\%$ & 258 & 7.1 / 6.8 & 1.03$\times$ \\
    5\,m & 343 & 352 & $+9$ & 284.76 & 273.29 & $-4.03\%$ & 342 & 41.6 / 37.3 & 1.11$\times$ \\
    10\,m & 368 & 377 & $+9$ & 513.44 & 493.30 & $-3.92\%$ & 366 & 65.0 / 60.9 & 1.07$\times$ \\
    20\,m & 389 & 401 & $+12$ & 934.00 & 888.93 & $-4.83\%$ & 389 & 112.4 / 106.1 & 1.06$\times$ \\
    30\,m & 396 & 404 & $+8$ & 1341.07 & 1285.85 & $-4.12\%$ & 395 & 134.4 / 124.5 & 1.08$\times$ \\
    40\,m & 401 & 409 & $+8$ & 1736.52 & 1665.69 & $-4.08\%$ & 400 & 157.2 / 145.6 & 1.08$\times$ \\
    50\,m & 404 & 412 & $+8$ & 2127.00 & 2041.14 & $-4.04\%$ & 403 & 175.4 / 163.7 & 1.07$\times$ \\
    60\,m & 405 & 414 & $+9$ & 2522.02 & 2414.40 & $-4.27\%$ & 404 & 183.3 / 171.7 & 1.07$\times$ \\
    \addlinespace
    \multicolumn{10}{@{}l}{\emph{Qualified instances, $S/V \ge 1\%$ ($N = 450$)}} \\
    1\,m & 218 & 233 & $+15$ & 64.67 & 60.86 & $-5.89\%$ & 215 & 5.2 / 4.9 & 1.06$\times$ \\
    5\,m & 270 & 279 & $+9$ & 259.87 & 244.39 & $-5.95\%$ & 269 & 32.4 / 26.9 & 1.20$\times$ \\
    10\,m & 282 & 291 & $+9$ & 479.55 & 452.38 & $-5.67\%$ & 280 & 47.0 / 41.6 & 1.13$\times$ \\
    20\,m & 294 & 306 & $+12$ & 886.75 & 825.96 & $-6.86\%$ & 294 & 83.8 / 75.4 & 1.11$\times$ \\
    30\,m & 298 & 306 & $+8$ & 1284.44 & 1209.96 & $-5.80\%$ & 297 & 99.2 / 86.0 & 1.15$\times$ \\
    40\,m & 300 & 308 & $+8$ & 1677.80 & 1582.26 & $-5.69\%$ & 299 & 109.1 / 93.6 & 1.16$\times$ \\
    50\,m & 301 & 309 & $+8$ & 2070.01 & 1954.19 & $-5.60\%$ & 300 & 117.0 / 101.3 & 1.16$\times$ \\
    60\,m & 301 & 310 & $+9$ & 2467.34 & 2322.17 & $-5.88\%$ & 300 & 117.0 / 101.3 & 1.16$\times$ \\
    \bottomrule
  \end{tabular}
\end{table}

\begin{table}[t]
  \caption{Time-horizon results on the MaxSAT Evaluation 2026 Exact Weighted track (\solver{WMaxCDCL} vs.\ \solver{WMaxACDC}, 3,600\,s limit).}
  \label{tab:mse2026_horizons_wt}
  \centering
  \small
  \setlength{\tabcolsep}{4.5pt}
  \begin{tabular}{@{}lrrrrrrrrr@{}}
    \toprule
    & \multicolumn{3}{c}{Solved} & \multicolumn{3}{c}{PAR-2 (s)} & \multicolumn{3}{c}{Common Solved} \\
    \cmidrule(lr){2-4} \cmidrule(lr){5-7} \cmidrule(lr){8-10}
    Horizon & \solver{WMaxCDCL} & \solver{WMaxACDC} & $\Delta$ & \solver{WMaxCDCL} & \solver{WMaxACDC} & $\Delta$ & $N_c$ & Avg CPU (s) & Ratio \\
    \midrule
    \multicolumn{10}{@{}l}{\emph{All instances ($N = 609$)}} \\
    1\,m & 248 & 277 & $+29$ & 75.25 & 70.35 & $-6.51\%$ & 247 & 9.9 / 9.1 & 1.09$\times$ \\
    5\,m & 329 & 352 & $+23$ & 301.93 & 278.25 & $-7.84\%$ & 328 & 48.1 / 40.3 & 1.19$\times$ \\
    10\,m & 370 & 382 & $+12$ & 527.13 & 495.01 & $-6.09\%$ & 369 & 92.4 / 75.2 & 1.23$\times$ \\
    20\,m & 392 & 393 & $+1$ & 940.83 & 913.89 & $-2.86\%$ & 391 & 131.0 / 94.4 & 1.39$\times$ \\
    30\,m & 404 & 404 & $0$ & 1326.66 & 1300.70 & $-1.96\%$ & 403 & 169.8 / 131.9 & 1.29$\times$ \\
    40\,m & 413 & 411 & $-2$ & 1690.15 & 1672.95 & $-1.02\%$ & 411 & 206.4 / 166.5 & 1.24$\times$ \\
    50\,m & 417 & 418 & $+1$ & 2054.75 & 2024.04 & $-1.49\%$ & 417 & 238.2 / 201.9 & 1.18$\times$ \\
    60\,m & 421 & 422 & $+1$ & 2408.13 & 2374.93 & $-1.38\%$ & 421 & 268.3 / 231.6 & 1.16$\times$ \\
    \addlinespace
    \multicolumn{10}{@{}l}{\emph{Qualified instances, $S/V \ge 1\%$ ($N = 351$)}} \\
    1\,m & 149 & 178 & $+29$ & 72.61 & 64.11 & $-11.71\%$ & 148 & 8.0 / 6.6 & 1.22$\times$ \\
    5\,m & 185 & 208 & $+23$ & 303.06 & 261.97 & $-13.56\%$ & 184 & 36.2 / 22.3 & 1.62$\times$ \\
    10\,m & 199 & 211 & $+12$ & 555.53 & 499.79 & $-10.03\%$ & 198 & 63.0 / 30.8 & 2.04$\times$ \\
    20\,m & 213 & 214 & $+1$ & 1013.11 & 966.36 & $-4.61\%$ & 212 & 110.6 / 43.2 & 2.56$\times$ \\
    30\,m & 217 & 217 & $0$ & 1461.79 & 1416.75 & $-3.08\%$ & 216 & 135.2 / 64.4 & 2.10$\times$ \\
    40\,m & 219 & 217 & $-2$ & 1904.70 & 1874.87 & $-1.57\%$ & 217 & 144.2 / 68.6 & 2.10$\times$ \\
    50\,m & 220 & 221 & $+1$ & 2347.00 & 2293.72 & $-2.27\%$ & 220 & 171.8 / 103.0 & 1.67$\times$ \\
    60\,m & 221 & 222 & $+1$ & 2784.34 & 2726.75 & $-2.07\%$ & 221 & 186.9 / 117.0 & 1.60$\times$ \\
    \bottomrule
  \end{tabular}
\end{table}

\subsection{Per-Family Gains and Competition Context}
\label{sec:mse2026_families}

Complete per-family tables for all $65$ unweighted and $45$ weighted families appear in Appendix~\ref{app:mse2026_details} (Tables~\ref{tab:app_unw_families} and~\ref{tab:app_wt_families}). On the unweighted track, \solver{MaxACDC}'s $10$ unique solves occur in \emph{planning-hplus} ($+8$, from $5/25$ to $13/25$), \emph{oblique-decision-trees} ($+1$, $20/25 \to 21/25$), and \emph{inconsistency-measurement} ($+1$, $1/15 \to 2/15$), with a single unique loss in \emph{extension-enforcement} ($7/10 \to 6/10$). Substantial common-solved speedups span many diverse domains beyond planning: \emph{security-weakness-witnesses} ($3.00\times$, $1{,}326.0 \to 441.5$\,s across $15/15$), \emph{tpr} ($1.70\times$), \emph{approximately-propagation-complete} ($1.55\times$), \emph{inconsistency-measurement} ($1.50\times$), \emph{ramsey-numbers} ($1.44\times$), \emph{railway-timetabling} ($1.40\times$), \emph{parametric-role-based-access-control-maintenance} ($1.28\times$), and \emph{oblique-decision-trees} ($1.16\times$).

On the weighted track, \solver{WMaxACDC} adds a unique solve in \emph{decision-trees} ($0/15 \to 1/15$) with zero losses, while delivering large speedups across multiple families: \emph{maximum-colorful-subtree} ($12.19\times$, $13{,}413.7 \to 1{,}100.2$\,s across all $25/25$ instances), \emph{network-community-structure} ($3.27\times$, $2{,}755.9 \to 841.7$\,s across $21$ solved), \emph{single-cell-dna-sequencing} ($1.71\times$), \emph{counterfactual-explanations} ($1.46\times$, $1{,}154.4 \to 789.7$\,s across $25/25$), \emph{judgment-aggregation} ($1.39\times$, saving over $2{,}000$\,s across $14$ solved), \emph{parametric-role-based-access-control-maintenance} ($1.34\times$), and \emph{interpretable-rule-based-classifiers} ($1.27\times$).

\paragraph{Context relative to the published MSE 2026 field.}
To situate these gains against the broader state of the art without confounding hardware differences, we cross-checked our runs against the official per-instance MaxSAT Evaluation 2026 logs \citep{MSE2026} (on the competition's EPYC cluster, standalone \solver{MaxCDCL 2026} and \solver{WMaxCDCL 2026} solved $401$ and $418$ instances versus $405$ and $421$ on our machine). Two points stand out. First, both \solver{MaxACDC} and \solver{WMaxACDC} solve instances that \emph{none} of the competition entries solved: unweighted \texttt{oblique-decision-trees} instance \texttt{510033a43e} ($2{,}968$\,s vs.\ $0/22$ competition entries) and weighted \texttt{decision-trees} instance \texttt{5d75c9c691} ($2{,}443$\,s vs.\ $0/15$ competition entries across the entire $15$-instance family). Second, our headline speedups are not merely blind spots of \solver{MaxCDCL}: on the eight large \texttt{visitall} grids ($51{\times}51$--$63{\times}63$), \solver{MaxACDC} finishes in $1.5$--$4.6$\,s compared to $60.8$--$232.5$\,s for the Virtual Best Solver of all $22$ unweighted competition entries ($71.4$--$305.2$\,s for overall winner \solver{UWrMaxSat}); on \texttt{maximum-colorful-subtree}, \solver{WMaxACDC} solves all $25/25$ instances in $1{,}100$\,s total versus $24/25$ in $41{,}214$\,s for \solver{UWrMaxSat}; and overall, \solver{MaxACDC} and \solver{WMaxACDC} solve $39$ unweighted and $11$ weighted instances on which \solver{UWrMaxSat} timed out.

\subsection{Ablation Study: Evaluating Both Roles of Lazy Pruning}
\label{sec:mse2026_ablations}

Two ablations in Appendix~\ref{app:mse2026_details} confirm that both roles of our lazy pruning strategy (Section~\ref{sec:maxacdc_dual_role})---greedy local improvement and learning pruning clauses on backtrack---contribute directly to these gains.

\paragraph{Separating the two roles on \texttt{planning-hplus}.}
The $25$ instances in \emph{planning-hplus} come from two delete-relaxation planning domains that illustrate the two roles separately. On all $11$ \texttt{visitall} grid instances (Table~\ref{tab:app_visitall}), \solver{MaxACDC} solves every grid---up to $135{,}463$ variables and $5.58 \times 10^6$ hard clauses---in $0.24$--$4.61$\,s using $31$--$154$ conflicts, whereas \solver{MaxCDCL} solves only $3/11$ (speedups of $2.9\times$--$3{,}967\times$ on the three small grids and over $780\times$--$2{,}400\times$ on the eight larger grids). The ablation on \texttt{pfile62} and \texttt{pfile55} (Table~\ref{tab:app_visitall_ablation}) shows clearly why this happens: \solver{MaxCDCL}'s lookahead already computes the exact optimal lower bound at decision level~$0$, so the only bottleneck is reaching an optimal feasible assignment. Plain \solver{MaxCDCL} first finds a feasible plan containing hundreds of redundant grid moves and then gets stuck removing them one move at a time. In \solver{MaxACDC}, greedy local improvement removes all $160$--$324$ redundant moves in a single linear pass, lowering the upper bound to match the level-$0$ lower bound immediately with zero further conflicts. At the same time, checking pruning constraints only after real conflicts (rather than during forward search) avoids rejecting redundant feasible assignments while searching for the first solution, cutting the number of conflicts needed to find the first feasible plan by roughly tenfold ($1{,}847 \to 143$ on \texttt{pfile62}; $1{,}478 \to 140$ on \texttt{pfile55}). Conversely, on the \texttt{pipesworld-tankage} instances in the same family, the solver spends most of its time proving bounds without finding a feasible solution (so greedy local improvement rarely runs); here learning pruning clauses on backtrack alone speeds up the two solved instances by $3.52\times$ ($1{,}812.1 \to 515.2$\,s) and $2.51\times$ ($127.2 \to 50.6$\,s).

\paragraph{Eager pruning versus backtrack-only pruning on the weighted track.}
Table~\ref{tab:app_wt_ablation} compares standalone \solver{WMaxCDCL}, an eager variant that checks lazy pruning constraints at every search node and inside lookahead, and \solver{WMaxACDC} (which combines greedy local improvement with backtrack-only conflict checking), both on a $25$-instance diagnostic panel and across the full $609$-instance weighted track. Eager checking already sped up several families, but caused two one-hour losses ($+2 / -2$, net $0$) because blocking dominated branches during forward search made finding feasible solutions harder (Challenge~2 of Section~\ref{sec:maxacdc_challenges}). Separating the constraints into greedy local improvement and backtrack-only learning outperforms both \solver{WMaxCDCL} and the eager variant on every aggregate metric: it eliminates both one-hour losses ($+1 / -0$), improves PAR-2 across both all ($2{,}408.13 \to 2{,}374.93$\,s) and qualified ($2{,}784.34 \to 2{,}726.75$\,s) instances, and cuts total CPU time on the $219$ qualified instances solved by all three configurations from $36{,}970.5$\,s (plain) and $22{,}965.9$\,s (eager) down to $20{,}668.1$\,s.

\section{When Pruning Constraints Do Not Help}
\label{sec:failure_modes}

Pruning constraints are not a universal speedup across all Max-SAT benchmarks. Below we separate what we directly observed in the MaxSAT Evaluation 2026 runs (regimes where \solver{MaxACDC} and \solver{WMaxACDC} are neutral or slower than the baseline) from broader structural limitations of our current rules, and then summarize when the approach pays off.

\paragraph{Observed regime 1: Sparse-soft formulas ($S/V < 1\%$).}
Across MaxSAT Evaluation 2026, $157$ of the $607$ unweighted instances ($25.9\%$, across $20$ families) and $258$ of the $609$ weighted instances ($42.4\%$, across $23$ families) contain fewer than one soft clause per $100$ variables. Typical examples include scheduling and routing benchmarks (\emph{open-shop-scheduling}, \emph{job-shop-scheduling}, \emph{two-echelon-vehicle-routing}, \emph{single-machine-scheduling}), \emph{multidimensional-knapsack}, \emph{bnn-verification}, \emph{program-disambiguation}, and \emph{phylogenetic-trees}. In these formulas, over $99\%$ of variables exist only to encode hard constraints or arithmetic circuits while soft clauses lie on a narrow objective register. Almost no variables carry direct soft weight and nearly every hard variable is critical for multiple hard clauses, leaving local pruning constraints little to act on. The soft-density activation gate ($S/V < 1\%$, Section~\ref{sec:maxacdc_impl}) deactivates ACDC before preprocessing on all $415$ of these instances, keeping their overhead at zero.

\paragraph{Observed regime 2: Constraints that remain inactive during search.}
Even on qualified instances ($S/V \ge 1\%$), the solver frequently builds and maintains the constraint table without obtaining pruning conflicts during search. This happens in two ways:
\begin{itemize}
  \item \emph{Zero surviving constraints after filtering:} Consistent with Sections~\ref{sec:pure_sparsity} and~\ref{sec:synthetic}, when variables appear in many soft or hard clauses, constraints require too many neighbor assignments before triggering and exceed the trigger-delay cap of~$5$ on mixed formulas. Across the qualified subsets, $52$ unweighted instances (including all $5/5$ \emph{frb} and $4/4$ \emph{steiner-triple-systems}) and $48$ weighted instances (including $15$ \emph{judgment-aggregation} and $8$ \emph{minimum-weight-dominating-set} instances) retain zero lazy constraints.
  \item \emph{Active constraints that never fire:} Across the commonly solved qualified instances, $150$ unweighted instances (including all $25/25$ \emph{lights-out} and $10/10$ \emph{drmx-cryptogen}) and $89$ weighted instances retain active lazy constraints yet record zero pruning conflicts during search. A common special case is bound-dominated search, where \solver{MaxCDCL}'s lookahead lower bounds prune suboptimal branches before any stored pruning constraint is violated. On these instances, the solver pays the small cost of building and updating watch structures without reaping pruning gains.
\end{itemize}
In practice, that direct maintenance overhead stays low: initializing the lazy table never exceeds $0.16$\,s on unweighted or $0.32$\,s on weighted across all $1{,}216$ instances, and even on \emph{lights-out} ($25/25$ instances with over two million conflicts and zero pruning conflicts), the overall PAR-2 ratio is $0.95\times$.

\paragraph{Observed regime 3: Slowdowns from CDCL search-path and local-search sensitivity.}
Rather than raw evaluation overhead, the few noticeable slowdowns across our $1{,}216$ instances come from learned pruning clauses or small ordering changes steering CDCL search and local search onto less favorable paths:
\begin{itemize}
  \item \emph{Unweighted track:} The single one-hour loss out of $607$ instances occurs in \emph{extension-enforcement} (\texttt{idx=427}, $2{,}397.3$\,s to timeout; sibling \texttt{idx=24} slows from $1{,}333.9$ to $1{,}943.5$\,s). On these instances, $628$--$2{,}040$ pruning conflicts and heavy pre-search propagation shift VSIDS variable activities onto a longer search path, nearly doubling total conflicts ($635\text{k} \to 1.15\text{M}$ on \texttt{idx=427}; $379\text{k} \to 752\text{k}$ on \texttt{idx=24}). A similar pattern occurs on one \emph{SeanSafarpour} instance (\texttt{idx=97}, $236.5 \to 565.0$\,s, $255$ pruning conflicts).
  \item \emph{Weighted track:} Although \solver{WMaxACDC} has zero one-hour losses across all $609$ instances, individual solved instances slow down in \emph{asp-optimization} (\texttt{idx=592}, $1{,}485.5 \to 2{,}405.5$\,s, $135$ pruning conflicts) and \emph{quantum-circuit} (\texttt{idx=471}, $113.0 \to 815.5$\,s). Tracing \texttt{idx=471} shows how local search can amplify trajectory differences: \solver{WMaxACDC} refutes the initial unsatisfiable bounds faster than \solver{WMaxCDCL} ($24{,}788$ vs.\ $34{,}846$ conflicts to refute $\mathrm{UB} = 60$), and both solvers then find a feasible solution of cost~$87$. From its cost-$87$ solution, plain \solver{WMaxCDCL}'s \solver{Satttime} local search immediately drops to the optimum~$81$ (proving optimality in $1{,}553$ more conflicts), whereas from \solver{WMaxACDC}'s different cost-$87$ solution \solver{Satttime} finds no improvement and CDCL must step down through $84$ to $81$ via two additional satisfiable searches.
  \item \emph{Zero-conflict ordering variance:} A few slowdowns occur even with zero pruning conflicts---such as \emph{discrete-event-system-diagnosis} (\texttt{idx=233}, $457.0 \to 1{,}030.0$\,s), \emph{lights-out} (\texttt{idx=66}, $780.8 \to 949.3$\,s), and \emph{pareto-optimal-interpretation-synthesis} (\texttt{idx=560}, $2{,}163.3 \to 2{,}594.2$\,s)---where deterministic lookahead tie-breaking or pre-search ordering perturbs CDCL's branching sequence. Such variance moves individual runtimes in both directions, while the paired Wilcoxon tests in Section~\ref{sec:mse2026_overall} confirm a strong net gain across both tracks.
\end{itemize}

\paragraph{Broader design limitations.}
Beyond the regimes directly measured above, two structural limitations of our current design are worth noting as potential weaknesses on future benchmarks. First, as noted in Section~\ref{sec:maxacdc_wpms}, our lifting and pair-swap rules cover only single-layer Tseitin gates, single-polarity relaxation variables, and binary mutual-exclusion clauses. On encodings that express the objective through deeper multi-level auxiliary circuits, cardinality or totalizer networks, or arithmetic subcircuits, flipping a decision variable alone falsifies an internal hard clause (so $\mathrm{esc}_H$ stays true) and our syntactic rules will not recover the underlying comparison. Second, adding learned pruning clauses and pre-search units can interact with CDCL variable-selection heuristics and lookahead lower-bound probing in ways that are difficult to predict in advance---a general risk in clause-learning solvers that is reflected in the isolated slowdowns on \emph{extension-enforcement} and \emph{asp-optimization}.

\paragraph{Summary: when pruning constraints help.}
Putting Sections~\ref{sec:pure_maxsat}, \ref{sec:synthetic}, and~\ref{sec:mse2026} together with the regimes above, pruning constraints pay off most when (1)~soft clauses cover a meaningful fraction of variables ($S/V \ge 1\%$) with low-to-moderate local degree or match our lifting and binary mutual-exclusion rules, (2)~feasible assignments often contain redundant or suboptimal local choices that greedy local improvement removes in a single pass (as in \texttt{visitall} within \emph{planning-hplus}), and (3)~proving bounds explores many locally suboptimal partial assignments that lookahead lower bounds do not immediately rule out (as in \emph{maximum-colorful-subtree}, \emph{network-community-structure}, \emph{security-weakness-witnesses}, and \texttt{pipesworld-tankage}).

\section{Future Work and Conclusions}
\label{sec:related_conclusions}

\subsection{Future Work}
\label{sec:future_work}

The analysis in Sections~\ref{sec:maxacdc}--\ref{sec:failure_modes} points to four concrete directions for further research:

\begin{enumerate}
  \item \emph{Learned activation and configuration selection:} Currently, \solver{MaxACDC} and \solver{WMaxACDC} decide whether to enable pruning constraints using a single fixed threshold ($S/V \ge 1\%$) and retain constraints up to a fixed trigger delay of~$5$. As Section~\ref{sec:failure_modes} showed, many instances above $1\%$ still retain zero constraints or trigger zero pruning conflicts, while a small minority slow down due to CDCL search-path perturbation. Replacing the hard $S/V \ge 1\%$ rule with a lightweight machine-learning predictor---in the spirit of feature-based algorithm selection for SAT \citep{Xu2008SATzilla}---trained on cheap pre-search features (such as soft-to-variable ratio, interaction-graph degree and clause-length distributions, hard-escape counts, weight skewness, and the number and trigger-delay profile of generated constraints) could predict not only whether pruning constraints should be enabled, but also which configuration (greedy local improvement alone, backtrack learning, or both, and what trigger-delay cap) best fits a given instance.
  \item \emph{Broader encoding recognition and multi-variable dominance rules:} Our lifting and pair-swap rules in Section~\ref{sec:maxacdc_wpms} handle single-layer Tseitin gates, single-polarity relaxation variables, and binary mutual-exclusion clauses. Extending the same lexicographic witness argument (Theorem~\ref{thm:wpms_soundness} and Proposition~\ref{prop:extensions_soundness}) to recognize deeper multi-level auxiliary circuits, larger mutual-exclusion or at-most-one groups (swapping across $k$-ary mutexes rather than pairs), and other small local moves could recover pruning on encodings where single-variable flips remain blocked by hard clauses.
  \item \emph{Integration into other exact Max-SAT paradigms:} Because pruning constraints are a semantic property of the formula rather than a branch-and-bound heuristic, they are not limited to \solver{MaxCDCL}. Investigating how lazy pruning constraints and greedy local improvement can assist core-guided solvers (such as \solver{UWrMaxSat}, \solver{CGSS}, or \solver{CASHWMaxSAT}) and implicit hitting-set solvers (such as \solver{MaxHS})---for example, tightening feasible solutions during model-guided phases or excluding dominated assignments inside SAT oracle calls---is an open practical question.
  \item \emph{Certified solving with proof logging:} Recent work on certified combinatorial optimization uses pseudo-Boolean proof verifiers such as \solver{VeriPB}, which natively support dominance-based strengthening rules \citep{Bogaerts2023Dominance,Berg2023Certified}. Because every single-variable, lifted, and pair-swap constraint in \solver{MaxACDC} is justified by a single explicit lexicographic ordering $\prec$ and a local variable substitution, emitting machine-checkable proof logs for \solver{MaxACDC} and \solver{WMaxACDC} is a natural next step.
\end{enumerate}

\subsection{Conclusions}
\label{sec:conclusions}

We introduced \emph{pruning constraints} as a general exact technique for accelerating branching algorithms for Max-SAT. Comparing the two truth values of a variable on the clauses containing it produces hard constraints over its neighboring variables; enforcing both strict and non-strict constraints for all variables simultaneously preserves an optimal solution (Theorem~\ref{thm:simultaneous_soundness}) and reduces the number of valid assignments exponentially in the size of any independent set of the interaction graph (Theorem~\ref{thm:independent_set} and Corollary~\ref{cor:caro_wei}). Exact enumeration and simple DPLL experiments on structured random graphs and CNF formulas (Section~\ref{sec:synthetic}) confirmed that these constraints rule out dominated partial assignments early in the search tree, especially on sparse formulas.

Extending pruning constraints to Weighted Partial Max-SAT with hard-clause escapes and two structural rules for common encoding patterns (Section~\ref{sec:maxacdc_wpms}), we built \solver{MaxACDC} and \solver{WMaxACDC} on top of standalone \solver{MaxCDCL} and \solver{WMaxCDCL}. Storing constraints lazily outside the CNF database and splitting their use into greedy local improvement on feasible solutions and on-demand clause learning during backtracking avoids both CNF encoding bloat and forward-search witness loss while preserving exactness (Theorem~\ref{thm:solver_exactness}). Across all $1{,}216$ Exact benchmarks of MaxSAT Evaluation 2026 (Section~\ref{sec:mse2026}), \solver{MaxACDC} and \solver{WMaxACDC} deliver statistically significant improvements over \solver{MaxCDCL} and \solver{WMaxCDCL} on both tracks with low typical memory overhead, solving nine additional unweighted instances ($-4.27\%$ PAR-2 overall, $-5.88\%$ on qualified instances) and cutting CPU time by $37.4\%$ across commonly solved qualified weighted instances with zero one-hour losses. At shorter time limits of $1$--$10$~minutes, \solver{WMaxACDC} also solves $12$--$29$ more instances than \solver{WMaxCDCL}. Combined with our analysis of when the technique does not help (Section~\ref{sec:failure_modes}), these results establish local pruning constraints as a practical and theoretically grounded addition to exact Max-SAT solving.

\section*{Acknowledgments}
The author thanks the developers of \solver{MaxCDCL} and \solver{WMaxCDCL} for making their solver source code publicly available, and the organizers of MaxSAT Evaluation 2026 for curating and publishing the benchmark suite and evaluation logs.

\emph{Disclosure of AI tool usage:} Large language model--based AI assistants---primarily Gemini~4~Neon via Google Antigravity, with Claude~Opus~5.5 and GPT~Astra-6.1 used during earlier stages and for feedback---were used extensively during this project to assist with C++ solver implementation and debugging, experimental and statistical analysis scripts, formalizing and writing up mathematical proofs, and manuscript drafting and editing. The author conceived the pruning-constraint framework, directed the theoretical, algorithmic, and experimental design, carefully checked and verified all proofs and text, independently verified all solver outputs against the raw benchmark instances, and takes full responsibility for the accuracy and integrity of the work.

\bibliographystyle{plainnat}
\bibliography{references}

@article{allouche2014computational,
  author  = {Allouche, David and Andr{\'e}, Isabelle and Barbe, Sophie and Davies, Jessica and de Givry, Simon and Katsirelos, George and O'Sullivan, Barry and Prestwich, Steve and Schiex, Thomas and Traor{\'e}, Seydou},
  title   = {Computational Protein Design as an Optimization Problem},
  journal = {Artificial Intelligence},
  volume  = {212},
  pages   = {59--79},
  year    = {2014},
  doi     = {10.1016/j.artint.2014.03.005}
}

@article{Ansotegui2013,
  author  = {Ans{\'o}tegui, Carlos and Bonet, Maria Luisa and Levy, Jordi},
  title   = {{SAT}-based {MaxSAT} Algorithms},
  journal = {Artificial Intelligence},
  volume  = {196},
  pages   = {77--105},
  year    = {2013},
  doi     = {10.1016/j.artint.2013.01.002}
}

@incollection{Bacchus2021MaxSAT,
  author    = {Bacchus, Fahiem and J{\"a}rvisalo, Matti and Martins, Ruben},
  title     = {Maximum Satisfiability},
  booktitle = {Handbook of Satisfiability},
  edition   = {2},
  editor    = {Biere, Armin and Heule, Marijn and van Maaren, Hans and Walsh, Toby},
  series    = {Frontiers in Artificial Intelligence and Applications},
  volume    = {336},
  pages     = {929--991},
  publisher = {IOS Press},
  year      = {2021},
  doi       = {10.3233/FAIA201008}
}

@article{barahona1988application,
  author  = {Barahona, Francisco and Gr{\"o}tschel, Martin and J{\"u}nger, Michael and Reinelt, Gerhard},
  title   = {An Application of Combinatorial Optimization to Statistical Physics and Circuit Layout Design},
  journal = {Operations Research},
  volume  = {36},
  number  = {3},
  pages   = {493--513},
  year    = {1988}
}

@inproceedings{Berg2019Loandra,
  author    = {Berg, Jeremias and Demirovi{\'c}, Emir and Stuckey, Peter J.},
  title     = {Core-Boosted Linear Search for Incomplete {MaxSAT}},
  booktitle = {Integration of Constraint Programming, Artificial Intelligence, and Operations Research (CPAIOR 2019)},
  series    = {Lecture Notes in Computer Science},
  volume    = {11494},
  pages     = {39--56},
  publisher = {Springer},
  year      = {2019},
  doi       = {10.1007/978-3-030-19212-9_3}
}

@inproceedings{Berg2020AbstractCores,
  author    = {Berg, Jeremias and Bacchus, Fahiem and Poole, Alex},
  title     = {Abstract Cores in Implicit Hitting Set {MaxSat} Solving},
  booktitle = {Theory and Applications of Satisfiability Testing -- SAT 2020},
  series    = {Lecture Notes in Computer Science},
  volume    = {12178},
  pages     = {277--294},
  publisher = {Springer},
  year      = {2020},
  doi       = {10.1007/978-3-030-51825-7_20}
}

@inproceedings{Berg2023Certified,
  author    = {Berg, Jeremias and Bogaerts, Bart and Nordstr{\"o}m, Jakob and Oertel, Andy and Vandesande, Dieter},
  title     = {Certified Core-Guided {MaxSAT} Solving},
  booktitle = {Automated Deduction -- CADE 29},
  series    = {Lecture Notes in Computer Science},
  volume    = {14132},
  pages     = {1--22},
  publisher = {Springer},
  year      = {2023},
  doi       = {10.1007/978-3-031-38499-8_1}
}

@inproceedings{best_sparse_maxsat,
  author    = {Chen, Ruiwen and Santhanam, Rahul},
  title     = {Improved Algorithms for Sparse {MAX-SAT} and {MAX-$k$-CSP}},
  booktitle = {Theory and Applications of Satisfiability Testing -- SAT 2015},
  series    = {Lecture Notes in Computer Science},
  volume    = {9340},
  pages     = {33--45},
  publisher = {Springer},
  year      = {2015}
}

@article{Bliznets2026,
  author  = {Bliznets, Ivan and Sagunov, Danil and Simonov, Kirill},
  title   = {Partial Minimum Satisfiability: Fine-Grained Analysis},
  journal = {Journal of Artificial Intelligence Research},
  volume  = {85},
  pages   = {1--20},
  year    = {2026},
  doi     = {10.1613/jair.1.19378}
}

@article{Bogaerts2023Dominance,
  author  = {Bogaerts, Bart and Gocht, Stephan and McCreesh, Ciaran and Nordstr{\"o}m, Jakob},
  title   = {Certified Symmetry and Dominance Breaking for Combinatorial Optimisation},
  journal = {Journal of Artificial Intelligence Research},
  volume  = {77},
  pages   = {1539--1589},
  year    = {2023},
  doi     = {10.1613/jair.1.14296}
}

@techreport{Caro1979,
  author      = {Caro, Yair},
  title       = {New Results on the Independence Number},
  institution = {Tel Aviv University},
  year        = {1979}
}

@article{Coll2025WMaxCDCL,
  author  = {Coll, Jordi and Li, Chu-Min and Li, Shuolin and Habet, Djamal and Many{\`a}, Felip},
  title   = {Solving Weighted Maximum Satisfiability with Branch and Bound and Clause Learning},
  journal = {Computers \& Operations Research},
  volume  = {183},
  pages   = {107195},
  year    = {2025},
  doi     = {10.1016/j.cor.2025.107195}
}

@inproceedings{Davies2011,
  author    = {Davies, Jessica and Bacchus, Fahiem},
  title     = {Solving {MAXSAT} by Solving a Sequence of Simpler {SAT} Instances},
  booktitle = {Proceedings of the 17th International Conference on Principles and Practice of Constraint Programming (CP 2011)},
  series    = {Lecture Notes in Computer Science},
  volume    = {6876},
  pages     = {225--239},
  publisher = {Springer},
  year      = {2011},
  doi       = {10.1007/978-3-642-23786-7_19}
}

@article{Davis1960,
  author  = {Davis, Martin and Putnam, Hilary},
  title   = {A Computing Procedure for Quantification Theory},
  journal = {Journal of the ACM},
  volume  = {7},
  number  = {3},
  pages   = {201--215},
  year    = {1960},
  doi     = {10.1145/321033.321034}
}

@article{Davis1962,
  author  = {Davis, Martin and Logemann, George and Loveland, Donald},
  title   = {A Machine Program for Theorem-Proving},
  journal = {Communications of the ACM},
  volume  = {5},
  number  = {7},
  pages   = {394--397},
  year    = {1962},
  doi     = {10.1145/368273.368557}
}

@inproceedings{EenSorensson2003,
  author    = {E{\'e}n, Niklas and S{\"o}rensson, Niklas},
  title     = {An Extensible {SAT}-Solver},
  booktitle = {Theory and Applications of Satisfiability Testing -- SAT 2003},
  series    = {Lecture Notes in Computer Science},
  volume    = {2919},
  pages     = {502--518},
  publisher = {Springer},
  year      = {2004},
  doi       = {10.1007/978-3-540-24605-3_37}
}

@inproceedings{FuMalik2006,
  author    = {Fu, Zhaohui and Malik, Sharad},
  title     = {On Solving the Partial {MAX-SAT} Problem},
  booktitle = {Theory and Applications of Satisfiability Testing -- SAT 2006},
  series    = {Lecture Notes in Computer Science},
  volume    = {4121},
  pages     = {252--265},
  publisher = {Springer},
  year      = {2006},
  doi       = {10.1007/11814948_25}
}

@article{GaspersS12,
  author  = {Gaspers, Serge and Sorkin, Gregory B.},
  title   = {A Universally Fastest Algorithm for {Max 2-Sat}, {Max 2-CSP}, and Everything in Between},
  journal = {Journal of Computer and System Sciences},
  volume  = {78},
  number  = {1},
  pages   = {305--335},
  year    = {2012}
}

@article{GK14,
  author  = {Golovnev, Alexander and Kutzkov, Konstantin},
  title   = {New Exact Algorithms for the 2-Constraint Satisfaction Problem},
  journal = {Theoretical Computer Science},
  volume  = {526},
  pages   = {18--27},
  year    = {2014}
}

@inproceedings{guerra2012reasoning,
  author    = {Guerra, Jo{\~a}o and Lynce, In{\^e}s},
  title     = {Reasoning over Biological Networks Using Maximum Satisfiability},
  booktitle = {Principles and Practice of Constraint Programming -- CP 2012},
  series    = {Lecture Notes in Computer Science},
  volume    = {7514},
  pages     = {941--956},
  publisher = {Springer},
  year      = {2012}
}

@article{Hastings,
  author  = {Hastings, Matthew B.},
  title   = {Local Maxima and Improved Exact Algorithm for {MAX-2-SAT}},
  journal = {Chicago Journal of Theoretical Computer Science},
  year    = {2018}
}

@article{Heras2008MiniMaxSat,
  author  = {Heras, Federico and Larrosa, Javier and Oliveras, Albert},
  title   = {{MiniMaxSat}: An Efficient Weighted {Max-SAT} Solver},
  journal = {Journal of Artificial Intelligence Research},
  volume  = {31},
  pages   = {1--32},
  year    = {2008},
  doi     = {10.1613/jair.2347}
}

@article{huang2016finding,
  author  = {Huang, Wenxuan and Kitchaev, Daniil A. and Dacek, Stephen and Rong, Ziqin and Urban, Alexander and Cao, Shan and Luo, Chuan and Ceder, Gerbrand},
  title   = {Finding and Proving the Exact Ground State of a Generalized {Ising} Model by Convex Optimization and {MAX-SAT}},
  journal = {Physical Review B},
  volume  = {94},
  pages   = {134424},
  year    = {2016}
}

@article{Ignatiev2019RC2,
  author  = {Ignatiev, Alexey and Morgado, Ant{\'o}nio and Marques-Silva, Jo{\~a}o},
  title   = {{RC2}: An Efficient {MaxSAT} Solver},
  journal = {Journal on Satisfiability, Boolean Modeling and Computation},
  volume  = {11},
  number  = {1},
  pages   = {53--64},
  year    = {2019},
  doi     = {10.3233/SAT190116}
}

@inproceedings{Ihalainen2021CGSS,
  author    = {Ihalainen, Hannes and Berg, Jeremias and J{\"a}rvisalo, Matti},
  title     = {Refined Core Relaxation for Core-Guided {MaxSAT} Solving},
  booktitle = {Proceedings of the 27th International Conference on Principles and Practice of Constraint Programming (CP 2021)},
  series    = {LIPIcs},
  volume    = {210},
  pages     = {28:1--28:19},
  publisher = {Schloss Dagstuhl -- Leibniz-Zentrum f{\"u}r Informatik},
  year      = {2021},
  doi       = {10.4230/LIPIcs.CP.2021.28}
}

@article{Ihalainen2024Unifying,
  author  = {Ihalainen, Hannes and Berg, Jeremias and J{\"a}rvisalo, Matti},
  title   = {Unifying {SAT}-Based Approaches to Maximum Satisfiability Solving},
  journal = {Journal of Artificial Intelligence Research},
  volume  = {80},
  pages   = {931--976},
  year    = {2024},
  doi     = {10.1613/jair.1.15986}
}

@misc{jabs2026maxsat,
  author       = {Jabs, Christoph and Vandesande, Dieter and Berg, Jeremias and Fichte, Johannes and Katsirelos, George and Martins, Ruben and Schidler, Andr{\'e} and Schreiber, Dominik},
  title        = {{MaxSAT Evaluation}: Complete Benchmark Collection},
  howpublished = {Dataset on Zenodo},
  doi          = {10.5281/zenodo.21283148},
  year         = {2026}
}

@inproceedings{KulikovK07,
  author    = {Kulikov, Alexander S. and Kutzkov, Konstantin},
  title     = {New Bounds for {MAX-SAT} by Clause Learning},
  booktitle = {Computer Science -- Theory and Applications (CSR 2007)},
  series    = {Lecture Notes in Computer Science},
  volume    = {4649},
  pages     = {194--204},
  publisher = {Springer},
  year      = {2007}
}

@misc{Kutzkov2026,
  author       = {Kutzkov, Konstantin},
  title        = {Accumulating Pruning Constraints: New Exact Polynomial-Space Algorithms for Max 2-SAT},
  year         = {2026},
  howpublished = {Preliminary arXiv technical report}
}

@article{Li2007MaxSatz,
  author  = {Li, Chu-Min and Many{\`a}, Felip and Planes, Jordi},
  title   = {New Inference Rules for {Max-SAT}},
  journal = {Journal of Artificial Intelligence Research},
  volume  = {30},
  pages   = {321--359},
  year    = {2007},
  doi     = {10.1613/jair.2215}
}

@inproceedings{Li2021MaxCDCL,
  author    = {Li, Chu-Min and Xu, Zhenxing and Coll, Jordi and Many{\`a}, Felip and Habet, Djamal and He, Kun},
  title     = {Combining Clause Learning and Branch and Bound for {MaxSAT}},
  booktitle = {Proceedings of the 27th International Conference on Principles and Practice of Constraint Programming (CP 2021)},
  series    = {LIPIcs},
  volume    = {210},
  pages     = {38:1--38:18},
  publisher = {Schloss Dagstuhl -- Leibniz-Zentrum f{\"u}r Informatik},
  year      = {2021},
  doi       = {10.4230/LIPIcs.CP.2021.38}
}

@inproceedings{Li2025LowerBound,
  author    = {Li, Shuolin and Li, Chu-Min and Coll, Jordi and Habet, Djamal and Many{\`a}, Felip},
  title     = {Improving the Lower Bound in Branch-and-Bound Algorithms for {MaxSAT}},
  booktitle = {Proceedings of the AAAI Conference on Artificial Intelligence},
  volume    = {39},
  number    = {11},
  pages     = {11272--11281},
  year      = {2025},
  doi       = {10.1609/aaai.v39i11.33226}
}

@article{MarquesSilva1999,
  author  = {Marques-Silva, Jo{\~a}o P. and Sakallah, Karem A.},
  title   = {{GRASP}: A Search Algorithm for Propositional Satisfiability},
  journal = {IEEE Transactions on Computers},
  volume  = {48},
  number  = {5},
  pages   = {506--521},
  year    = {1999},
  doi     = {10.1109/12.769433}
}

@inproceedings{Martins2014OpenWBO,
  author    = {Martins, Ruben and Manquinho, Vasco and Lynce, In{\^e}s},
  title     = {{Open-WBO}: A Modular {MaxSAT} Solver},
  booktitle = {Theory and Applications of Satisfiability Testing -- SAT 2014},
  series    = {Lecture Notes in Computer Science},
  volume    = {8561},
  pages     = {438--445},
  publisher = {Springer},
  year      = {2014},
  doi       = {10.1007/978-3-319-09284-3_33}
}

@inproceedings{Morgado2014,
  author    = {Morgado, Ant{\'o}nio and Dodaro, Carmine and Marques-Silva, Jo{\~a}o},
  title     = {Core-Guided {MaxSAT} with Soft Cardinality Constraints},
  booktitle = {Principles and Practice of Constraint Programming -- CP 2014},
  series    = {Lecture Notes in Computer Science},
  volume    = {8656},
  pages     = {564--573},
  publisher = {Springer},
  year      = {2014},
  doi       = {10.1007/978-3-319-10428-7_41}
}

@inproceedings{Moskewicz2001,
  author    = {Moskewicz, Matthew W. and Madigan, Conor F. and Zhao, Ying and Zhang, Lintao and Malik, Sharad},
  title     = {Chaff: Engineering an Efficient {SAT} Solver},
  booktitle = {Proceedings of the 38th Annual Design Automation Conference (DAC 2001)},
  pages     = {530--535},
  publisher = {ACM},
  year      = {2001},
  doi       = {10.1145/378239.379017}
}

@misc{MSE2026,
  author       = {Berg, Jeremias and Fichte, Johannes and Jabs, Christoph and Katsirelos, George and Martins, Ruben and Schidler, Andr{\'e} and Schreiber, Dominik and Vandesande, Dieter},
  title        = {{MaxSAT Evaluation 2026}: Benchmarks, Solvers, and Results},
  year         = {2026},
  howpublished = {Zenodo, \url{https://maxsat-evaluations.github.io/2026/}},
  doi          = {10.5281/zenodo.21358014}
}

@inproceedings{Pan2025CASHWMaxSAT,
  author    = {Pan, Shiwei and Wang, Yiyuan and Cai, Shaowei},
  title     = {An Efficient Core-Guided Solver for Weighted Partial {MaxSAT}},
  booktitle = {Proceedings of the Thirty-Fourth International Joint Conference on Artificial Intelligence (IJCAI 2025)},
  pages     = {2647--2656},
  year      = {2025},
  doi       = {10.24963/ijcai.2025/295}
}

@inproceedings{Paxian2018Pacose,
  author    = {Paxian, Tobias and Reimer, Sven and Becker, Bernd},
  title     = {Dynamic Polynomial Watchdog Encoding for Solving Weighted {MaxSAT}},
  booktitle = {Theory and Applications of Satisfiability Testing -- SAT 2018},
  series    = {Lecture Notes in Computer Science},
  volume    = {10929},
  pages     = {37--53},
  publisher = {Springer},
  year      = {2018},
  doi       = {10.1007/978-3-319-94144-8_3}
}

@inproceedings{Piotrow2020,
  author    = {Piotr{\'o}w, Marek},
  title     = {{UWrMaxSat}: Efficient Solver for {MaxSAT} and Pseudo-Boolean Problems},
  booktitle = {Proceedings of the 32nd IEEE International Conference on Tools with Artificial Intelligence (ICTAI 2020)},
  pages     = {132--136},
  publisher = {IEEE},
  year      = {2020},
  doi       = {10.1109/ICTAI50040.2020.00031}
}

@inproceedings{Saikko2016LMHS,
  author    = {Saikko, Paul and Berg, Jeremias and J{\"a}rvisalo, Matti},
  title     = {{LMHS}: A {SAT-IP} Hybrid {MaxSAT} Solver},
  booktitle = {Theory and Applications of Satisfiability Testing -- SAT 2016},
  series    = {Lecture Notes in Computer Science},
  volume    = {9710},
  pages     = {539--546},
  publisher = {Springer},
  year      = {2016},
  doi       = {10.1007/978-3-319-40970-2_34}
}

@article{SS07,
  author  = {Scott, Alexander D. and Sorkin, Gregory B.},
  title   = {Linear-Programming Design and Analysis of Fast Algorithms for {Max 2-CSP}},
  journal = {Discrete Optimization},
  volume  = {4},
  number  = {3},
  pages   = {260--287},
  year    = {2007}
}

@techreport{Wei1981,
  author      = {Wei, Victor K.},
  title       = {A Lower Bound on the Stability Number of a Simple Graph},
  institution = {Bell Laboratories},
  number      = {Technical Memorandum 81-11217-9},
  address     = {Murray Hill, NJ},
  year        = {1981}
}

@article{Williams,
  author  = {Williams, Ryan},
  title   = {A New Algorithm for Optimal 2-Constraint Satisfaction and Its Implications},
  journal = {Theoretical Computer Science},
  volume  = {348},
  number  = {2--3},
  pages   = {357--365},
  year    = {2005}
}

@article{WOEGINGER,
  author  = {Woeginger, Gerhard J.},
  title   = {Open Problems Around Exact Algorithms},
  journal = {Discrete Applied Mathematics},
  volume  = {156},
  number  = {3},
  pages   = {397--405},
  year    = {2008}
}

@inproceedings{xiao2022exact,
  author    = {Xiao, Mingyu},
  title     = {An Exact {MaxSAT} Algorithm: Further Observations and Further Improvements},
  booktitle = {Proceedings of the Thirty-First International Joint Conference on Artificial Intelligence (IJCAI 2022)},
  pages     = {1887--1893},
  year      = {2022}
}

@article{Xu2008SATzilla,
  author  = {Xu, Lin and Hutter, Frank and Hoos, Holger H. and Leyton-Brown, Kevin},
  title   = {{SATzilla}: Portfolio-Based Algorithm Selection for {SAT}},
  journal = {Journal of Artificial Intelligence Research},
  volume  = {32},
  pages   = {565--606},
  year    = {2008},
  doi     = {10.1613/jair.2490}
}

\appendix

\section{Detailed Results on Structured Synthetic Formulas}
\label{app:synthetic_details}

This appendix reports the complete parameter sweeps and sample standard deviations summarized in Section~\ref{sec:synthetic}. Table~\ref{tab:app_sec3_enum_full} gives all $25$ configurations of Experiment~A (exact valid-assignment enumeration over all $2^n$ assignments, $501$ instances in total), and Table~\ref{tab:app_sec3_dpll_full} gives all $22$ configurations of Experiment~B (reference DPLL with pruning-constraint propagation alone, zero objective bounds, and zero clause learning).

\begin{table}[p]
  \caption{Complete exact valid-assignment enumeration results for Experiment~A (Section~\ref{sec:sec3_enum}). Means and sample standard deviations ($\pm$) are computed over $20$ random seeds per configuration (except the single deterministic unweighted $4{\times}4$ torus). Every instance satisfied $\OPT(F, \mathcal{C}^+) = \OPT(F)$ and $|\mathcal{V}(\mathcal{C}^+)| \le 2^{n - \alpha(G_F)}$.}
  \label{tab:app_sec3_enum_full}
  \centering
  \small
  \setlength{\tabcolsep}{4.5pt}
  \begin{tabular}{@{}lrrrrrr@{}}
    \toprule
    Family and Setting & $n$ & $\alpha(G_F)$ & $2^{n-\alpha(G_F)}$ & $|\mathcal{V}(\mathcal{C}_{\mathrm{strict}})|$ & $|\mathcal{V}(\mathcal{C}^+)|$ & $\frac{1}{n}\log_2|\mathcal{V}(\mathcal{C}^+)|$ \\
    \midrule
    \multicolumn{7}{@{}l}{\emph{Random $d$-regular Max-Cut ($n = 18$, $2^{18} = 262{,}144$, 20 seeds)}} \\
    $d = 3$ & 18 & 7.65 & 1,382 & 20,691.8 & 71.4 $\pm$ 26.2 & 0.337 \\
    $d = 4$ & 18 & 6.90 & 2,355 & 9,594.1 & 60.1 $\pm$ 24.3 & 0.322 \\
    $d = 5$ & 18 & 6.10 & 3,891 & 30,045.8 & 60.8 $\pm$ 21.5 & 0.324 \\
    $d = 6$ & 18 & 5.60 & 5,734 & 17,230.2 & 61.8 $\pm$ 22.7 & 0.325 \\
    $d = 8$ & 18 & 4.75 & 10,445 & 27,016.6 & 67.8 $\pm$ 27.2 & 0.332 \\
    \addlinespace
    \multicolumn{7}{@{}l}{\emph{$4{\times}4$ Toroidal Graphs ($n = 16$, $2^{16} = 65{,}536$, $\alpha = 8$, bound $256$)}} \\
    Unweighted Max-Cut (1 instance) & 16 & 8.00 & 256 & 3,055.0 & 10.0 & 0.208 \\
    $\pm 1$ Ising spin glass (20 seeds) & 16 & 8.00 & 256 & 145.4 & 19.1 $\pm$ 7.2 & 0.260 \\
    \addlinespace
    \multicolumn{7}{@{}l}{\emph{Erd\H{o}s--R\'enyi $G(18, p)$ Max-Cut ($n = 18$, 20 seeds)}} \\
    $p = 0.118$ ($\bar{d} = 2.0$) & 18 & 10.45 & 234 & 5,629.9 & 44.5 $\pm$ 12.9 & 0.301 \\
    $p = 0.176$ ($\bar{d} = 3.0$) & 18 & 8.95 & 608 & 9,848.6 & 47.3 $\pm$ 16.1 & 0.305 \\
    $p = 0.235$ ($\bar{d} = 4.0$) & 18 & 8.00 & 1,126 & 14,094.5 & 53.5 $\pm$ 11.9 & 0.317 \\
    $p = 0.353$ ($\bar{d} = 6.1$) & 18 & 6.45 & 3,379 & 22,851.6 & 61.0 $\pm$ 27.8 & 0.322 \\
    $p = 0.500$ ($\bar{d} = 8.4$) & 18 & 5.00 & 8,806 & 35,452.9 & 83.5 $\pm$ 29.5 & 0.349 \\
    $p = 0.706$ ($\bar{d} = 12.1$) & 18 & 3.60 & 22,938 & 62,076.7 & 149.9 $\pm$ 54.8 & 0.396 \\
    $p = 0.824$ ($\bar{d} = 13.9$) & 18 & 3.05 & 32,768 & 79,196.1 & 328.1 $\pm$ 209.8 & 0.454 \\
    \addlinespace
    \multicolumn{7}{@{}l}{\emph{Random Max $k$-SAT ($n = 18$, 20 seeds)}} \\
    $k = 2$, $m/n = 2$, unit & 18 & 8.45 & 819 & 11.4 & 3.3 $\pm$ 1.9 & 0.080 \\
    $k = 2$, $m/n = 2$, geom. & 18 & 8.30 & 947 & 26.6 & 5.8 $\pm$ 3.1 & 0.130 \\
    $k = 2$, $m/n = 4$, unit & 18 & 6.15 & 3,891 & 20.1 & 5.2 $\pm$ 2.6 & 0.122 \\
    $k = 2$, $m/n = 4$, geom. & 18 & 6.00 & 4,301 & 155.4 & 10.4 $\pm$ 5.2 & 0.174 \\
    $k = 2$, $m/n = 6$, unit & 18 & 5.00 & 8,909 & 36.4 & 6.0 $\pm$ 2.6 & 0.136 \\
    $k = 2$, $m/n = 6$, geom. & 18 & 5.00 & 8,602 & 108.4 & 11.6 $\pm$ 4.2 & 0.191 \\
    $k = 3$, $m/n = 2$, unit & 18 & 5.30 & 7,373 & 22.1 & 11.2 $\pm$ 11.2 & 0.161 \\
    $k = 3$, $m/n = 2$, geom. & 18 & 5.15 & 8,499 & 54.0 & 14.6 $\pm$ 7.5 & 0.202 \\
    $k = 3$, $m/n = 4$, unit & 18 & 3.30 & 27,853 & 81.0 & 23.1 $\pm$ 14.9 & 0.236 \\
    $k = 3$, $m/n = 4$, geom. & 18 & 3.60 & 22,938 & 296.2 & 41.0 $\pm$ 14.1 & 0.293 \\
    $k = 3$, $m/n = 6$, unit & 18 & 2.65 & 44,237 & 127.2 & 29.2 $\pm$ 13.5 & 0.264 \\
    $k = 3$, $m/n = 6$, geom. & 18 & 2.65 & 45,056 & 523.1 & 59.5 $\pm$ 15.3 & 0.325 \\
    \bottomrule
  \end{tabular}
\end{table}

\begin{table}[p]
  \caption{Complete reference DPLL search-tree shrinkage results for Experiment~B (Section~\ref{sec:sec3_dpll}, zero objective bounds, zero clause learning). Means and sample standard deviations ($\pm$) are computed over $10$ random seeds per configuration; every run completed exhaustively.}
  \label{tab:app_sec3_dpll_full}
  \centering
  \small
  \setlength{\tabcolsep}{4.5pt}
  \begin{tabular}{@{}lrrrrr@{}}
    \toprule
    Family and Setting & $n$ & Tree Nodes & Valid Leaves & Prune Depth & Eff.\ Base \\
    \midrule
    \multicolumn{6}{@{}l}{\emph{Random $d$-regular Max-Cut ($n = 24$, $2^{24} = 16{,}777{,}216$ leaves, 10 seeds)}} \\
    $d = 3$ & 24 & 2,630.4 $\pm$ 479.5 & 316.4 $\pm$ 91.0 & 12.18 & $1.388^n$ \\
    $d = 4$ & 24 & 3,660.1 $\pm$ 741.4 & 221.6 $\pm$ 64.0 & 13.00 & $1.407^n$ \\
    $d = 5$ & 24 & 6,823.2 $\pm$ 1,195.2 & 235.4 $\pm$ 53.4 & 13.92 & $1.444^n$ \\
    $d = 6$ & 24 & 9,980.3 $\pm$ 2,643.2 & 214.2 $\pm$ 81.1 & 14.54 & $1.466^n$ \\
    $d = 8$ & 24 & 22,270.9 $\pm$ 3,159.5 & 251.7 $\pm$ 125.8 & 15.55 & $1.517^n$ \\
    $d = 10$ & 24 & 46,475.3 $\pm$ 6,701.7 & 251.3 $\pm$ 64.2 & 16.53 & $1.564^n$ \\
    \addlinespace
    \multicolumn{6}{@{}l}{\emph{2D Toroidal $\pm 1$ Ising Spin Glasses (10 seeds)}} \\
    $4{\times}4$ torus (row-major) & 16 & 205.3 $\pm$ 46.4 & 19.3 $\pm$ 8.4 & 8.96 & $1.393^n$ \\
    $4{\times}4$ torus ($V \setminus I$ first) & 16 & 122.6 $\pm$ 24.7 & 19.3 $\pm$ 8.4 & 7.00 & $1.349^n$ \\
    $4{\times}6$ torus (row-major) & 24 & 1,705.7 $\pm$ 527.6 & 108.5 $\pm$ 52.2 & 13.55 & $1.361^n$ \\
    $4{\times}6$ torus ($V \setminus I$ first) & 24 & 930.7 $\pm$ 258.3 & 108.5 $\pm$ 52.2 & 10.16 & $1.328^n$ \\
    $6{\times}6$ torus (row-major) & 36 & 16,577.0 $\pm$ 4,867.2 & 922.7 $\pm$ 462.3 & 21.05 & $1.308^n$ \\
    $6{\times}6$ torus ($V \setminus I$ first) & 36 & 11,309.7 $\pm$ 3,344.5 & 922.7 $\pm$ 462.3 & 15.27 & $1.295^n$ \\
    \addlinespace
    \multicolumn{6}{@{}l}{\emph{Erd\H{o}s--R\'enyi $G(22, p)$ Max-Cut ($n = 22$, $2^{22} = 4{,}194{,}304$ leaves, 10 seeds)}} \\
    $p = 0.143$ ($\bar{d} = 3.3$) & 22 & 432.2 $\pm$ 106.5 & 110.8 $\pm$ 28.2 & 8.74 & $1.316^n$ \\
    $p = 0.190$ ($\bar{d} = 3.8$) & 22 & 472.4 $\pm$ 167.6 & 110.6 $\pm$ 40.0 & 8.79 & $1.320^n$ \\
    $p = 0.286$ ($\bar{d} = 6.2$) & 22 & 1,611.1 $\pm$ 1,035.7 & 114.6 $\pm$ 47.2 & 11.07 & $1.391^n$ \\
    $p = 0.381$ ($\bar{d} = 8.2$) & 22 & 3,682.6 $\pm$ 1,676.3 & 142.7 $\pm$ 48.8 & 12.38 & $1.446^n$ \\
    $p = 0.500$ ($\bar{d} = 10.7$) & 22 & 10,987.3 $\pm$ 3,568.8 & 223.5 $\pm$ 67.8 & 14.05 & $1.524^n$ \\
    $p = 0.667$ ($\bar{d} = 14.0$) & 22 & 35,760.5 $\pm$ 11,655.1 & 373.7 $\pm$ 103.6 & 15.65 & $1.607^n$ \\
    \addlinespace
    \multicolumn{6}{@{}l}{\emph{Random Max $k$-SAT ($n = 22$, $m/n = 4$, 10 seeds)}} \\
    $k = 2$, unit weights & 22 & 100.4 $\pm$ 44.0 & 9.2 $\pm$ 4.3 & 7.14 & $1.228^n$ \\
    $k = 2$, geometric weights & 22 & 116.6 $\pm$ 43.5 & 18.1 $\pm$ 10.0 & 7.35 & $1.238^n$ \\
    $k = 3$, unit weights & 22 & 1,232.4 $\pm$ 622.1 & 40.4 $\pm$ 13.4 & 10.87 & $1.375^n$ \\
    $k = 3$, geometric weights & 22 & 1,630.1 $\pm$ 658.6 & 91.6 $\pm$ 23.4 & 11.55 & $1.396^n$ \\
    \bottomrule
  \end{tabular}
\end{table}

\clearpage
\section{Detailed MaxSAT Evaluation 2026 Results}
\label{app:mse2026_details}

\subsection{Per-Instance Runtime Distributions}
\label{app:runtime_plots}

\begin{figure}[!htbp]
  \centering
  \includegraphics[width=\linewidth]{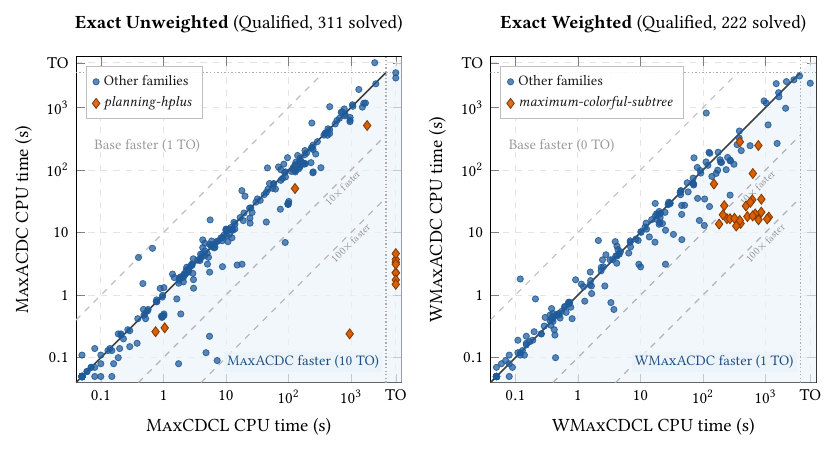}
  \caption{Per-instance CPU time comparison on all qualified MSE 2026 instances ($S/V \ge 1\%$) solved by at least one solver (3,600\,s limit; points below the diagonal favor \solver{MaxACDC} / \solver{WMaxACDC}, and ``TO'' marks single-solver timeouts). Double timeouts ($139$ unweighted, $129$ weighted) are omitted.}
  \label{fig:app_scatter}
\end{figure}

\begin{figure}[!t]
  \centering
  \includegraphics[width=\linewidth]{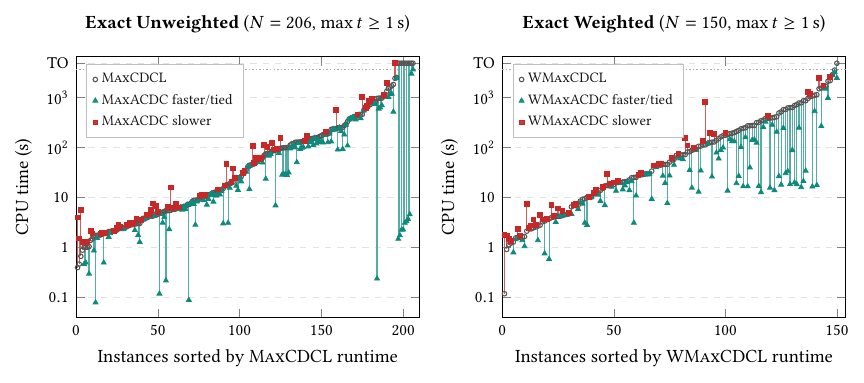}
  \caption{Paired per-instance CPU times on all qualified MSE 2026 instances solved by at least one solver where at least one solver requires $\ge 1$\,s ($N = 206$ unweighted: $125$ faster, $12$ within $1\%$, $69$ slower; $N = 150$ weighted: $95$ faster, $5$ within $1\%$, $50$ slower). Instances are ordered by baseline CPU time; downward teal segments indicate speedups by \solver{MaxACDC} / \solver{WMaxACDC} and upward red segments indicate slowdowns.}
  \label{fig:app_paired}
\end{figure}

Figures~\ref{fig:app_scatter} and~\ref{fig:app_paired} show per-instance CPU times on the qualified subsets ($S/V \ge 1\%$) of both Exact tracks. Figure~\ref{fig:app_scatter} compares \solver{MaxACDC} and \solver{WMaxACDC} directly against \solver{MaxCDCL} and \solver{WMaxCDCL} on log--log axes across all qualified instances solved by at least one solver ($311$ unweighted and $222$ weighted; the remaining $139$ unweighted and $129$ weighted double timeouts are omitted from the top-right corner). Figure~\ref{fig:app_paired} plots all non-trivial solved instances ($\max(t_{\mathrm{base}}, t_{\mathrm{ACDC}}) \ge 1$\,s) sorted by baseline CPU time, with vertical segments connecting each paired run.

Across both views, \solver{MaxACDC} and \solver{WMaxACDC} are overall on par with or faster than their baselines, with the largest gains appearing on medium and hard instances taking tens of seconds to an hour. In the scatter plot, most of the visible relative slowdowns above the diagonal occur on easy instances solved in under a minute (and often in only a few seconds), where minor search-order differences appear amplified on a logarithmic scale; the few slower runs on harder instances are examined individually in Section~\ref{sec:failure_modes}.

\newpage
\subsection{Per-Family Breakdown: Exact Unweighted Track}
\label{app:unw_families}

{\small
\setlength{\tabcolsep}{4.5pt}
\begin{longtable}{@{}>{\raggedright\arraybackslash}p{4.7cm}rrrrrrr@{}}
  \caption{Per-family results on the MaxSAT Evaluation 2026 Exact Unweighted track (all 65 families, 607 instances, 3,600\,s limit; sorted by $\Delta$Sol then PAR-2 ratio).} \label{tab:app_unw_families} \\
  \toprule
  & & \multicolumn{3}{c}{Solved} & \multicolumn{3}{c}{PAR-2 (s)} \\
  \cmidrule(lr){3-5} \cmidrule(lr){6-8}
  Family & $N$ & \solver{MaxCDCL} & \solver{MaxACDC} & $\Delta$ & \solver{MaxCDCL} & \solver{MaxACDC} & Ratio \\
  \midrule
  \endfirsthead
  \caption[]{Per-family results on the MaxSAT Evaluation 2026 Exact Unweighted track (all 65 families, 607 instances, 3,600\,s limit; sorted by $\Delta$Sol then PAR-2 ratio). (continued)} \\
  \toprule
  & & \multicolumn{3}{c}{Solved} & \multicolumn{3}{c}{PAR-2 (s)} \\
  \cmidrule(lr){3-5} \cmidrule(lr){6-8}
  Family & $N$ & \solver{MaxCDCL} & \solver{MaxACDC} & $\Delta$ & \solver{MaxCDCL} & \solver{MaxACDC} & Ratio \\
  \midrule
  \endhead
  \bottomrule
  \endfoot
  planning-hplus & 25 & 5/25 & 13/25 & $+8$ & 5875.7 & 3479.6 & 1.69$\times$ \\
  oblique-decision-trees & 25 & 20/25 & 21/25 & $+1$ & 1576.5 & 1388.2 & 1.14$\times$ \\
  inconsistency-measurement & 15 & 1/15 & 2/15 & $+1$ & 6821.4 & 6547.1 & 1.04$\times$ \\
  packup & 5 & 5/5 & 5/5 & $0$ & 4.6 & 0.8 & 5.67$\times$ \\
  security-weakness-witnesses & 15 & 15/15 & 15/15 & $0$ & 88.4 & 29.4 & 3.00$\times$ \\
  wqueens & 5 & 5/5 & 5/5 & $0$ & 0.1 & 0.0 & 1.73$\times$ \\
  tpr & 5 & 5/5 & 5/5 & $0$ & 44.3 & 26.0 & 1.70$\times$ \\
  fault-diagnosis & 5 & 5/5 & 5/5 & $0$ & 2.5 & 1.7 & 1.50$\times$ \\
  routing & 5 & 5/5 & 5/5 & $0$ & 1.8 & 1.3 & 1.45$\times$ \\
  parametric-role-based-access-control-maintenance & 15 & 15/15 & 15/15 & $0$ & 11.2 & 8.8 & 1.28$\times$ \\
  miplib & 4 & 4/4 & 4/4 & $0$ & 0.1 & 0.1 & 1.23$\times$ \\
  minimizing-pentagons & 15 & 15/15 & 15/15 & $0$ & 201.7 & 176.2 & 1.14$\times$ \\
  kbtree & 5 & 5/5 & 5/5 & $0$ & 5.8 & 5.6 & 1.04$\times$ \\
  close-solutions & 5 & 5/5 & 5/5 & $0$ & 109.4 & 106.3 & 1.03$\times$ \\
  mqc & 5 & 5/5 & 5/5 & $0$ & 0.5 & 0.5 & 1.02$\times$ \\
  ramsey-numbers & 5 & 1/5 & 1/5 & $0$ & 6100.4 & 5995.6 & 1.02$\times$ \\
  role-based-access-control-user-authorization-query & 25 & 24/25 & 24/25 & $0$ & 311.0 & 307.6 & 1.01$\times$ \\
  bio-repair & 10 & 10/10 & 10/10 & $0$ & 2.1 & 2.1 & 1.01$\times$ \\
  approximately-propagation-complete & 10 & 4/10 & 4/10 & $0$ & 4417.3 & 4383.0 & 1.01$\times$ \\
  rna-alignment & 3 & 3/3 & 3/3 & $0$ & 0.6 & 0.6 & 1.01$\times$ \\
  aes-key-recovery & 5 & 5/5 & 5/5 & $0$ & 14.1 & 14.0 & 1.01$\times$ \\
  railway-timetabling & 11 & 1/11 & 1/11 & $0$ & 6633.5 & 6608.4 & 1.00$\times$ \\
  xai-mindset & 10 & 6/10 & 6/10 & $0$ & 3038.1 & 3029.2 & 1.00$\times$ \\
  haplotype-assembly & 5 & 4/5 & 4/5 & $0$ & 1546.8 & 1544.0 & 1.00$\times$ \\
  interpretable-rule-based-classifiers & 10 & 8/10 & 8/10 & $0$ & 1451.1 & 1449.6 & 1.00$\times$ \\
  minimum-fill-in & 10 & 2/10 & 2/10 & $0$ & 5813.9 & 5811.9 & 1.00$\times$ \\
  decision-trees & 15 & 3/15 & 3/15 & $0$ & 5807.2 & 5806.8 & 1.00$\times$ \\
  large-graph-community-detection & 8 & 5/8 & 5/8 & $0$ & 2700.0 & 2700.0 & 1.00$\times$ \\
  reversi & 5 & 2/5 & 2/5 & $0$ & 4320.1 & 4320.1 & 1.00$\times$ \\
  asp-optimization & 20 & 0/20 & 0/20 & $0$ & 7200.0 & 7200.0 & 1.00$\times$ \\
  atcoss & 5 & 3/5 & 3/5 & $0$ & 2894.0 & 2894.0 & 1.00$\times$ \\
  bcp & 5 & 5/5 & 5/5 & $0$ & 0.0 & 0.0 & --- \\
  circuit-trace-compaction & 4 & 4/4 & 4/4 & $0$ & 3.9 & 3.9 & 1.00$\times$ \\
  consisteny-query-answering & 10 & 10/10 & 10/10 & $0$ & 0.1 & 0.1 & 1.00$\times$ \\
  exploit-synthesis & 3 & 2/3 & 2/3 & $0$ & 3030.2 & 3030.2 & 1.00$\times$ \\
  generalized-hypertree-width & 10 & 4/10 & 4/10 & $0$ & 4621.0 & 4621.0 & 1.00$\times$ \\
  highschool-timetabling & 1 & 0/1 & 0/1 & $0$ & 7200.0 & 7200.0 & 1.00$\times$ \\
  iam-privilege-escalation-repair & 15 & 13/15 & 13/15 & $0$ & 1013.5 & 1013.5 & 1.00$\times$ \\
  jobshop & 3 & 3/3 & 3/3 & $0$ & 8.4 & 8.4 & 1.00$\times$ \\
  logistics-routing & 25 & 0/25 & 0/25 & $0$ & 7200.0 & 7200.0 & 1.00$\times$ \\
  overcommitted-scheduling & 6 & 1/6 & 1/6 & $0$ & 6010.8 & 6010.8 & 1.00$\times$ \\
  phylogenetic-trees & 15 & 15/15 & 15/15 & $0$ & 231.3 & 231.3 & 1.00$\times$ \\
  planning-bnn & 15 & 13/15 & 13/15 & $0$ & 1309.4 & 1309.4 & 1.00$\times$ \\
  program-disambiguation & 15 & 15/15 & 15/15 & $0$ & 209.1 & 209.1 & 1.00$\times$ \\
  random-maxcut & 5 & 0/5 & 0/5 & $0$ & 7200.0 & 7200.0 & 1.00$\times$ \\
  scheduling & 5 & 2/5 & 2/5 & $0$ & 4381.1 & 4381.1 & 1.00$\times$ \\
  single-machine-scheduling & 15 & 11/15 & 11/15 & $0$ & 2791.3 & 2791.3 & 1.00$\times$ \\
  steiner-triple-systems & 4 & 0/4 & 0/4 & $0$ & 7200.0 & 7200.0 & 1.00$\times$ \\
  treewidth-computation & 5 & 4/5 & 4/5 & $0$ & 1463.4 & 1463.4 & 1.00$\times$ \\
  visibly-pushdown-automata & 10 & 10/10 & 10/10 & $0$ & 0.0 & 0.0 & --- \\
  aes & 5 & 1/5 & 1/5 & $0$ & 5760.2 & 5760.2 & 1.00$\times$ \\
  garden & 5 & 4/5 & 4/5 & $0$ & 1440.0 & 1440.0 & 1.00$\times$ \\
  optimizing-bdds & 15 & 6/15 & 6/15 & $0$ & 4378.3 & 4379.3 & 1.00$\times$ \\
  railway-transport & 5 & 1/5 & 1/5 & $0$ & 5764.0 & 5767.6 & 1.00$\times$ \\
  causal-discovery & 5 & 5/5 & 5/5 & $0$ & 42.0 & 42.1 & 1.00$\times$ \\
  judgment-aggregation & 15 & 11/15 & 11/15 & $0$ & 2541.4 & 2548.9 & 1.00$\times$ \\
  circuit-debugging & 5 & 5/5 & 5/5 & $0$ & 10.4 & 10.6 & 0.98$\times$ \\
  frb & 5 & 5/5 & 5/5 & $0$ & 38.4 & 39.2 & 0.98$\times$ \\
  discrete-event-system-diagnosis & 5 & 3/5 & 3/5 & $0$ & 3471.3 & 3565.5 & 0.97$\times$ \\
  SeanSafarpour & 5 & 4/5 & 4/5 & $0$ & 1533.8 & 1580.0 & 0.97$\times$ \\
  ihs-pathological & 5 & 5/5 & 5/5 & $0$ & 122.6 & 127.4 & 0.96$\times$ \\
  lights-out & 25 & 25/25 & 25/25 & $0$ & 186.7 & 196.6 & 0.95$\times$ \\
  drmx-cryptogen & 10 & 10/10 & 10/10 & $0$ & 9.2 & 9.8 & 0.94$\times$ \\
  mbd & 5 & 5/5 & 5/5 & $0$ & 0.6 & 2.5 & 0.22$\times$ \\
  extension-enforcement & 10 & 7/10 & 6/10 & $-1$ & 2639.7 & 3146.6 & 0.84$\times$ \\
\end{longtable}
}

\subsection{Per-Family Breakdown: Exact Weighted Track}
\label{app:wt_families}

{\small
\setlength{\tabcolsep}{4.5pt}
\begin{longtable}{@{}>{\raggedright\arraybackslash}p{4.7cm}rrrrrrr@{}}
  \caption{Per-family results on the MaxSAT Evaluation 2026 Exact Weighted track (all 45 families, 609 instances, 3,600\,s limit; sorted by $\Delta$Sol then PAR-2 ratio).} \label{tab:app_wt_families} \\
  \toprule
  & & \multicolumn{3}{c}{Solved} & \multicolumn{3}{c}{PAR-2 (s)} \\
  \cmidrule(lr){3-5} \cmidrule(lr){6-8}
  Family & $N$ & \solver{WMaxCDCL} & \solver{WMaxACDC} & $\Delta$ & \solver{WMaxCDCL} & \solver{WMaxACDC} & Ratio \\
  \midrule
  \endfirsthead
  \caption[]{Per-family results on the MaxSAT Evaluation 2026 Exact Weighted track (all 45 families, 609 instances, 3,600\,s limit; sorted by $\Delta$Sol then PAR-2 ratio). (continued)} \\
  \toprule
  & & \multicolumn{3}{c}{Solved} & \multicolumn{3}{c}{PAR-2 (s)} \\
  \cmidrule(lr){3-5} \cmidrule(lr){6-8}
  Family & $N$ & \solver{WMaxCDCL} & \solver{WMaxACDC} & $\Delta$ & \solver{WMaxCDCL} & \solver{WMaxACDC} & Ratio \\
  \midrule
  \endhead
  \bottomrule
  \endfoot
  decision-trees & 15 & 0/15 & 1/15 & $+1$ & 7200.0 & 6882.9 & 1.05$\times$ \\
  maximum-colorful-subtree & 25 & 25/25 & 25/25 & $0$ & 536.5 & 44.0 & 12.19$\times$ \\
  counterfactual-explanations & 25 & 25/25 & 25/25 & $0$ & 46.2 & 31.6 & 1.46$\times$ \\
  judgment-aggregation & 15 & 14/15 & 14/15 & $0$ & 977.6 & 837.9 & 1.17$\times$ \\
  security-critical-cyber-physical-components & 10 & 10/10 & 10/10 & $0$ & 0.2 & 0.2 & 1.16$\times$ \\
  network-community-structure & 25 & 21/25 & 21/25 & $0$ & 1262.2 & 1185.7 & 1.06$\times$ \\
  interpretable-rule-based-classifiers & 10 & 9/10 & 9/10 & $0$ & 849.5 & 822.2 & 1.03$\times$ \\
  rna-alignment & 10 & 10/10 & 10/10 & $0$ & 6.2 & 6.1 & 1.01$\times$ \\
  parametric-role-based-access-control-maintenance & 15 & 3/15 & 3/15 & $0$ & 5786.4 & 5779.7 & 1.00$\times$ \\
  single-cell-dna-sequencing & 15 & 4/15 & 4/15 & $0$ & 5291.9 & 5287.0 & 1.00$\times$ \\
  max-realizability-power-distribution-full & 10 & 10/10 & 10/10 & $0$ & 143.6 & 143.6 & 1.00$\times$ \\
  balanced-classification-rules & 15 & 14/15 & 14/15 & $0$ & 480.4 & 480.4 & 1.00$\times$ \\
  argumentation-framework-synthesis & 10 & 10/10 & 10/10 & $0$ & 363.2 & 363.2 & 1.00$\times$ \\
  bnn-verification & 15 & 11/15 & 11/15 & $0$ & 2129.3 & 2129.3 & 1.00$\times$ \\
  capacitated-vehicle-routing & 8 & 7/8 & 7/8 & $0$ & 1541.2 & 1541.2 & 1.00$\times$ \\
  coalition-structure-generation & 15 & 15/15 & 15/15 & $0$ & 53.8 & 53.8 & 1.00$\times$ \\
  graph-coloring & 13 & 12/13 & 12/13 & $0$ & 555.6 & 555.6 & 1.00$\times$ \\
  job-shop-scheduling & 18 & 11/18 & 11/18 & $0$ & 3547.5 & 3547.5 & 1.00$\times$ \\
  logistics-routing & 25 & 0/25 & 0/25 & $0$ & 7200.0 & 7200.0 & 1.00$\times$ \\
  max-realizability-robot-navigation & 3 & 1/3 & 1/3 & $0$ & 5408.9 & 5408.9 & 1.00$\times$ \\
  minimum-weight-dominating-set & 10 & 0/10 & 0/10 & $0$ & 7200.0 & 7200.0 & 1.00$\times$ \\
  multidimensional-knapsack & 20 & 20/20 & 20/20 & $0$ & 4.8 & 4.8 & 1.00$\times$ \\
  open-shop-scheduling & 20 & 20/20 & 20/20 & $0$ & 8.0 & 8.0 & 1.00$\times$ \\
  planning-bnn & 6 & 6/6 & 6/6 & $0$ & 121.4 & 121.4 & 1.00$\times$ \\
  planning-hplus & 8 & 0/8 & 0/8 & $0$ & 7200.0 & 7200.0 & 1.00$\times$ \\
  quadratic-assignment & 7 & 7/7 & 7/7 & $0$ & 223.9 & 223.9 & 1.00$\times$ \\
  rail & 6 & 0/6 & 0/6 & $0$ & 7200.0 & 7200.0 & 1.00$\times$ \\
  railway-timetabling & 8 & 0/8 & 0/8 & $0$ & 7200.0 & 7200.0 & 1.00$\times$ \\
  resource-constrained-project-scheduling & 2 & 2/2 & 2/2 & $0$ & 693.6 & 693.6 & 1.00$\times$ \\
  shifted-rosenbrock-function & 10 & 1/10 & 1/10 & $0$ & 6532.1 & 6532.1 & 1.00$\times$ \\
  shifted-schwefel & 6 & 4/6 & 4/6 & $0$ & 3070.8 & 3070.8 & 1.00$\times$ \\
  shifted-sphere & 10 & 8/10 & 8/10 & $0$ & 1607.5 & 1607.5 & 1.00$\times$ \\
  switching-activity-maximization & 12 & 4/12 & 4/12 & $0$ & 5192.8 & 5192.8 & 1.00$\times$ \\
  team-composition & 10 & 9/10 & 9/10 & $0$ & 765.7 & 765.7 & 1.00$\times$ \\
  traveling-salesman & 11 & 9/11 & 9/11 & $0$ & 1708.5 & 1708.5 & 1.00$\times$ \\
  two-echelon-vehicle-routing & 20 & 19/20 & 19/20 & $0$ & 1250.8 & 1250.8 & 1.00$\times$ \\
  inductive-logic-programming-minimum-description-length & 25 & 6/25 & 6/25 & $0$ & 5473.8 & 5473.8 & 1.00$\times$ \\
  max-realizability-power-distribution-sparse & 10 & 9/10 & 9/10 & $0$ & 739.4 & 739.5 & 1.00$\times$ \\
  pareto-optimal-interpretation-synthesis & 30 & 19/30 & 19/30 & $0$ & 2861.1 & 2875.5 & 1.00$\times$ \\
  asp-optimization & 25 & 10/25 & 10/25 & $0$ & 4755.1 & 4789.2 & 0.99$\times$ \\
  security-weakness-witnesses & 15 & 15/15 & 15/15 & $0$ & 13.4 & 13.7 & 0.98$\times$ \\
  drmx-cryptogen & 10 & 10/10 & 10/10 & $0$ & 14.4 & 14.7 & 0.98$\times$ \\
  university-course-timetabling & 1 & 1/1 & 1/1 & $0$ & 15.2 & 16.1 & 0.94$\times$ \\
  quantum-circuit & 15 & 15/15 & 15/15 & $0$ & 74.7 & 100.4 & 0.74$\times$ \\
  maximum-probability-minimum-cut-set & 15 & 15/15 & 15/15 & $0$ & 0.1 & 0.3 & 0.40$\times$ \\
\end{longtable}
}

\subsection{Ablations and Case-Study Tables}
\label{app:ablations}

\begin{table}[t]
  \caption{Weighted Dual-Role ablation on the 25-instance panel (900\,s limit) and full MSE 2026 Exact Weighted track (3,600\,s limit). Common CPU on the full track is summed over the common solved subset across all three configurations ($N_c = 419$ overall; $N_c = 219$ qualified).}
  \label{tab:app_wt_ablation}
  \centering
  \small
  \begin{tabular}{@{}lrrrr@{}}
    \toprule
    Configuration & Solved & Unique vs.\ Base & PAR-2 (s) & Total / Comm.\ CPU (s) \\
    \midrule
    \multicolumn{5}{@{}l}{\emph{25-instance weighted ablation panel (900\,s limit)}} \\
    \solver{WMaxCDCL} (baseline) & 24/25 & --- & 297.89 & 6547.3 \\
    Always-on lazy (\texttt{v3}) & 25/25 & --- & 209.04 & 5225.9 \\
    Dual-Role + lookahead lazy (Mode~B) & 25/25 & --- & 216.61 & 5415.3 \\
    Unified Dual-Role (\solver{WMaxACDC}, Mode~A) & 25/25 & --- & 138.71 & 3467.8 \\
    \addlinespace
    \multicolumn{5}{@{}l}{\emph{Full MSE 2026 Exact Weighted track ($N = 609$, 3,600\,s limit; $N_c = 419$)}} \\
    \solver{WMaxCDCL} (baseline) & 421/609 & --- & 2408.13 & 108614.7 \\
    Always-on lazy (\texttt{v3}) & 421/609 & $+2 / -2$ & 2386.66 & 94606.8 \\
    Unified Dual-Role (\solver{WMaxACDC}) & 422/609 & $+1 / -0$ & 2374.93 & 92312.2 \\
    \addlinespace
    \multicolumn{5}{@{}l}{\emph{Qualified Weighted instances, $S/V \ge 1\%$ ($N = 351$, 3,600\,s limit; $N_c = 219$)}} \\
    \solver{WMaxCDCL} (baseline) & 221/351 & --- & 2784.34 & 36970.5 \\
    Always-on lazy (\texttt{v3}) & 221/351 & $+2 / -2$ & 2747.11 & 22965.9 \\
    Unified Dual-Role (\solver{WMaxACDC}) & 222/351 & $+1 / -0$ & 2726.75 & 20668.1 \\
    \bottomrule
  \end{tabular}
\end{table}

\begin{table}[t]
  \caption{Per-instance results on all 11 \texttt{visitall} instances in \texttt{planning-hplus} (MSE 2026 Exact Unweighted, 3,600\,s limit). ``TO'' denotes timeout at 3,600\,s.}
  \label{tab:app_visitall}
  \centering
  \small
  \setlength{\tabcolsep}{4pt}
  \begin{tabular}{@{}lrrrrrrr@{}}
    \toprule
    Instance (grid) & Vars & Hard cls. & OPT & \solver{MaxCDCL} & \solver{MaxACDC} & Confl.\ / Flips & Speedup \\
    \midrule
    \texttt{pfile30} ($30{\times}30$) & 25,440 & 418,468 & 899 & 0.75\,s & 0.26\,s & 76 / 128 & 2.9$\times$ \\
    \texttt{pfile31} ($31{\times}31$) & 26,760 & 385,980 & 960 & 952.01\,s & 0.24\,s & 79 / 67 & 3,967$\times$ \\
    \texttt{pfile32} ($32{\times}32$) & 29,184 & 486,424 & 1,023 & 1.05\,s & 0.30\,s & 31 / 4 & 3.5$\times$ \\
    \texttt{pfile51} ($51{\times}51$) & 83,251 & 2,553,236 & 2,600 & TO & 1.49\,s & 125 / 265 & $>2,417\times$ \\
    \texttt{pfile53} ($53{\times}53$) & 89,714 & 2,769,964 & 2,808 & TO & 1.75\,s & 136 / 260 & $>2,058\times$ \\
    \texttt{pfile55} ($55{\times}55$) & 99,308 & 3,457,528 & 3,024 & TO & 2.28\,s & 140 / 284 & $>1,579\times$ \\
    \texttt{pfile57} ($57{\times}57$) & 105,239 & 3,424,616 & 3,248 & TO & 2.27\,s & 148 / 291 & $>1,586\times$ \\
    \texttt{pfile59} ($59{\times}59$) & 115,042 & 4,124,700 & 3,480 & TO & 3.12\,s & 148 / 301 & $>1,154\times$ \\
    \texttt{pfile61} ($61{\times}61$) & 124,001 & 4,784,504 & 3,720 & TO & 3.72\,s & 154 / 307 & $>968\times$ \\
    \texttt{pfile62} ($62{\times}62$) & 129,418 & 4,915,284 & 3,843 & TO & 3.34\,s & 143 / 256 & $>1,078\times$ \\
    \texttt{pfile63} ($63{\times}63$) & 135,463 & 5,580,992 & 3,968 & TO & 4.61\,s & 152 / 131 & $>781\times$ \\
    \bottomrule
  \end{tabular}
\end{table}

\begin{table}[t]
  \caption{Controlled mechanism ablation on \texttt{planning-hplus} \texttt{pfile62} (\texttt{idx=69}, OPT~3,843) and \texttt{pfile55} (\texttt{idx=197}, OPT~3,024), 15\,s cap (full 3,600\,s run times in parentheses where available).}
  \label{tab:app_visitall_ablation}
  \centering
  \small
  \begin{tabular}{@{}lll@{}}
    \toprule
    Configuration & \texttt{pfile62} (OPT 3,843) & \texttt{pfile55} (OPT 3,024) \\
    \midrule
    \solver{MaxCDCL} (baseline) & TO $>15$\,s (3,600\,s TO) & TO $>15$\,s (3,600\,s TO) \\
    Baseline + lookahead cache & TO $>15$\,s (4,069 confl.) & TO $>15$\,s (6,340 confl.) \\
    Always-on lazy, no local impr. & TO $>15$\,s (806.1\,s full) & TO $>15$\,s (498.8\,s full) \\
    On-conflict lazy, no local impr. & TO $>15$\,s (243 confl.) & TO $>15$\,s (743 confl.) \\
    Baseline + local impr.\ only & TO $>15$\,s (no solution) & OPT 2.67\,s (209 confl., 324 flips) \\
    Always-on lazy + local impr. & OPT 12.89\,s (1,847 confl., 160 flips) & OPT 3.88\,s (1,478 confl., 134 flips) \\
    \solver{MaxACDC} (Dual-Role default) & OPT 3.34\,s (143 confl., 256 flips) & OPT 2.28\,s (140 confl., 284 flips) \\
    \bottomrule
  \end{tabular}
\end{table}

\end{document}